\documentclass[11pt,letterpaper,logo,onecolumn,nocopyright]{microsoft}
\usepackage{microtype}
\usepackage{graphicx}
\usepackage{subcaption}
\usepackage{booktabs}
\usepackage{longtable}
\usepackage{amsmath,amssymb,amsfonts}
\usepackage{natbib}
\usepackage{hyperref}
\usepackage{url}
\usepackage{xcolor}
\usepackage{tikz}
\usetikzlibrary{arrows.meta,positioning}
\usepackage{etoolbox}
\newsavebox{\paperTitleBox}
\makeatletter
\newcommand{\paperTitleLine}{%
  \sbox{\paperTitleBox}{\titlefont\@title}%
  \ifdim\wd\paperTitleBox>\linewidth
    \resizebox{\linewidth}{!}{\usebox{\paperTitleBox}}%
  \else
    \usebox{\paperTitleBox}%
  \fi
}
\patchcmd{\mstitleblock}
  {\titlefont \@title\par}
  {\paperTitleLine\par}
  {}
  {\PackageError{paper}{Unable to fit the title to one line}{Check microsoft.cls title block.}}
\makeatother

\tikzset{
  representation box/.style={draw=msrule,fill=msoffwhite!50,rounded corners=2pt,
    line width=0.6pt,align=center,inner sep=5pt,minimum height=39pt},
  representation arrow/.style={-{Stealth[length=4pt,width=3pt]},
    draw=msdarkgray,line width=0.65pt},
  representation cell/.style={draw=msrule,line width=0.6pt,
    align=center,text width=94pt,minimum height=38pt,inner sep=4pt}
}

\usetikzlibrary{plotmarks}
\newcommand{\plotlegenditem}[3]{%
  \tikz[baseline=-0.5ex]{%
    \draw[color=#1,line width=.7pt] (0,0)--(.36,0);
    \draw[color=#1,mark=#2,mark size=2pt,mark options={fill=#1}]
      plot coordinates {(.18,0)};}\,
  {\footnotesize #3}%
}
\newcommand{\plotlinelegend}[2]{%
  \tikz[baseline=-0.5ex]{\draw[color=#1,line width=.7pt] (0,0)--(.36,0);}\,
  {\footnotesize #2}%
}

\title{Local Affine Quantization for KV Caches: From Shared Ranges to Prediction Error}
\author{Shrey Shah and Rohith Kukkala}
\hypersetup{
  pdftitle={Local Affine Quantization for KV Caches: From Shared Ranges to Prediction Error},
  pdfauthor={Shrey Shah and Rohith Kukkala}
}

\begin{document}

\begin{abstract}
Local four-bit KV-cache quantization preserves language-model quality on
some models and fails severely on others. Across eight models, we find
small value penalties but widely varying key sensitivity. We investigate
a source of this variation: persistent channel offsets that consume a
shared key range. A fixed offset cancels in exact softmax attention, yet
rounding can turn it into position-varying error that changes relative
logits. Native-key measurements show that rare rounding-code changes
account for substantial temporal-error energy. In two biased
architectures, the rotated key-projection bias accounts for nearly all
measured first-layer key energy. Subtracting it before quantization and
restoring it afterward repairs severe four-bit degradation; StableLM also
benefits from tracking its positional trajectory rather than removing
only its fixed mean. To locate the prediction effects, we fit complete
baseline and centred grids before substituting reconstructed outputs on
shifted coordinates or their block neighbours. Shifted-coordinate outputs
suffice for almost all four-bit recovery in Qwen2.5. At two bits,
neighbouring outputs become consequential, with the attribution depending
on the selected coordinates. Local reconstruction error and attention
divergence can improve while prediction loss worsens. Whole-model
comparisons establish a practical limit: centring repairs a retained
channel-grouped layout, while token grouping gives lower loss at two-bit
keys across the tested panel. The study connects shared ranges to
prediction error and separates fixed-offset removal from reconstruction
of a positional component.
\end{abstract}
\maketitle

\section{Introduction}

The KV cache grows with context length and is a major memory cost in
transformer inference~\citep{Liu2024KIVIAK,Hooper2024KVQuantT1}.
Four-bit quantization reduces that cost, but its quality depends on more
than bit width. The coordinates that share a range and the grid used to
represent them can separate an accurate cache from a failed model.
Across eight models, we find that four-bit value quantization incurs at
most $0.19$ perplexity under the tested grids and group sizes, while key
penalties vary by orders of magnitude. Smaller channel groups and affine
grids suffice for several LLaMA and Mistral checkpoints, yet leave severe
degradation in Qwen2.5-1.5B.

This variation raises a question about the key representation: what
does a shared range spend its levels on, and which resulting errors
affect predictions? Persistent channel offsets provide a concrete case.
An offset shared by every visible key cancels from ordinary softmax
attention. If channels with different offsets share a quantization
range, however, that range must cover the separation of their means as
well as their variation across tokens. Rounding can then turn a nearly
constant coordinate into a position-varying error. The error changes
relative attention logits even though the original fixed offset does not.
It can affect the large coordinate itself as well as its block neighbours.

Channel shifting is an established response to separated activation
ranges~\citep{Wei2023OutlierSuppressionPlus,Zhang2025SageAttention,Yue2024WKVQuant}.
We study the connection between that range problem and prediction loss.
The first result identifies a source and a reconstruction. In eligible
biased architectures, the rotated key-projection bias accounts for nearly
all first-layer key energy. Subtracting and restoring this known component
repairs severe four-bit degradation without fitting an activation mean.
Comparing its fixed mean with its positional trajectory separates
ordinary centring from reconstruction of a component that varies with
position. StableLM benefits from the latter even when the fixed offset
has already been removed.

The second result locates the prediction effects of centring. A shift
changes both the shifted coordinates' reconstructed outputs and those of
their neighbours. We fit the complete original and centred grids first,
then substitute either set of outputs while retaining the other.
These interventions reveal when changing the shifted outputs suffices
and when their surrounding reconstruction matters. The four-bit Qwen2.5
failure is largely repaired by changing the shifted outputs alone.
At lower precision, conditional neighbour effects grow, and changing the
selected coordinates changes the attribution. Native-output controls
also distinguish the benefit of restoring native selected outputs
from the effect of replacing them with a centred reconstruction.

Finally, native-key and native-query measurements trace the errors into
attention. Rare rounding-code disagreements carry substantial temporal
error, but neither key MSE nor local attention divergence determines the
direction of a loss change. Whole-model comparisons then test the
practical consequence: when does correcting a channel-grouped cache
remain useful, and when is changing its grouping more effective?
With a common native-key buffer, token grouping gives lower loss at
two-bit keys across all three tested architectures. Positional bias
reconstruction can improve token grouping as well.

The contribution is an empirical account linking local ranges, their
reconstructed outputs, and prediction. The broad survey establishes
the variation to be explained; parameter attribution and controlled
substitutions identify a severe failure and its repair; precision and
grouping comparisons establish the explanation's limits.

\section{Local Ranges and the Choice of Representation}
\label{sec:range_context}

\subsection{Grouping and grid origin are separate choices}

A local quantizer fits one range to a set of cached scalars. Channel
grouping collects neighbouring coordinates within a head at each token;
token grouping collects positions within one head and channel. The former
adapts immediately to each incoming token. The latter separates channels
with different offsets, while requiring a policy for closing groups and
retaining recent native keys. These policies also have different metadata
costs. Per-channel scales can be amortized over positions; small
per-token channel groups pay for metadata at every insertion.

The grid origin is a second choice. A min-offset grid retains the real
group minimum; a zero-preserving affine grid rounds an integer zero point;
a symmetric grid fixes the origin at zero. For $a<0<b$ and inactive scale floors, the four-bit symmetric and
min-offset steps on $[a,b]$ satisfy
\begin{equation}
\frac{\Delta_{\rm sym}}{\Delta_{\rm min}}
=\frac{15}{7}\frac{\max(|a|,|b|)}{b-a}
\in\left[\frac{15}{14},\frac{15}{7}\right].
\label{eq:step_ratio}
\end{equation}
This follows directly from their step definitions. It bounds neither
realized MSE nor model loss. Equal step sizes also need not imply equal
reconstructions: integer zero-point rounding changes the grid origin.
For a one-sided narrow channel, forcing zero into the range can instead
increase the step without this bound. Grouping and origin must therefore
be specified separately, even when both schemes are called affine.

\subsection{A broad four-bit comparison motivates the key-side study}

Table~\ref{tab:survey_sensitivity} quantizes keys and values separately
across eight models. It reports descriptive extrema over symmetric,
min-offset, and zero-preserving grids at channel group sizes $16$ and
$64$. Value penalties remain small throughout this four-bit panel.
Key penalties vary widely, including large failures in the smaller Qwen
models. The result concerns these grids and bit width; it does not imply
that values remain inexpensive at two bits.

\begin{table}[t]
\centering\small
\caption{Four-bit key/value sensitivity on WikiText-103: $30$ windows of $2048$ tokens, with each row's own FP16 control. Value-penalty maxima and key-penalty ranges span three per-block grids and $g\in\{16,64\}$ and may use different arms. These whole-window surveys are separate from causal continuation. Appendix~\ref{app:broad_protocol} gives protocols and sources; $\dagger$ marks the two small-model diagnostics.}
\label{tab:survey_sensitivity}
\begin{tabular}{l|c|c|cc}
\toprule
 & & worst $V$-only & \multicolumn{2}{c}{$K$-only $\Delta$ range} \\
Model & FP16 & $\Delta$PPL & min & max \\
\midrule
LLaMA-2-7B & 5.829 & $+0.017$ & $+0.021$ & $+0.089$ \\
LLaMA-3.1-8B & 6.546 & $+0.034$ & $+0.039$ & $+0.261$ \\
Mistral-7B-v0.1 & 5.669 & $+0.011$ & $+0.010$ & $+0.060$ \\
Qwen3-4B & 13.842 & $+0.101$ & $+0.123$ & $+19.9$ \\
Qwen3-8B & 10.083 & $+0.019$ & $-0.041$ & $+35.4$ \\
Qwen3-14B & 8.918 & $+0.052$ & $-0.090$ & $+0.581$ \\
Qwen3-1.7B$^\dagger$ & 17.098 & $+0.185$ & $+1.032$ & $+3889$ \\
Qwen2.5-1.5B$^\dagger$ & 9.417 & $+0.078$ & $+60.4$ & $+46347$ \\
\bottomrule
\end{tabular}

\end{table}

The grouping sweep in Table~\ref{tab:survey_groups} holds four-bit
precision fixed and varies channel group size under symmetric and
min-offset affine quantization of both keys and values. Smaller groups
give accurate reconstruction on the LLaMA and Mistral checkpoints. They
do not repair Qwen2.5-1.5B: at $g=16$, PPL is $78.9$ under symmetric
and $965$ under min-offset quantization, against $9.42$ for FP16.
Grid choice changes the failure's magnitude without resolving it.
Thus a successful local range on one model does not establish that the
same representation is suitable on another.

\begin{table}[t]
\centering\scriptsize
\setlength{\tabcolsep}{3pt}
\caption{Whole-window survey PPL with four-bit keys and values. Sym: symmetric; Aff: min-offset affine. Both tensors use the stated channel group size, unlike \textsc{KV4-MIX}'s mixed grouping. These within-model configurations neither isolate channel centring nor establish cross-model causal attribution.}
\label{tab:survey_groups}
\begin{tabular}{l|c|cc|cc|cc|cc}
\toprule
 & & \multicolumn{2}{c|}{$g{=}16$} & \multicolumn{2}{c|}{$g{=}32$} & \multicolumn{2}{c|}{$g{=}64$} & \multicolumn{2}{c}{$g{=}128$} \\
Model & FP16 & Sym & Aff & Sym & Aff & Sym & Aff & Sym & Aff \\
\midrule
LLaMA-2-7B & 5.83 & 5.881 & 5.859 & 5.905 & 5.865 & 5.932 & 5.875 & 6.068 & 5.932 \\
LLaMA-3.1-8B & 6.55 & 6.681 & 6.600 & 6.752 & 6.636 & 6.848 & 6.696 & 7.089 & 6.793 \\
Mistral-7B-v0.1 & 5.67 & 5.705 & 5.685 & 5.720 & 5.695 & 5.741 & 5.706 & 5.785 & 5.729 \\
Qwen2.5-1.5B & 9.42 & 78.9 & 965 & 152 & 1969 & 4.4e4 & 1.2e4 & 3.8e4 & 2.2e4 \\
Qwen3-1.7B & 17.10 & 19.6 & 21.6 & 58.2 & 79.7 & 4031 & 1015 & 1.3e4 & 2739 \\
\bottomrule
\end{tabular}

\end{table}

Changing the grouping axis can remove the same range pressure.
With per-channel keys, min-offset calibration at head-wise scale scope
reduces Qwen2.5-1.5B's key-only penalty to $0.152$ PPL. The
zero-preserving alternative at that scope leaves $13.95$ PPL. Sharing
the min-offset scale across heads raises its penalty to $3.719$ PPL
(Appendix~\ref{app:survey_scope}). These comparisons show that origin
and scale scope remain consequential after selecting an axis. They do
not establish that per-channel keys are necessary: centring offers a
different way to reduce the range pressure while retaining channel
groups. The following experiments test that alternative directly.

The survey evaluates whole windows in FP16 on an H100 NVL. Its
per-channel ranges can see the complete window, so those results are
descriptive layout comparisons rather than causal decoding estimates.
The mechanism experiments instead select coordinates on independent
calibration books and score one-token continuation after a common native
prefix. We retain each protocol's own controls and do not pool their
absolute losses. Full protocol details are in
Appendices~\ref{app:broad_protocol} and~\ref{app:protocol}.

\section{Separating Reconstruction Effects}
\label{sec:design}

\subsection{Attention invariance and shared quantization ranges}

Write a key coordinate as $k_{t,c}=\mu_c+u_{t,c}$, where $\mu_c$ is
fixed across positions. For a fixed query $q$, a common visible set
$\mathcal J$, and additive attention biases $\beta_t$, ordinary softmax
satisfies in exact arithmetic~\citep{Namazifar2023BiasTerms}
\begin{equation}
 \operatorname{softmax}_{t\in\mathcal J}
 \left(q^\top(k_t-\mu)/\sqrt d+\beta_t\right)
 =\operatorname{softmax}_{t\in\mathcal J}
 \left(q^\top k_t/\sqrt d+\beta_t\right).
 \label{eq:offset_invariance}
\end{equation}
A channel block $\mathcal B$, however, has range
\[
 w_t=\max_{c\in\mathcal B}(\mu_c+u_{t,c})
     -\min_{c\in\mathcal B}(\mu_c+u_{t,c}).
\]
Subtracting each channel's mean can shrink this range even though the
common vector shift does not affect exact attention. A single scalar
origin for the block cannot remove the separation between its channel
means. This is the range problem addressed by channel-wise shifting.

The relevant attention error is the variation of
$q^\top(\widehat k_t-k_t)/\sqrt d$ across visible positions. Its
constant component cancels by Eq.~\eqref{eq:offset_invariance}.
Unweighted key MSE retains that component and also ignores the query
direction. Local attention divergence further depends on the native
attention distribution; its consequences for model loss depend on
values and later computation. These quantities describe different
parts of the computation. To assess predictions, we intervene on the
reconstructed keys and measure the resulting loss.

\subsection{Complete grids before output substitutions}

Our reference layout, \textsc{KV4-MIX}, uses zero-preserving four-bit
keys in contiguous groups of $g=16$ channels and zero-preserving
four-bit values in one group per head and token. Keys enter the
quantizer after key normalization, when present, and rotary position
embeddings (RoPE)~\citep{Su2024RoFormer}. The native grouped-query head mapping is
retained~\citep{Ainslie2023GQATG}. Alongside the reference key grid, we
test min-offset and symmetric grids with the same channel grouping.
They differ in their origins and endpoint representation: min-offset
uses the real group minimum, while the other grids represent zero
explicitly. Appendix~\ref{app:grids} gives the exact grids and casts.

Let $S$ be a fixed set of persistent coordinates, $N$ their unselected
neighbours in touched blocks, and $U$ all coordinates in untouched
blocks. With $\mu_S$ equal to the prefix mean on $S$ and zero elsewhere,
form the complete reconstructions
\begin{equation}
 B=Q(K),\qquad C=Q(K-\mathbf1\mu_S^\top)+\mathbf1\mu_S^\top,
 \qquad F=K.
 \label{eq:reconstructions}
\end{equation}
The factorial selects $B_SB_N$, $C_SB_N$, $B_SC_N$, or $C_SC_N$,
always retaining $B_U$. Native selected-coordinate controls use
$F_SB_N$ and $F_SC_N$. Full centring subtracts every channel's mean
and is a separate comparison; it is not the factorial's joint substitution.
The neighbours' inputs are unchanged in $C$: their new outputs arise
entirely from fitting a grid after shifting $S$.

\begin{figure}[t]
\centering
\begin{subfigure}[t]{\linewidth}
\caption{Coordinate shifts with a shared block grid}
\label{fig:representation_shift}
\centering
\begin{tikzpicture}[x=1pt,y=1pt,font=\footnotesize,text=msblueblack]
  \node[representation box,text width=61pt] (native) at (34,0)
    {Native key\\[3pt]$k_t$};
  \node[representation box,text width=75pt] (residual) at (144,0)
    {Residual\\[3pt]$k_t-a_t$};
  \node[representation box,text width=131pt,minimum height=48pt] (grid) at (280,0)
    {Fit and apply $Q_g$\\[3pt]Range of all $16$ channels\\One scale; one offset};
  \node[representation box,text width=81pt] (output) at (424,0)
    {Reconstruction\\[3pt]$\widehat{k}_t$};
  \draw[representation arrow] (native.east) -- node[above=3pt] {$-a_t$} (residual.west);
  \draw[representation arrow] (residual.east) -- (grid.west);
  \draw[representation arrow] (grid.east) -- node[above=3pt] {$+a_t$} (output.west);
\end{tikzpicture}

\smallskip
{\footnotesize
Each coordinate has its own shift: $\widehat{k}_t=Q_g(k_t-a_t)+a_t$.\\[3pt]
The fitted grid is shared by selected coordinates and their block neighbours.\par}
\end{subfigure}

\medskip
\begin{subfigure}[t]{\linewidth}
\caption{Output choices after fitting complete grids}
\label{fig:representation_outputs}
\centering
\begin{tikzpicture}[x=1pt,y=1pt,font=\footnotesize,text=msblueblack]
  \node[representation box,text width=164pt,minimum height=31pt] (baseline) at (91,0)
    {$B=Q_g(k_t)$};
  \node[representation box,text width=164pt,minimum height=31pt,
    draw=msdata6,fill=msfill6!12] (centred) at (91,-55)
    {$C=Q_g(k_t-\mu_S)+\mu_S$};
  \draw[draw=msdarkgray,line width=0.65pt]
    (baseline.east) -- (198,0) -- (198,-55) -- (centred.east);
  \draw[representation arrow] (198,-27.5) -- (243,-27.5);
  \node[align=center] at (220,1) {Copy\\outputs};
  \node[font=\footnotesize\bfseries] at (218,-43) {No refit};
  \node[representation cell] at (304,0)
    {\textcolor{msdarkgray}{\textbf{Baseline}}\\[4pt]$B_S\ B_N$};
  \node[representation cell] at (416,0)
    {\textcolor{msdata1}{\textbf{Selected}}\\[4pt]$C_S\ B_N$};
  \node[representation cell] at (304,-55)
    {\textcolor{msdata3}{\textbf{Neighbours}}\\[4pt]$B_S\ C_N$};
  \node[representation cell] at (416,-55)
    {\textcolor{msdata6}{\textbf{Joint}}\\[4pt]$C_S\ C_N$};
\end{tikzpicture}

\smallskip
{\footnotesize
$\mu_S$: fixed prefix mean on $S$; zero elsewhere.\\[3pt]
$S$: selected coordinates. $N$: neighbours in touched blocks. Retain $B_U$ elsewhere.\par}
\end{subfigure}

\caption{Coordinate shifts and output substitutions. (a) Subtract and restore the same coordinate-specific shift $a_t$ around quantization; each block fits one uniform grid to all $g=16$ channels, sharing its scale and offset. (b) The fixed prefix mean $\mu_S$ shifts only selected coordinates. Fit both complete grids before choosing baseline ($B$) or centred ($C$) outputs on selected coordinates $S$, neighbours $N$, or both; retain $B_U$ in untouched blocks. Output choice neither removes coordinates from a grid nor refits it.}
\label{fig:representation_schematic}
\end{figure}
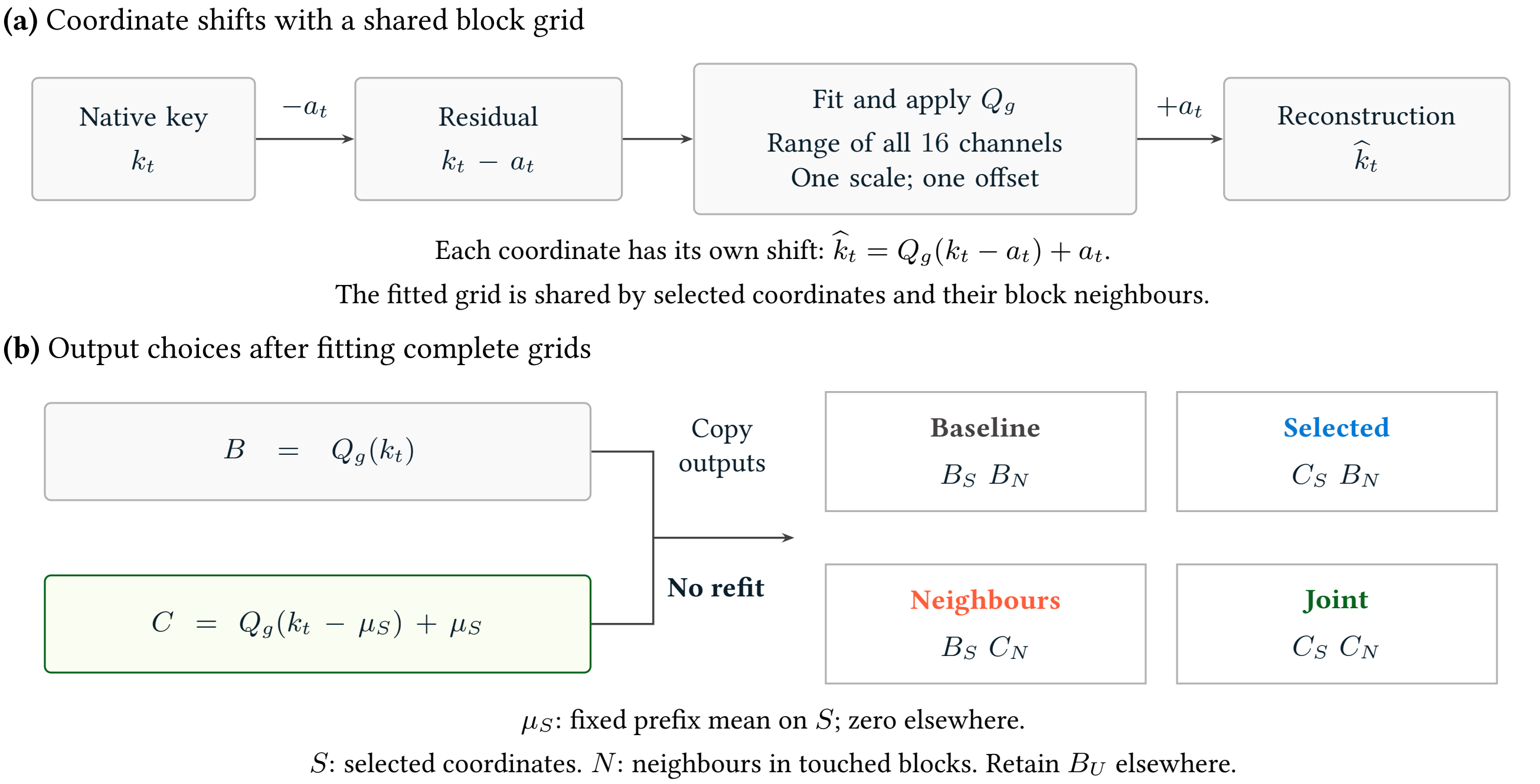

The native-selected control $F_SB_N$ retains native selected outputs
while $B_N$ still comes from the complete original grid
(Figure~\ref{fig:representation_schematic}). Comparing it with
$B_SB_N$ changes the selected reconstruction while preserving the
selected inputs' influence on the neighbours' grid.

Let $L_{XY}$ denote mean token negative log-likelihood (NLL) under
selected source $X$ and neighbour source $Y$. Selected-only,
neighbour-only, and joint gains are $L_{BB}-L_{CB}$,
$L_{BB}-L_{BC}$, and $L_{BB}-L_{CC}$. We also measure the neighbour
gain after selected outputs are centred or native. These are
conditional intervention effects for the specified coordinates,
grids, and model computation. They can be negative, and interactions
prevent a unique additive allocation of loss. Selected-only recovery
close to the joint recovery establishes sufficiency under that
hybrid; it does not assign a fixed fraction of total quantization
loss to the selected coordinates.

\subsection{Calibration and causal continuation}

Controlled experiments use Qwen2.5-1.5B, StableLM-2-1.6B,
Qwen3-1.7B, and a Qwen2.5-7B replication. Eight PG19 calibration books
select persistent coordinates independently of evaluation loss: the
maximum across books of absolute temporal mean divided by sample
standard deviation must exceed $5$. First-layer masks contain $44/256$
coordinates in Qwen2.5-1.5B, $686/2048$ in StableLM, and $34/1024$ in
Qwen3. Selector comparisons vary this threshold, the calibration books,
and coordinate identity (Appendix~\ref{app:mask_robustness}).

Evaluation uses eight disjoint PG19 books and thirty nonoverlapping
$2048$-token WikiText-103 test windows. A native FP16 prefix of $128$
tokens supplies each window's fixed centring mean. We score $1920$
labels under a common schedule: one native-prefix prediction and $1919$
one-token continuation predictions. First-layer interventions retain
native values and all other layers' keys, so incoming keys and queries
at the intervened layer agree across arms. Whole-model experiments
instead quantize keys and values in every layer; later inputs then
respond to earlier quantization. All arms have contemporaneous FP16
controls. Appendix~\ref{app:protocol} gives checkpoints, masks, and
execution details.

Loss is negative log-likelihood (NLL) in nats per token. Unless stated
otherwise, intervals are paired, pointwise $95\%$ intervals from
$20{,}000$ text-bootstrap resamples. Selector and whole-model comparisons
also use approximate simultaneous intervals for declared contrast
families. A WikiText sensitivity analysis resamples six consecutive
blocks of five windows. These intervals condition on the calibration
books and masks; the blocks need not be independent
(Appendix~\ref{app:v5_statistics}). Quality experiments reconstruct
FP16 tensors before ordinary attention, with FP32 range and mean
arithmetic and FP64 loss accumulation. Packed execution is measured
separately in Section~\ref{sec:packed}.

\section{Projection Bias as a Source of Persistent Offsets}
\label{sec:offset_source}

\subsection{The rotated key-projection bias}

Let $h_t$ be the input to a head's key projection, after input
normalization. If no nonlinear key normalization intervenes between
a biased linear projection and RoPE, then in exact arithmetic
\begin{equation}
 k_t=R_t(W_Kh_t+b_K)=R_tW_Kh_t+R_tb_K.
 \label{eq:bias_decomposition}
\end{equation}
The Qwen2.5 and StableLM checkpoints satisfy this architectural
condition. The magnitude of the parameter component relative to the
input-dependent component is an empirical property of each layer.

\begin{figure}[t]
\centering
\begin{subfigure}[t]{.485\linewidth}
\caption{Qwen2.5-1.5B}
\label{fig:bias_qwen25_1p5b}
\centering
\includegraphics[width=\linewidth]{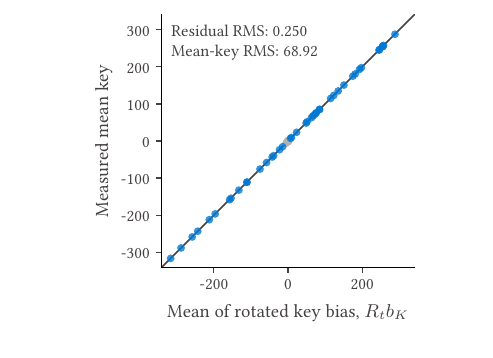}
\end{subfigure}
\hfill
\begin{subfigure}[t]{.485\linewidth}
\caption{StableLM-2-1.6B}
\label{fig:bias_stablelm2}
\centering
\includegraphics[width=\linewidth]{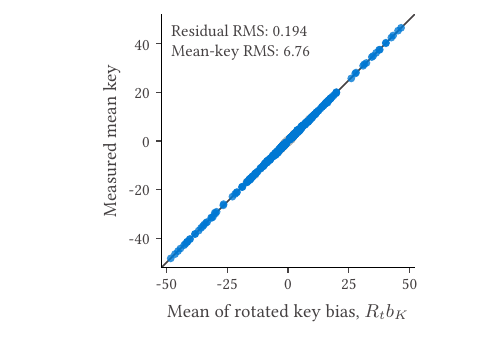}
\end{subfigure}\par\smallskip
\plotlinelegend{msdarkgray}{Identity}
\quad
\plotlegenditem{mscoolgray}{*}{Other coordinates}
\quad
\plotlegenditem{msdata1}{*}{Selected coordinates}
\caption{Key-projection bias predicts large first-layer key means without a fitted coefficient. Each KV-head/channel point compares native temporal means with means of $R_tb_K$ over eight $2048$-token PG19 calibration books. Analytic FP64 RoPE is compared with native FP16 keys. Residual root-mean-square (RMS) error measures temporal-mean vector differences, not tokenwise residuals.}
\label{fig:architecture_bias}
\end{figure}

Figure~\ref{fig:architecture_bias} compares first-layer temporal means
with the means predicted from $R_tb_K$, without fitting a coefficient.
The correspondence holds on calibration text and all $38$ evaluation
texts. Subtracting the analytic rotated bias from captured native
keys leaves only $0.0254\%$ of their squared energy in Qwen2.5-1.5B
and $0.503\%$ in StableLM-2-1.6B. These tokenwise residual fractions
are distinct from the figure's temporal-mean residuals. The attribution
uses ideal FP64 rotary arithmetic against native FP16 keys. The
$44$ selected Qwen2.5-1.5B coordinates contain $99.96\%$ of first-layer
key-bias energy, linking this parameter source to the selected coordinates in our factorial.

The largest first-layer bias coordinates rotate slowly in
Qwen2.5-1.5B and are mostly unrotated in StableLM. This accounts for
their large means and small temporal variation, without implying
that a slowly rotating component cancels from attention. Qwen3 has
persistent coordinates despite having no query/key projection bias
and applying Q/K RMSNorm before RoPE. Appendix~\ref{app:identities}
gives the rotary calculation and the different bias-energy profiles
across model depth.

\subsection{Reconstructing the parameter component}
\label{sec:repair}

The known component supplies a reconstruction intervention separate
from the empirical-mean factorial. Let $\mu$ be a layer's fixed mean
over its first $128$ native keys. Prefix-mean and parameter
reconstruction respectively use
\begin{equation}
 \widehat k_t^{\rm mean}=Q(k_t-\mu)+\mu,
 \qquad
 \widehat k_t^{\rm bias}=Q(k_t-R_tb_K)+R_tb_K.
 \label{eq:shift_reconstructions}
\end{equation}
Restoration retains the original component; the position-dependent
$R_tb_K$ generally cannot be omitted by fixed-shift invariance.
The parameter representation requires no activation-mean calibration,
while the quantizer still fits a range to each residual group.

Under the same first-layer protocol, parameter reconstruction brings
NLL within $0.0004$ nats of FP16 in both biased architectures, under
every grid and corpus. With keys and values quantized throughout
Qwen2.5-1.5B, zero-preserving WikiText NLL falls from $9.1162$ to
$2.2135$, against $2.1986$ for FP16. The $7$B all-layer penalties
fall to $0.0090$ nats on PG19 and $0.0098$ on WikiText. This is a
whole-model result and does not localize the remaining error by depth.

Parameter reconstruction also has lower NLL than prefix centring
in every StableLM grid, corpus, and scope comparison, with all twelve
paired intervals excluding zero. Qwen's differences are smaller and
can favour prefix centring, as in the first-layer PG19 min-offset
comparison. These shifts differ in both their
source and their positional variation; the next controls separate
the two choices.

Appendices~\ref{app:bias_reconstruction} and~\ref{app:complete_interventions}
specify the arithmetic and report absolute losses and matched
subtract/add controls that omit quantization.

\subsection{Mean removal and positional tracking}
\label{sec:tracking}

Write $s_t=R_tb_K$ and let its fixed prefix mean be
\[
 c=\frac1{128}\sum_{u<128}s_u.
\]
Comparing $Q(k_t-c)+c$ with $Q(k_t-s_t)+s_t$ holds the parameter
source fixed and tests the benefit of following its trajectory.
The tests quantize every layer in both smaller biased models under
all three grids and both corpora.

StableLM benefits from following the trajectory: replacing $c$ by
$s_t$ lowers NLL on every evaluation text under every grid. Aggregate
reductions are $0.100$--$0.176$ nats on PG19 and $0.0247$--$0.0539$
on WikiText, with all six paired intervals excluding zero.
The mean of the parameter component alone does not account for this
improvement; its positional trajectory also matters.

In Qwen2.5-1.5B, the fixed parameter mean captures most of the severe
failure's recovery. Tracking adds smaller gains, and three of
six paired intervals include zero. Appendix~\ref{app:tracking}
reports the complete shift comparisons, including a hybrid that
also removes the residual prefix mean, cast-only controls, and
interventions retaining native values or first-layer keys.

Positional tracking also remains effective farther into the continuation.
On seven held-out PG19 books, StableLM's NLL advantage over the fixed
parameter-prefix shift nearly doubles, from $0.1366$ nats/token at
$2048$ tokens to $0.2606$ at $4096$ tokens, with an increase on every
book. In Qwen2.5, the corresponding advantage increases from $0.0010$
at $2048$ tokens to $0.0123$ at $16384$ tokens on seven matched books.
Table~\ref{tab:tracking_length} gives the paired increases and their
adjusted intervals. Each endpoint scores the final $512$ labels of
the same book continuations under min-offset K4/V4. The fixed shift
remains the mean of the parameter trajectory over the native prefix.

\begin{table}[t]
\centering\small
\setlength{\tabcolsep}{4pt}
\caption{Positional tracking versus the fixed parameter-prefix shift at matched endpoints: $G(T)$ is fixed-minus-positional NLL (nats/token) at $T$. Paired-increase intervals use a three-comparison Bonferroni adjustment for nominal $95\%$ family coverage. Appendix~\ref{app:tracking_length} gives protocols, absolute losses, per-book changes and arithmetic controls.}
\label{tab:tracking_length}
\begin{tabular}{lrrrrl}
\toprule
Model & Books & $T$ & $G(2\mathrm K)$ & $G(T)$ & Increase [adjusted interval] \\
\midrule
StableLM & 7 & $4$K & 0.1366 & 0.2606 & $+0.1239\;[+0.0615, +0.1958]$ \\
Qwen2.5 & 7 & $16$K & 0.0010 & 0.0123 & $+0.0113\;[+0.0008, +0.0234]$ \\
\bottomrule
\end{tabular}

\end{table}

\section{Which Reconstructed Outputs Affect Prediction?}

\subsection{Shifted outputs suffice for the severe four-bit repair}

In Qwen2.5-1.5B, changing selected outputs alone lowers first-layer
zero-preserving NLL from $9.037$ to $2.205$, close to the FP16 loss of
$2.199$. Selected-only recovery is nearly as large as joint recovery
across all three grids and both corpora. The same ordering holds in
Qwen2.5-7B, where selected-only loss is within $0.0124$ nats of joint
repair on both corpora. Thus the severe four-bit failure cannot be
attributed solely to the reconstruction of the selected coordinates'
neighbours. Min-offset endpoint representation also leaves errors on
interior selected coordinates (Appendix~\ref{app:complete_interventions}).

The neighbours still matter conditionally. On Qwen2.5-1.5B WikiText,
their substitution alone hurts under zero-preserving and symmetric
quantization. Once selected outputs are centred or native, the same
substitution helps under all three grids, by $0.0062$--$0.0194$ nats,
with all paired intervals above zero. Selected-only recovery therefore
coexists with a smaller useful change to the surrounding outputs.

\subsection{Lower precision exposes the surrounding reconstruction}
\label{sec:precision}

\begin{table}[t]
\centering\small
\setlength{\tabcolsep}{4pt}
\caption{First-layer WikiText NLL and conditional neighbour gain (nats/token). Layer-$0$ min-offset keys use $g=16$; values and other keys remain FP16. $BB$: uncentred; $CB$: selected outputs changed; $BC$: neighbours changed; $CC$: both; $FB$: native selected outputs with baseline neighbours; Full: all coordinates centred. The last column gives neighbour gain after changing selected outputs. Appendix~\ref{app:precision} covers both corpora and all paired intervals.}
\label{tab:precision_context}
\begin{tabular}{rrrrrrrr}
\toprule
Bits & Baseline & Selected & Neighbours & Both & Native $S$ & Full & Neighbour gain \\
& $BB$ & $CB$ & $BC$ & $CC$ & $FB$ & centring & $L_{CB}-L_{CC}$ \\
\midrule
\multicolumn{8}{l}{Qwen2.5-1.5B (FP16: $2.1986$)}\\
4 & $6.9397$ & $2.2181$ & $6.7683$ & $2.1987$ & $2.2180$ & $2.1986$ & $+0.0194$ \\
3 & $9.0312$ & $2.4001$ & $9.0270$ & $2.1992$ & $2.3809$ & $2.1996$ & $+0.2008$ \\
2 & $9.0292$ & $4.5744$ & $8.9178$ & $2.2028$ & $4.3818$ & $2.2026$ & $+2.3716$ \\
\midrule
\multicolumn{8}{l}{StableLM-2-1.6B (FP16: $2.1852$)}\\
4 & $2.2137$ & $2.1923$ & $2.2084$ & $2.1874$ & $2.1921$ & $2.1886$ & $+0.0050$ \\
3 & $2.2542$ & $2.2226$ & $2.2507$ & $2.2019$ & $2.2216$ & $2.2036$ & $+0.0206$ \\
2 & $2.3471$ & $2.3118$ & $2.3243$ & $2.2748$ & $2.3192$ & $2.2817$ & $+0.0370$ \\
\midrule
\multicolumn{8}{l}{Qwen3-1.7B (FP16: $2.7972$)}\\
4 & $2.9901$ & $2.9651$ & $2.9183$ & $2.8976$ & $2.9199$ & $2.7993$ & $+0.0675$ \\
3 & $3.2047$ & $3.2908$ & $3.1940$ & $3.2432$ & $2.8616$ & $2.8189$ & $+0.0476$ \\
2 & $5.8490$ & $4.5696$ & $5.6101$ & $4.6653$ & $3.2064$ & $3.0935$ & $-0.0957$ \\
\bottomrule
\end{tabular}

\end{table}

\begin{figure}[t]
\centering
\plotlegenditem{msdata1}{*}{Selected only}
\quad
\plotlegenditem{msdata3}{square*}{Neighbours only}
\quad
\plotlegenditem{msdata6}{triangle*}{Joint repair}
\par\smallskip
\begin{subfigure}[t]{.322\linewidth}
\caption{Qwen2.5-1.5B, PG19}
\label{fig:precision_qwen25_1p5b_pg19_evaluation}
\centering
\includegraphics[width=\linewidth]{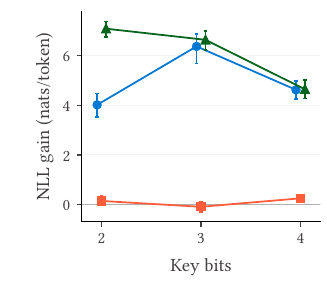}
\end{subfigure}
\hfill
\begin{subfigure}[t]{.322\linewidth}
\caption{StableLM-2-1.6B, PG19}
\label{fig:precision_stablelm2_pg19_evaluation}
\centering
\includegraphics[width=\linewidth]{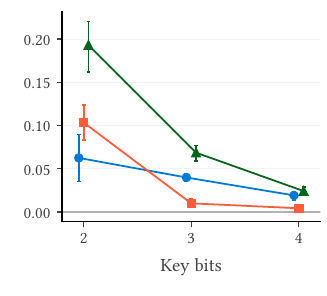}
\end{subfigure}
\hfill
\begin{subfigure}[t]{.322\linewidth}
\caption{Qwen3-1.7B, PG19}
\label{fig:precision_qwen3_1p7b_pg19_evaluation}
\centering
\includegraphics[width=\linewidth]{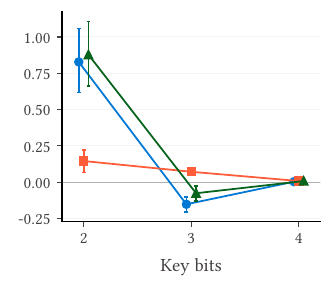}
\end{subfigure}
\par\medskip
\begin{subfigure}[t]{.322\linewidth}
\caption{Qwen2.5-1.5B, WikiText}
\label{fig:precision_qwen25_1p5b_wikitext_evaluation}
\centering
\includegraphics[width=\linewidth]{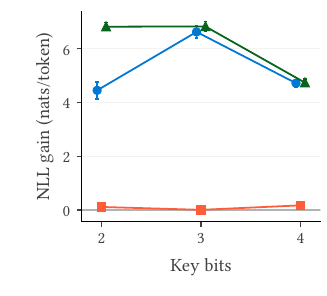}
\end{subfigure}
\hfill
\begin{subfigure}[t]{.322\linewidth}
\caption{StableLM-2-1.6B, WikiText}
\label{fig:precision_stablelm2_wikitext_evaluation}
\centering
\includegraphics[width=\linewidth]{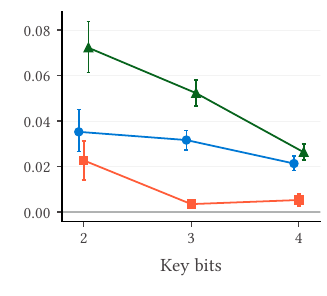}
\end{subfigure}
\hfill
\begin{subfigure}[t]{.322\linewidth}
\caption{Qwen3-1.7B, WikiText}
\label{fig:precision_qwen3_1p7b_wikitext_evaluation}
\centering
\includegraphics[width=\linewidth]{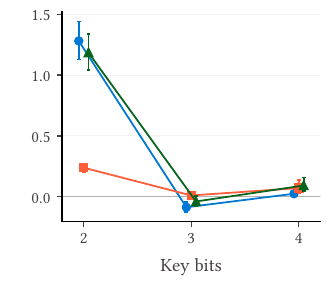}
\end{subfigure}
\caption{Selected-only, neighbour-only and joint NLL gains relative to each precision's uncentred baseline. Positive gains lower loss; bars are paired pointwise $95\%$ text-bootstrap intervals. Panels use separate linear vertical scales. First-layer min-offset keys use $g=16$; values and other keys remain FP16. Masks and texts are fixed across precisions. Selected and joint gains separate at two bits in Qwen2.5; Qwen3's selected effect changes sign.}
\label{fig:precision}
\end{figure}

Holding the masks, texts, and groups fixed while reducing key precision
changes this balance (Table~\ref{tab:precision_context};
Figure~\ref{fig:precision}). At two bits on Qwen2.5-1.5B WikiText,
selected-only NLL is $4.5744$, compared with $2.2028$ after joint repair
and $2.1986$ for FP16. The conditional neighbour gain grows from
$0.0194$ nats at four bits to $2.3716$ at two bits. Its paired increase
is $2.35$ nats $[2.03,2.70]$ on WikiText and $3.04$ $[2.78,3.27]$
on PG19. Native-selected controls retain substantial two-bit neighbour
gains as well. StableLM also has a larger conditional neighbour gain
at two than at four bits, with both paired intervals excluding zero.

Persistence alone does not specify a beneficial reconstruction.
At three bits on Qwen3 WikiText, native selected outputs lower NLL
from $3.2047$ to $2.8616$, whereas their centred reconstruction raises
it to $3.2908$, with identical neighbours. PG19 has the same ordering.
Native restoration helps, whereas the centred reconstruction hurts. Full centring improves loss at all three precisions,
including this case. Appendix~\ref{app:precision} reports the complete
precision comparison and its uncertainty.

\subsection{The selected set bounds the attribution}
\label{sec:mask_sensitivity}

Lowering Qwen2.5's persistence threshold from $5$ to $2$ expands the
first-layer mask from $44$ to $54$ coordinates. At two bits on
WikiText, selected-only NLL falls from $4.5744$ to $2.6253$, while
joint NLL changes little ($2.2028$ to $2.2017$). The approximately
$1.95$-nat transfer remains resolved under the simultaneous and
blocked analyses and on PG19. In Qwen3, thresholds $2$ and $3$ reverse
the harmful three-bit selected effect seen at threshold $5$, while
replacement calibration books do not. Changing the mask changes both
the centring intervention and the partition used for attribution.
The effects belong to that specified intervention; neither group has
an intrinsic share of loss. Appendix~\ref{app:selector_details} gives
selector, random-mask, group-size, and depth comparisons.

\section{From Persistent Inputs to Varying Quantization Error}
\label{sec:attention_error}

\begin{figure}[t]
\centering
\begin{subfigure}[t]{.38\linewidth}
\caption{Zero-preserving}
\label{fig:temporal_zp}
\centering
\includegraphics[width=\linewidth]{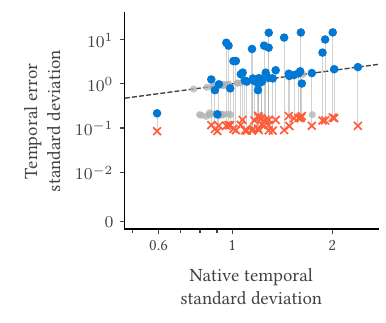}
\end{subfigure}
\hfill
\begin{subfigure}[t]{.29\linewidth}
\caption{Min-offset}
\label{fig:temporal_minoffset}
\centering
\includegraphics[width=\linewidth]{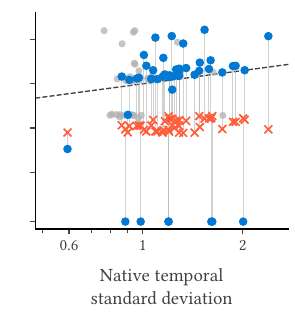}
\end{subfigure}
\hfill
\begin{subfigure}[t]{.29\linewidth}
\caption{Symmetric}
\label{fig:temporal_sym}
\centering
\includegraphics[width=\linewidth]{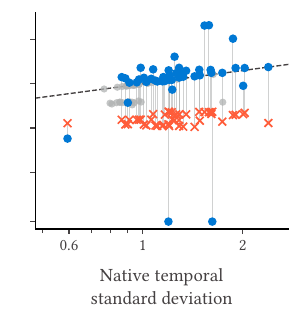}
\end{subfigure}\par\smallskip
\plotlegenditem{mscoolgray}{*}{Neighbours: uncentred}
\quad
\plotlegenditem{msdata1}{*}{Selected: uncentred}
\quad
\plotlegenditem{msdata3}{x}{Selected: centred}
\caption{First-layer temporal key error in Qwen2.5-1.5B. Each head/channel point pools within-text variances over all $30$ WikiText windows before taking the square root; errors are demeaned within each text. All $44$ independently selected coordinates and $36$ unselected block neighbours are shown. Vertical lines join baseline and centred selected outputs. Above the dashed identity line, error exceeds native variability: $34$, $34$, and $35$ selected coordinates under the respective baseline grids, versus none after centring. The linear vertical segment below $0.01$ retains zero-error endpoints.}
\label{fig:temporal_error}
\end{figure}

A constant key shift cancels from attention, but its quantization
error need not be constant. Figure~\ref{fig:temporal_error} removes
each error's within-text constant component and compares the remaining
temporal variability with that of the native key. For most selected
Qwen2.5-1.5B coordinates, baseline error varies more than the original
signal does. Centring sharply reduces it under all three grids,
although some exactly represented endpoints acquire a small error.
The coordinates associated with the large offsets can themselves
suffer from the coarse range they help create.

Two rounding effects make such variation possible. Changing block extrema
move the fitted grid, so even a constant maximum can reconstruct
differently across positions under the zero-preserving rule. Small
native fluctuations can also change the quantization code. Write a
position's affine grid as $Q_t(x)=\Delta_t c_t(x)+o_t$, where $c_t(x)$
is its integer code. For a fixed reference $\bar k$, let
$u_t=k_t-\bar k$, $e_t=Q_t(k_t)-k_t$, and
$p_t=Q_t(\bar k)-\bar k$. Before the final dtype cast,
\begin{equation}
 e_t-p_t=\Delta_t[c_t(k_t)-c_t(\bar k)]-u_t.
 \label{eq:code_residual}
\end{equation}
Equal codes leave only $-u_t$; a one-code disagreement introduces a
full grid step. Min-offset quantization represents endpoints exactly
in real arithmetic when the scale floor is inactive; interior coordinates
still round on the shared grid.
The step and code boundaries change with precision, so an interior
coordinate's reconstruction error need not decrease monotonically
with the number of bits.

The native-key measurements distinguish these effects. Applying each
native grid to the constant full-window channel mean accounts for little of
Qwen2.5-1.5B's temporal error. Among its $33$ selected coordinates
that never reach a native block endpoint, the key and its mean receive
different min-offset codes in only $2.91\%$ of WikiText events, yet
those events carry $60.00\%$ of temporal-error squared energy.
Every disagreement is one code. The corresponding PG19 fraction is
$61.19\%$. These errors arise before the final FP16 cast.
Appendix~\ref{app:arithmetic} gives the fixed-input probes, other grids,
endpoint example, and casting controls.

Native-query measurements connect the reconstruction errors to attention.
We project key error onto the native query, remove its constant component
across visible keys, and measure projected MSE and attention KL. The
min-offset diagnostic evaluates the same reconstructions and precisions
as Section~\ref{sec:precision}. At two bits on Qwen2.5-1.5B WikiText,
the conditional neighbour substitution reduces projected MSE from
$445.7$ to $16.06$ and KL from $19.00$ to $0.390$, alongside the NLL
reduction from $4.5744$ to $2.2028$. Both local metrics and NLL show
larger conditional improvements at two and three bits than at four
bits under pointwise paired comparisons.

Improving the local metrics does not guarantee an improvement in
prediction. At three bits on Qwen3 WikiText, selected substitution
reduces projected MSE by $1.22$ and KL by $0.127$, yet increases NLL
by $0.0861$ nats. StableLM at two bits gives the reverse ordering:
both local errors increase while NLL falls by $0.0353$ nats. Both
patterns hold on PG19, with all corresponding pointwise intervals
excluding zero. Local errors describe the attention distribution on
native inputs; values and later computation determine its consequences
for prediction. Appendix~\ref{app:minoffset_attention} gives both
corpora, and Appendix~\ref{app:projected_interaction} derives the
projected-error interaction between coordinate groups.

\section{Representation Choices in the Whole Model}
\label{sec:whole_quantization}

\subsection{Repair across layers}

Whole-model interventions apply each output policy in every layer,
using its calibrated mask and quantizing values as well. Complete grids
are fitted before choosing outputs within an arm; later-layer inputs
respond to earlier quantization. These are therefore policy comparisons
rather than isolated first-layer effects. Table~\ref{tab:whole_wikitext}
reports all five key/value precision pairs. Primary effects and paired
precision changes use the $30$-contrast simultaneous family in
Appendix~\ref{app:v5_statistics}.

\begin{table}[t]
\centering\small
\setlength{\tabcolsep}{4.5pt}
\caption{Whole-model WikiText NLL (nats/token) across key/value precisions. Every layer uses min-offset channel-$16$ keys and its original threshold-$5$ mask; values use zero-preserving per-head/token grids. $BB,CB,BC,CC,FB$: Table~\ref{tab:precision_context}'s output sources; Full: all coordinates centred. All rows include later-layer feedback. Appendix~\ref{app:whole_precision} gives PG19 losses and paired uncertainty.}
\label{tab:whole_wikitext}
\begin{tabular}{@{}rrrrrrr@{}}
\toprule
K/V & BB & CB & BC & CC & FB & Full \\
\midrule
\multicolumn{7}{l}{\textbf{Qwen2.5-1.5B}; FP16 = 2.1986} \\
4/4 & 6.9991 & 2.2433 & 6.8003 & 2.2141 & 2.2416 & 2.2122 \\
2/4 & 9.2057 & 5.9500 & 9.1272 & 2.5192 & 5.6666 & 2.4941 \\
3/4 & 9.0524 & 2.5100 & 9.0895 & 2.2435 & 2.4721 & 2.2426 \\
2/2 & 9.8291 & 7.7236 & 9.2916 & 4.0335 & 7.5175 & 4.1008 \\
3/3 & 9.2506 & 2.6076 & 9.2903 & 2.2771 & 2.5874 & 2.2741 \\
\midrule
\multicolumn{7}{l}{\textbf{StableLM-2-1.6B}; FP16 = 2.1852} \\
4/4 & 2.2566 & 2.2294 & 2.2440 & 2.2164 & 2.2275 & 2.2305 \\
2/4 & 5.1982 & 5.2186 & 4.9295 & 4.8693 & 5.0858 & 4.7434 \\
3/4 & 2.5993 & 2.5285 & 2.5103 & 2.4075 & 2.5157 & 2.4680 \\
2/2 & 5.5242 & 5.5556 & 5.3378 & 5.2770 & 5.4299 & 5.0967 \\
3/3 & 2.6207 & 2.5460 & 2.5341 & 2.4303 & 2.5272 & 2.4891 \\
\midrule
\multicolumn{7}{l}{\textbf{Qwen3-1.7B}; FP16 = 2.7972} \\
4/4 & 3.0573 & 3.0441 & 2.9838 & 2.9633 & 3.0054 & 2.8020 \\
2/4 & 10.2127 & 9.9372 & 8.0119 & 7.6437 & 7.7756 & 5.0265 \\
3/4 & 4.2776 & 4.5236 & 3.5270 & 3.6471 & 3.3808 & 3.1149 \\
2/2 & 10.2431 & 9.7545 & 8.7004 & 8.4504 & 8.5265 & 5.6733 \\
3/3 & 4.4205 & 4.7011 & 3.6011 & 3.7519 & 3.4551 & 3.1085 \\
\bottomrule
\end{tabular}
\end{table}

The large two-bit conditional neighbour effect persists in Qwen2.5.
At K2/V4 on WikiText, selected-only NLL is $5.9500$, compared with
$2.5192$ after joint reconstruction and $2.1986$ for FP16. The
conditional neighbour gain exceeds its K4/V4 counterpart by $3.402$
nats $[2.955,3.848]$, also resolved on PG19 and under WikiText
blocking. Joint reconstruction nevertheless leaves a substantial native
loss gap, which grows further when values also use two bits.

First-layer findings need not carry over unchanged. Qwen3's selected
reconstruction remains harmful at three-bit keys on both corpora, while
its K2/V4 conditional neighbour substitution helps, reversing the
isolated first-layer WikiText direction. StableLM's two-bit selected
effects also fail to retain their positive first-layer estimates.
Appendix~\ref{app:whole_precision} gives all arms, value-precision
comparisons, native-selected controls, and uncertainty.

\subsection{Representation choices}
\label{sec:layouts}

Token grouping fits each channel's range across positions. A fixed
channel offset then translates the min-offset grid without changing
its reconstruction error in exact arithmetic. Each range contains one
channel, so offsets of different channels no longer compete for its
quantization levels. We compare channel groups of $16$ with token
groups of $32$, holding the $R=128$ native-key buffering schedule fixed.
The closing query reads native keys; later queries read the sealed
reconstruction. Grouping axis, group size, and storage cost still differ.

At K2/V4, token grouping has lower NLL than fully centred channel
grouping in all three models on both corpora, with simultaneous
representation-family intervals excluding zero, including WikiText
blocking. On WikiText, the losses are $2.2636$ versus $2.3241$ in
Qwen2.5, $2.2356$ versus $3.5697$ in StableLM, and $2.8583$ versus
$3.4177$ in Qwen3. Matching the native buffer therefore does not remove
these differences. This ordering is not universal: at K4/V4, fully
centred buffered channels outperform token grouping on Qwen3 WikiText
by $0.0262$ nats $[0.0096,0.0429]$, also resolved under blocking.

Positional bias reconstruction can improve token grouping too.
At K2/V4 and K2/V2 it lowers loss in both eligible models on both
corpora, with all simultaneous intervals excluding zero under both
text and WikiText block analyses. At K2/V4 on WikiText, NLL falls
from $2.2636$ to $2.2509$ in Qwen2.5 and from $2.2356$ to $2.2220$
in StableLM. Four-bit token-bias differences are unresolved throughout.
These controls distinguish removal of fixed channel offsets from
reconstruction of a position-dependent component.

Appendix~\ref{app:whole_precision} gives every common-buffer
representation and its absolute loss. Separate pre-RoPE tests retain
uncentred degradation in both biased models; subtracting the static
projection bias repairs it (Appendix~\ref{app:layouts}).

\subsection{Generation}
\label{sec:generation}

Generation after native prefill evaluates $150$ LongBench examples per
Qwen checkpoint, with $30$ examples from each of five tasks and prompts
of $1192$--$17{,}929$ tokens~\citep{Bai2024LongBench}.
Parameter reconstruction improves the uncentred cache's aggregate
score by $19.52$ points $[15.06,24.25]$ at $1.5$B and $16.21$
$[9.97,22.34]$ at $7$B. Comparisons with prefix centring, token grouping,
and FP16 remain unresolved at both sizes. These intervals do not establish
equivalence among the corrected representations. Appendix~\ref{app:generation}
reports all task outcomes and the native-prefill protocol.

\subsection{Packed storage and execution}
\label{sec:packed}
The packed reference matches its unpacked counterparts bitwise on all
$2304$ tested prediction logits and reduces retained cache storage by $64.43\%$ at $1.5$B
and $65.32\%$ at $7$B, including metadata and rotary state.
It reconstructs tensors before ordinary attention; decode takes
$2.70$--$9.21$ times as long as FP16 across the tested contexts.
Appendix~\ref{app:packed} gives the equivalence checks, storage
accounting, temporary allocations, and complete timings.

A separate fused implementation of the uncentred reference layout
achieves $3.30\times$ cache compression and supports a larger decode batch
on LLaMA-3.1-8B. Its peak throughput is $0.94\times$ FP16, and its full
attention path remains slower than decode-specialized cuDNN.
Appendix~\ref{app:reference_kernel} gives the measured region and both
baselines. These measurements establish an implementation of the local
layout; they do not measure a fused implementation of either correction.

\section{Related Work}

Channel offsets and affine shifts are established quantization tools.
OS+ identifies separated activation intervals as a cause of inflated
shared ranges~\citep{Wei2023OutlierSuppressionPlus}. SageAttention
describes keys as a large shared bias plus a small token-dependent
signal and subtracts their empirical mean~\citep{Zhang2025SageAttention}.
WKVQuant learns KV-channel shifts and scales and absorbs them into
projection weights and biases~\citep{Yue2024WKVQuant}; its affine
transformation includes choosing the projection bias as the shift.
OptR and NOVA-KV use data-derived post-RoPE key means in cache
compression~\citep{Yun2026OptR,FernandezMenduina2026NOVAKV}.
We study which reconstructed outputs account for the loss changes
produced by centring. Measured projection-bias attribution supplies
one concrete source and a shift whose positional effects can be
tested separately.

KIVI and KVQuant use per-channel key representations to limit shared
range distortion~\citep{Liu2024KIVIAK,Hooper2024KVQuantT1}; KVQuant
also quantizes keys before RoPE. QuaRot and SpinQuant redistribute
outliers through fixed or learned
rotations~\citep{Ashkboos2024QuaRot,Liu2024SpinQuant}. These methods
motivate the representation comparisons, while the complete-grid
interventions hold a specified quantizer fixed and separate changes
in its reconstructed outputs.

Large activation phenomena have other sources and roles. Massive
Activations studies extreme hidden activations at particular
tokens~\citep{Sun2024MassiveActivations}; StreamingLLM studies
attention to initial sink tokens~\citep{Xiao2024StreamingLLM}.
InsertQuant removes spike states and restores calibrated key/value
templates at selected sink tokens~\citep{InsertQuant2026}. These
token-associated states differ from a projection parameter added at
every position. Cerebras-GPT reports growth of key-projection biases
under FP16 training arithmetic~\citep{Dey2023CerebrasGPT}, offering
a possible explanation for their origin but no determination of how
the present checkpoints acquired them.

\section{Limitations}

The broad four-bit survey and the continuation experiments use different
protocols and environments. Their absolute losses are not pooled, and
the survey's aggregate records do not support paired intervals for every
layout contrast. The uncentred fused-kernel measurements do not measure
the parameter-shifted correction.

The interventions estimate conditional effects for specified masks,
grids, and schedules. They provide neither a unique additive loss
decomposition nor a universal selector. Uncertainty conditions on the
calibration books and masks; PG19 has eight evaluation books, and the
WikiText block check does not establish independent sampling units.
Whole-model sensitivity to recalibrating per-layer masks is untested.
Isolated depth tests cover two additional Qwen2.5-1.5B layers. The
parameter decomposition applies to biased linear projections without
intervening nonlinear key normalization; Qwen3 has persistent offsets
outside this architectural case.

Native-input diagnostics omit quantized upstream feedback. Whole-model
and generation tests incorporate it during continuation after native
prefill. Generation covers five tasks and $150$ examples per Qwen
checkpoint. The layout comparisons match the value rule and scoring
schedule, and the common-buffer tests match key sealing; grouping size
and storage cost still differ. These are not complete reproductions of
KIVI, KVQuant, SageAttention, or WKVQuant at equal realized cost. Packed
corrected-cache timings use a batch-one reference that reconstructs
tensors before ordinary attention.

\section{Conclusion}

Local KV-cache quantization depends on which coordinates share a range
and how that range is represented. A broad survey finds small four-bit
value penalties but substantial key sensitivity. Persistent key offsets
explain a severe failure: an offset that cancels in exact attention can
become position-varying rounding error. In eligible biased projections,
the known parameter component supplies a measured source and an effective
reconstruction. Fixed mean removal captures most of Qwen2.5's recovery;
StableLM also benefits from following the positional trajectory.

Complete-grid substitutions identify which changed outputs affect
prediction. In Qwen2.5, selected outputs suffice for almost all four-bit recovery,
while lower precision exposes conditional neighbour effects whose
attribution depends on the selected set. Local error improvements alone
do not determine the loss change. Whole-model tests establish both the
repair and its boundary: centring can retain an accurate four-bit channel
layout, while token grouping gives lower loss at two-bit keys across
the tested panel.

\bibliographystyle{plainnat}
\bibliography{references}
\clearpage
\appendix
\section{Continuation protocol}
\label{app:protocol}

\subsection{Text, calibration, and scored labels}
The controlled continuation experiments use the PG19 test split: the
first $2048$ tokens of eight books for mask calibration and eight
disjoint books for evaluation. Cross-corpus evaluation uses the first
$30$ nonoverlapping $2048$-token windows of the WikiText-103 raw test split.
Empty WikiText entries are removed and the retained entries are joined
by two newlines, without stripping their contents. Each checkpoint uses
its own tokenizer with special tokens enabled. If a tokenizer declares
a beginning-of-sequence token but does not emit it at the start of the
stream, the first token of each window is replaced by that token.
All window lengths remain $2048$. The two Qwen2.5 checkpoints use identical token streams and windows
for these texts.

Each evaluation window has a fresh cache and positions $0$--$2047$.
A clean FP16 pass over positions $0$--$127$ supplies prefix keys and
values in every layer. Prefix-centring arms fit an FP32 mean separately
for each window, layer, KV head, and channel. All arms start from the same
clean prefix tensors; each reconstructs its own cache before continuation.
The fitted means remain fixed during later updates. Selecting a mask on
independent books and fitting a mean from the current request's prefix
are separate operations. Parameter-bias reconstruction uses checkpoint
parameters in place of that request-specific mean.

The scored targets are positions $128$--$2047$: $1920$ labels per window.
The clean-prefix state at position $127$ predicts label $128$ identically
for every arm. Inputs $128$--$2046$ produce the remaining $1919$
predictions using the reconstructed cache. Reported NLL is the sum of
these token losses divided by $1920$; perplexity is its exponential.
No earlier prefix label enters this endpoint.

\subsection{Model architectures and positional transformations}
\label{app:identities}

Both Qwen2.5 checkpoints have $28$ layers and head dimension $128$,
with two KV heads in the 1.5B model and four in the 7B model.
Their rotary transformation pairs coordinates $(j,j+64)$ and uses
base $10^6$. StableLM has $24$ layers, $32$ KV heads, and head dimension
$64$. Its rotary transformation acts on the first $16$ coordinates,
pairing $(j,j+8)$ with base $10^4$; the remaining $48$ coordinates
are unrotated. These models have learned key-projection biases and no
normalization between key projection and rotary transformation.
Qwen3-1.7B has $28$ layers, eight KV heads, and head dimension $128$.
It has no query/key projection biases and applies learned query/key
RMS normalization after projection. Thus the additive-bias reconstruction
applies to Qwen2.5 and StableLM; Qwen3 tests the broader reconstruction
argument under a different source of key structure. The two Qwen2.5
sizes provide a within-family replication.

The parameter-to-activation comparison uses analytic FP64 $R_tb_K$
and $R_tb_Q$, without fitted coefficients, on all $38$ native captures
per smaller model. Keys use positions $0$--$2046$ and queries their
captured positions $128$--$2046$. Native and residual squared energies
are pooled across positions, coordinates, and texts before computing
RMS values or their ratio. Mean-vector comparisons first average over
positions within each text; dot products and squared norms are then
summed across texts before computing cosine similarity. Their residual includes input-dependent
projection and finite-precision differences. Bias-energy comparisons
across layers use checkpoint parameters; they are distinct from
layer-$0$ activation measurements. The reconstruction interventions
below instead use the model's FP16 rotary operation order.

Across the evaluation captures, subtracting the analytic rotated bias
reduces Qwen2.5-1.5B key RMS from $68.94$ to $1.10$, retaining
$0.0254\%$ of native squared energy. StableLM RMS falls from $6.93$
to $0.49$, retaining $0.503\%$. The cosine similarities of predicted
and observed temporal-mean vectors are $0.999992$ and $0.999650$.
Qwen2.5-1.5B's first key bias has RMS $68.92$ and maximum magnitude
$316$. Its $44$ selected coordinates contain $99.96\%$ of first-layer
bias squared norm; $42$ rotate by at most $0.1$ radians over the
captured positions. The first layer holds $96.86\%$ of key-bias squared
norm across all $28$ layers. StableLM's first layer instead holds
$30.13\%$ of the total, and $661$ of its $686$ selected coordinates
are unrotated. These first-layer coordinate counts do not identify
the layers responsible for the all-layer positional-tracking result.
In Qwen2.5-7B, layers $0$ and $27$ contain $28.75\%$ and $66.62\%$
of the total squared key-bias norm, respectively. These are parameter
energy fractions, distinct from the first-layer loss intervention.

For ideal two-dimensional rotary pairs $j$ with fixed frequencies
$\omega_j$ and bias subvectors $b_j$,
\begin{equation}
 \|(R_t-R_u)b_K\|^2
 =4\sum_j\sin^2\!\left(\frac{(t-u)\omega_j}{2}\right)\|b_j\|^2.
 \label{eq:rotary_variation}
\end{equation}
Unrotated coordinates contribute zero. Bias energy in pairs with
$|t-u|\omega_j\ll1$ changes little over that positional separation.
This explains how a large bias can appear nearly constant over a
window, without implying exact common-shift attention invariance.

\subsection{Quantization grids and reconstruction arithmetic}
\label{app:grids}
For each token and KV head, key calibration groups $g$ consecutive
channels. Let $m$ and $M$ be a group's minimum and maximum, let
$R$ denote round-to-nearest-even, and set $\epsilon=10^{-8}$.
The zero-preserving affine grid expands the interval to include zero:
\begin{align*}
m_0&=\min(m,0), & M_0&=\max(M,0),\\
s&=\max((M_0-m_0)/15,\epsilon), &
z&=\operatorname{clip}_{[0,15]}(R(-m_0/s)),\\
Q_{\rm zp}(x)&=s\left[\operatorname{clip}_{[0,15]}(R(x/s)+z)-z\right].
\end{align*}
The min-offset and symmetric grids are
\begin{align*}
s_{\min}&=\max((M-m)/15,\epsilon), &
Q_{\min}(x)&=s_{\min}\operatorname{clip}_{[0,15]}
\!\left(R((x-m)/s_{\min})\right)+m,\\
s_{\rm sym}&=\max(\max|x|,\epsilon)/7, &
Q_{\rm sym}(x)&=s_{\rm sym}\operatorname{clip}_{[-8,7]}
\!\left(R(x/s_{\rm sym})\right).
\end{align*}
Ranges and divisions use FP32; reconstructed cache tensors use FP16.
Per-token value quantization applies the zero-preserving formula across
the full head dimension, separately for each token and head.

For an FP32 shift $\mu$, prefix centring computes
\[
u_t=\operatorname{FP16}(K_t-\mu),\qquad
\widehat K_t=\operatorname{FP16}\!\left(Q(u_t)+\mu\right),
\]
with subtraction and addition in FP32 and the quantizer returning FP16.
Full centring uses every coordinate's first-$128$ mean. Selective
centring uses that mean only on the selected set $S$ and zero elsewhere.
Baseline $B$ and selectively centred $C$ are fitted on complete incoming
blocks. The hybrid reconstructions choose their outputs only after both
quantizations and mean restoration. Replacing an output by native FP16
therefore leaves that coordinate's input in the grid-fitting operation.

\subsection{Selected coordinates and intervention scope}
The selection statistic for each layer's (head, channel) pair is the
maximum over the eight calibration books of the absolute temporal mean
divided by the sample standard deviation. The strict threshold is $>5$.
A nonzero constant coordinate has infinite ratio; an identically zero
coordinate has ratio zero. The layer-$0$ selections contain $44$ pairs
on Qwen2.5-1.5B, $686$ on StableLM, and $34$ on Qwen3.
The sets $S$, their unselected block neighbours $N$, and coordinates in
untouched blocks $U$ are disjoint and exhaustive. With $g=16$, their
sizes are $44/36/176$, $686/1042/320$, and $34/126/864$, respectively.
The $U$ outputs retain baseline reconstruction in every hybrid.

For each key grid at layer $0$ and $g=16$, we evaluate $BB$, $CB$, $BC$,
$CC$, $FB$, $FC$, and full centring. The first letter specifies $S$ and
the second $N$; $F$ denotes native FP16. Every value and all untargeted
keys remain FP16. Qwen2.5-1.5B additionally uses zero-preserving groups
of $8$ and $32$ channels at layer $0$, keeping $S$ fixed and recomputing
$N$. Its depth comparisons target layers $1$ and $14$ with $g=16$ and
select each layer's own mask from that layer's calibration profiles.
This gives $50$ arms including FP16 on Qwen2.5-1.5B and $22$ each on
StableLM and Qwen3. Each single-layer comparison shares native incoming
keys and queries at the targeted layer; later computation can respond
to its reconstructed attention.

\subsection{Execution and uncertainty}
The grid, group-size, depth, and parameter-bias experiments use $1919$
one-token continuation calls. The eight PG19 evaluation books form one
batch and the $30$ WikiText windows another. Models run in FP16 with
PyTorch scaled dot-product attention on an NVIDIA RTX PRO 6000 Blackwell
Max-Q Workstation Edition. Cross-entropy uses FP32
batch-by-vocabulary logits at each step and FP64 loss accumulation.
Each arm retains its own reconstructed cache and unchanged prefix means.

For each corpus and model, $20{,}000$ paired bootstrap resamples reuse
the same sampled texts across arms. PG19 units
are books; WikiText units are windows. Marginal percentile $95\%$
intervals are conditional on the calibration texts, masks, and numerical
execution, without a multiplicity adjustment. They exclude uncertainty
from selecting a new calibration sample; adjacent WikiText windows can
also remain dependent. Gains and interactions are computed from paired
NLL differences and can be negative. Appendix~\ref{app:v5_statistics}
specifies the simultaneous families and blocked sensitivity analysis
for the selector and whole-model precision comparisons.
All quality experiments reconstruct
model-dtype tensors before ordinary attention; no serving throughput or
packed-cache allocation is inferred from them.

\section{Complete intervention comparisons}
\label{app:complete_interventions}
The complete grid, group-size, depth, and bias comparisons use the
scopes in Appendix~\ref{app:protocol}. For the factorial, let $L_{XY}$
denote mean token NLL under reconstruction $X_SY_N$, retaining $B_U$.
The conditional selected gains are $L_{BB}-L_{CB}$ and $L_{BC}-L_{CC}$; neighbour gains
are $L_{BB}-L_{BC}$, $L_{CB}-L_{CC}$, and $L_{FB}-L_{FC}$.
The joint gain is $L_{BB}-L_{CC}$ and the interaction is
\begin{equation}
 I=L_{CB}+L_{BC}-L_{BB}-L_{CC}.
 \label{eq:interaction}
\end{equation}
Full-prefix centring remains a separate
reference. Bias comparisons report baseline-minus-repaired NLL for both
repairs, bias-minus-prefix NLL, and each casting control minus FP16.

The layer-$0$ min-offset results are reported in the four-bit rows of
Tables~\ref{tab:precision_absolute}--\ref{tab:precision_conditional}.
The tables below give the other grids, group sizes, and layers.

\begin{figure}[t]
\centering
\plotlegenditem{msdata1}{o}{Selected coordinates}
\quad
\plotlegenditem{msdata3}{square}{Neighbours}
\quad
\plotlegenditem{msdata6}{diamond}{Joint}
\par\smallskip
\begin{subfigure}[t]{.322\linewidth}
\caption{Qwen2.5-1.5B}
\label{fig:factorial_qwen25_1p5b}
\centering
\includegraphics[width=\linewidth]{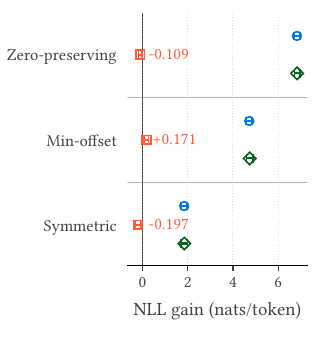}
\end{subfigure}
\hfill
\begin{subfigure}[t]{.322\linewidth}
\caption{StableLM-2-1.6B}
\label{fig:factorial_stablelm2}
\centering
\includegraphics[width=\linewidth]{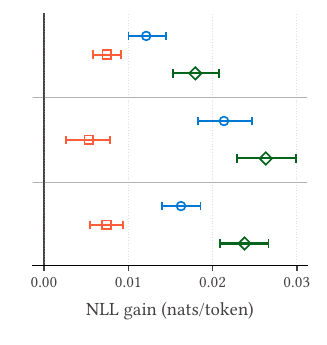}
\end{subfigure}
\hfill
\begin{subfigure}[t]{.322\linewidth}
\caption{Qwen3-1.7B}
\label{fig:factorial_qwen3_1p7b}
\centering
\includegraphics[width=\linewidth]{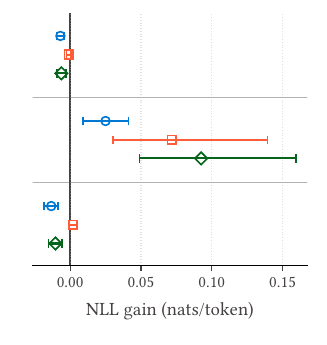}
\end{subfigure}
\caption{First-layer WikiText NLL gains from substituting centred-grid outputs on selected coordinates, neighbours, or both, relative to each grid's uncentred baseline. Negative gains indicate harm; bars are paired text-bootstrap $95\%$ intervals over all $30$ windows. Keys use $g=16$; values and other layers remain FP16. Panels use different linear scales. Selected-only repair captures nearly all joint gain in Qwen2.5; StableLM also benefits from neighbour repair, while Qwen3 depends on the grid. Appendix~\ref{app:complete_interventions} gives absolute losses and all contrasts.}
\label{fig:factorial}
\end{figure}

\begingroup\footnotesize
\setlength{\tabcolsep}{3pt}
\begin{longtable}{lrrrrrrrr}
\caption{Absolute NLL for zero-preserving/symmetric grids, group-size changes and depth interventions; case gives key grid and layer/$g$. Layer-$0$ min-offset results are Table~\ref{tab:precision_absolute}'s four-bit rows. $BB,CB,BC,CC,FB,FC$: Section~\ref{sec:design}'s selected/neighbour output sources; Full centres all keys in the targeted layer. Other keys and all values stay native.}
\label{tab:extension_absolute}\\
\toprule
Grid, layer/$g$ & FP16 & $BB$ & $CB$ & $BC$ & $CC$ & $FB$ & $FC$ & Full \\
\midrule
\endfirsthead
\multicolumn{9}{l}{\tablename\ \thetable\ (continued)}\\
\toprule
Grid, layer/$g$ & FP16 & $BB$ & $CB$ & $BC$ & $CC$ & $FB$ & $FC$ & Full \\
\midrule
\endhead
\midrule
\multicolumn{9}{r}{Continued on next page}\\
\endfoot
\bottomrule
\endlastfoot
\multicolumn{9}{l}{\textit{Qwen2.5-1.5B, PG19}}\\*
Zero-preserving, 0/16 & $2.5630$ & $8.7000$ & $2.5659$ & $8.7416$ & $2.5631$ & $2.5660$ & $2.5632$ & $2.5634$ \\
Symmetric, 0/16 & $2.5630$ & $4.2837$ & $2.5663$ & $4.2653$ & $2.5636$ & $2.5664$ & $2.5637$ & $2.5639$ \\
Zero-preserving, 0/8 & $2.5630$ & $8.5049$ & $2.5641$ & $8.5468$ & $2.5630$ & $2.5642$ & $2.5631$ & $2.5628$ \\
Zero-preserving, 0/32 & $2.5630$ & $8.7003$ & $2.5766$ & $8.7361$ & $2.5638$ & $2.5767$ & $2.5637$ & $2.5630$ \\
Zero-preserving, 1/16 & $2.5630$ & $2.5845$ & $2.5667$ & $2.5850$ & $2.5654$ & $2.5667$ & $2.5651$ & $2.5684$ \\
Zero-preserving, 14/16 & $2.5630$ & $2.5635$ & $2.5635$ & $2.5634$ & $2.5635$ & $2.5635$ & $2.5635$ & $2.5638$ \\
\multicolumn{9}{l}{\textit{Qwen2.5-1.5B, WikiText}}\\*
Zero-preserving, 0/16 & $2.1986$ & $9.0370$ & $2.2051$ & $9.1463$ & $2.1988$ & $2.2051$ & $2.1988$ & $2.1990$ \\
Symmetric, 0/16 & $2.1986$ & $4.0486$ & $2.2052$ & $4.2460$ & $2.1987$ & $2.2052$ & $2.1987$ & $2.1990$ \\
Zero-preserving, 0/8 & $2.1986$ & $9.1697$ & $2.2000$ & $9.1461$ & $2.1987$ & $2.2000$ & $2.1988$ & $2.1987$ \\
Zero-preserving, 0/32 & $2.1986$ & $9.0996$ & $2.2180$ & $9.1166$ & $2.1988$ & $2.2179$ & $2.1987$ & $2.1988$ \\
Zero-preserving, 1/16 & $2.1986$ & $2.2002$ & $2.1994$ & $2.2001$ & $2.1988$ & $2.1993$ & $2.1988$ & $2.1989$ \\
Zero-preserving, 14/16 & $2.1986$ & $2.1994$ & $2.1994$ & $2.1994$ & $2.1995$ & $2.1993$ & $2.1994$ & $2.1991$ \\
\multicolumn{9}{l}{\textit{StableLM-2-1.6B, PG19}}\\*
Zero-preserving, 0/16 & $2.5021$ & $2.5354$ & $2.5178$ & $2.5253$ & $2.5107$ & $2.5181$ & $2.5109$ & $2.5139$ \\
Symmetric, 0/16 & $2.5021$ & $2.5378$ & $2.5243$ & $2.5355$ & $2.5158$ & $2.5238$ & $2.5156$ & $2.5170$ \\
\multicolumn{9}{l}{\textit{StableLM-2-1.6B, WikiText}}\\*
Zero-preserving, 0/16 & $2.1852$ & $2.2057$ & $2.1936$ & $2.1982$ & $2.1877$ & $2.1932$ & $2.1876$ & $2.1902$ \\
Symmetric, 0/16 & $2.1852$ & $2.2154$ & $2.1991$ & $2.2080$ & $2.1916$ & $2.1987$ & $2.1913$ & $2.1920$ \\
\multicolumn{9}{l}{\textit{Qwen3-1.7B, PG19}}\\*
Zero-preserving, 0/16 & $3.0038$ & $3.0122$ & $3.0055$ & $3.0139$ & $3.0071$ & $3.0056$ & $3.0071$ & $3.0081$ \\
Symmetric, 0/16 & $3.0038$ & $3.0422$ & $3.0127$ & $3.0393$ & $3.0104$ & $3.0112$ & $3.0096$ & $3.0117$ \\
\multicolumn{9}{l}{\textit{Qwen3-1.7B, WikiText}}\\*
Zero-preserving, 0/16 & $2.7972$ & $2.8000$ & $2.8069$ & $2.8010$ & $2.8062$ & $2.8039$ & $2.8039$ & $2.8099$ \\
Symmetric, 0/16 & $2.7972$ & $2.8138$ & $2.8272$ & $2.8116$ & $2.8242$ & $2.8206$ & $2.8185$ & $2.8236$ \\
\end{longtable}
\endgroup

\begingroup\footnotesize
\setlength{\tabcolsep}{3pt}
\begin{longtable}{lrrrr}
\caption{Primary factorial NLL contrasts for Table~\ref{tab:extension_absolute}; layer-$0$ min-offset contrasts are Table~\ref{tab:precision_primary}'s four-bit rows. Positive gain lowers loss. Brackets: paired percentile $95\%$ intervals from $20{,}000$ resamples of eight PG19 texts or thirty WikiText windows, conditional on fixed calibration. Interaction: $L_{CB}+L_{BC}-L_{BB}-L_{CC}$.}
\label{tab:extension_primary}\\
\toprule
Grid, layer/$g$ & $S$ gain & $N$ gain & Joint gain & Interaction \\
\midrule
\endfirsthead
\multicolumn{5}{l}{\tablename\ \thetable\ (continued)}\\
\toprule
Grid, layer/$g$ & $S$ gain & $N$ gain & Joint gain & Interaction \\
\midrule
\endhead
\midrule
\multicolumn{5}{r}{Continued on next page}\\
\endfoot
\bottomrule
\endlastfoot
\multicolumn{5}{l}{\textit{Qwen2.5-1.5B, PG19}}\\*
Zero-preserving, 0/16 & \shortstack[r]{$+6.1341$\\{\scriptsize $[+5.9225,+6.4227]$}} & \shortstack[r]{$-0.0416$\\{\scriptsize $[-0.1616,+0.0734]$}} & \shortstack[r]{$+6.1369$\\{\scriptsize $[+5.9246,+6.4268]$}} & \shortstack[r]{$+0.0444$\\{\scriptsize $[-0.0693,+0.1639]$}} \\
Symmetric, 0/16 & \shortstack[r]{$+1.7173$\\{\scriptsize $[+1.4589,+1.9632]$}} & \shortstack[r]{$+0.0183$\\{\scriptsize $[-0.0145,+0.0509]$}} & \shortstack[r]{$+1.7201$\\{\scriptsize $[+1.4605,+1.9665]$}} & \shortstack[r]{$-0.0156$\\{\scriptsize $[-0.0472,+0.0168]$}} \\
Zero-preserving, 0/8 & \shortstack[r]{$+5.9409$\\{\scriptsize $[+5.6653,+6.2005]$}} & \shortstack[r]{$-0.0419$\\{\scriptsize $[-0.0852,-0.0087]$}} & \shortstack[r]{$+5.9419$\\{\scriptsize $[+5.6658,+6.2023]$}} & \shortstack[r]{$+0.0429$\\{\scriptsize $[+0.0095,+0.0868]$}} \\
Zero-preserving, 0/32 & \shortstack[r]{$+6.1237$\\{\scriptsize $[+5.9410,+6.3057]$}} & \shortstack[r]{$-0.0358$\\{\scriptsize $[-0.1394,+0.0538]$}} & \shortstack[r]{$+6.1365$\\{\scriptsize $[+5.9528,+6.3213]$}} & \shortstack[r]{$+0.0486$\\{\scriptsize $[-0.0408,+0.1549]$}} \\
Zero-preserving, 1/16 & \shortstack[r]{$+0.0179$\\{\scriptsize $[+0.0134,+0.0235]$}} & \shortstack[r]{$-0.0005$\\{\scriptsize $[-0.0016,+0.0005]$}} & \shortstack[r]{$+0.0191$\\{\scriptsize $[+0.0145,+0.0249]$}} & \shortstack[r]{$+0.0017$\\{\scriptsize $[+0.0006,+0.0027]$}} \\
Zero-preserving, 14/16 & \shortstack[r]{$0.0000$\\{\scriptsize $[-0.0004,+0.0004]$}} & \shortstack[r]{$+0.0001$\\{\scriptsize $[-0.0001,+0.0004]$}} & \shortstack[r]{$0.0000$\\{\scriptsize $[-0.0006,+0.0007]$}} & \shortstack[r]{$-0.0001$\\{\scriptsize $[-0.0003,0.0000]$}} \\
\multicolumn{5}{l}{\textit{Qwen2.5-1.5B, WikiText}}\\*
Zero-preserving, 0/16 & \shortstack[r]{$+6.8319$\\{\scriptsize $[+6.7103,+6.9543]$}} & \shortstack[r]{$-0.1093$\\{\scriptsize $[-0.1845,-0.0362]$}} & \shortstack[r]{$+6.8382$\\{\scriptsize $[+6.7168,+6.9603]$}} & \shortstack[r]{$+0.1156$\\{\scriptsize $[+0.0421,+0.1910]$}} \\
Symmetric, 0/16 & \shortstack[r]{$+1.8434$\\{\scriptsize $[+1.7065,+1.9769]$}} & \shortstack[r]{$-0.1974$\\{\scriptsize $[-0.3382,-0.0756]$}} & \shortstack[r]{$+1.8499$\\{\scriptsize $[+1.7132,+1.9835]$}} & \shortstack[r]{$+0.2039$\\{\scriptsize $[+0.0821,+0.3442]$}} \\
Zero-preserving, 0/8 & \shortstack[r]{$+6.9697$\\{\scriptsize $[+6.8470,+7.0854]$}} & \shortstack[r]{$+0.0236$\\{\scriptsize $[-0.0101,+0.0562]$}} & \shortstack[r]{$+6.9710$\\{\scriptsize $[+6.8481,+7.0868]$}} & \shortstack[r]{$-0.0223$\\{\scriptsize $[-0.0549,+0.0113]$}} \\
Zero-preserving, 0/32 & \shortstack[r]{$+6.8816$\\{\scriptsize $[+6.7587,+7.0077]$}} & \shortstack[r]{$-0.0169$\\{\scriptsize $[-0.0825,+0.0488]$}} & \shortstack[r]{$+6.9008$\\{\scriptsize $[+6.7781,+7.0269]$}} & \shortstack[r]{$+0.0361$\\{\scriptsize $[-0.0296,+0.1018]$}} \\
Zero-preserving, 1/16 & \shortstack[r]{$+0.0008$\\{\scriptsize $[-0.0002,+0.0019]$}} & \shortstack[r]{$+0.0001$\\{\scriptsize $[-0.0002,+0.0004]$}} & \shortstack[r]{$+0.0014$\\{\scriptsize $[+0.0004,+0.0023]$}} & \shortstack[r]{$+0.0004$\\{\scriptsize $[+0.0002,+0.0007]$}} \\
Zero-preserving, 14/16 & \shortstack[r]{$0.0000$\\{\scriptsize $[-0.0003,+0.0002]$}} & \shortstack[r]{$0.0000$\\{\scriptsize $[-0.0002,+0.0002]$}} & \shortstack[r]{$-0.0001$\\{\scriptsize $[-0.0004,+0.0002]$}} & \shortstack[r]{$-0.0001$\\{\scriptsize $[-0.0001,0.0000]$}} \\
\multicolumn{5}{l}{\textit{StableLM-2-1.6B, PG19}}\\*
Zero-preserving, 0/16 & \shortstack[r]{$+0.0175$\\{\scriptsize $[+0.0124,+0.0232]$}} & \shortstack[r]{$+0.0101$\\{\scriptsize $[+0.0042,+0.0155]$}} & \shortstack[r]{$+0.0246$\\{\scriptsize $[+0.0192,+0.0303]$}} & \shortstack[r]{$-0.0030$\\{\scriptsize $[-0.0069,+0.0008]$}} \\
Symmetric, 0/16 & \shortstack[r]{$+0.0134$\\{\scriptsize $[+0.0084,+0.0198]$}} & \shortstack[r]{$+0.0023$\\{\scriptsize $[-0.0019,+0.0059]$}} & \shortstack[r]{$+0.0220$\\{\scriptsize $[+0.0170,+0.0263]$}} & \shortstack[r]{$+0.0062$\\{\scriptsize $[+0.0031,+0.0095]$}} \\
\multicolumn{5}{l}{\textit{StableLM-2-1.6B, WikiText}}\\*
Zero-preserving, 0/16 & \shortstack[r]{$+0.0121$\\{\scriptsize $[+0.0100,+0.0145]$}} & \shortstack[r]{$+0.0074$\\{\scriptsize $[+0.0058,+0.0091]$}} & \shortstack[r]{$+0.0179$\\{\scriptsize $[+0.0153,+0.0208]$}} & \shortstack[r]{$-0.0016$\\{\scriptsize $[-0.0033,0.0000]$}} \\
Symmetric, 0/16 & \shortstack[r]{$+0.0163$\\{\scriptsize $[+0.0140,+0.0185]$}} & \shortstack[r]{$+0.0074$\\{\scriptsize $[+0.0055,+0.0093]$}} & \shortstack[r]{$+0.0238$\\{\scriptsize $[+0.0209,+0.0266]$}} & \shortstack[r]{$+0.0001$\\{\scriptsize $[-0.0021,+0.0023]$}} \\
\multicolumn{5}{l}{\textit{Qwen3-1.7B, PG19}}\\*
Zero-preserving, 0/16 & \shortstack[r]{$+0.0067$\\{\scriptsize $[+0.0015,+0.0116]$}} & \shortstack[r]{$-0.0016$\\{\scriptsize $[-0.0046,+0.0015]$}} & \shortstack[r]{$+0.0051$\\{\scriptsize $[-0.0001,+0.0103]$}} & \shortstack[r]{$0.0000$\\{\scriptsize $[-0.0016,+0.0016]$}} \\
Symmetric, 0/16 & \shortstack[r]{$+0.0296$\\{\scriptsize $[+0.0229,+0.0386]$}} & \shortstack[r]{$+0.0029$\\{\scriptsize $[-0.0006,+0.0076]$}} & \shortstack[r]{$+0.0318$\\{\scriptsize $[+0.0230,+0.0420]$}} & \shortstack[r]{$-0.0007$\\{\scriptsize $[-0.0043,+0.0024]$}} \\
\multicolumn{5}{l}{\textit{Qwen3-1.7B, WikiText}}\\*
Zero-preserving, 0/16 & \shortstack[r]{$-0.0069$\\{\scriptsize $[-0.0097,-0.0042]$}} & \shortstack[r]{$-0.0010$\\{\scriptsize $[-0.0025,+0.0005]$}} & \shortstack[r]{$-0.0062$\\{\scriptsize $[-0.0095,-0.0031]$}} & \shortstack[r]{$+0.0017$\\{\scriptsize $[+0.0006,+0.0027]$}} \\
Symmetric, 0/16 & \shortstack[r]{$-0.0134$\\{\scriptsize $[-0.0185,-0.0084]$}} & \shortstack[r]{$+0.0021$\\{\scriptsize $[-0.0004,+0.0047]$}} & \shortstack[r]{$-0.0104$\\{\scriptsize $[-0.0152,-0.0058]$}} & \shortstack[r]{$+0.0008$\\{\scriptsize $[-0.0016,+0.0032]$}} \\
\end{longtable}
\endgroup

\begingroup\footnotesize
\setlength{\tabcolsep}{3pt}
\begin{longtable}{lrrr}
\caption{Conditional factorial NLL contrasts for Table~\ref{tab:extension_absolute}; layer-$0$ min-offset contrasts are Table~\ref{tab:precision_conditional}'s four-bit rows. Positive gain lowers loss. Brackets: paired percentile $95\%$ intervals from $20{,}000$ resamples of eight PG19 texts or thirty WikiText windows, conditional on fixed calibration. Columns: $L_{CB}-L_{CC}$, $L_{BC}-L_{CC}$, $L_{FB}-L_{FC}$.}
\label{tab:extension_conditional}\\
\toprule
Grid, layer/$g$ & $N$ gain given $C_S$ & $S$ gain given $C_N$ & $N$ gain given $F_S$ \\
\midrule
\endfirsthead
\multicolumn{4}{l}{\tablename\ \thetable\ (continued)}\\
\toprule
Grid, layer/$g$ & $N$ gain given $C_S$ & $S$ gain given $C_N$ & $N$ gain given $F_S$ \\
\midrule
\endhead
\midrule
\multicolumn{4}{r}{Continued on next page}\\
\endfoot
\bottomrule
\endlastfoot
\multicolumn{4}{l}{\textit{Qwen2.5-1.5B, PG19}}\\*
Zero-preserving, 0/16 & \shortstack[r]{$+0.0028$\\{\scriptsize $[+0.0012,+0.0046]$}} & \shortstack[r]{$+6.1785$\\{\scriptsize $[+5.9547,+6.4188]$}} & \shortstack[r]{$+0.0028$\\{\scriptsize $[+0.0012,+0.0045]$}} \\
Symmetric, 0/16 & \shortstack[r]{$+0.0028$\\{\scriptsize $[+0.0011,+0.0047]$}} & \shortstack[r]{$+1.7017$\\{\scriptsize $[+1.4320,+1.9645]$}} & \shortstack[r]{$+0.0028$\\{\scriptsize $[+0.0011,+0.0047]$}} \\
Zero-preserving, 0/8 & \shortstack[r]{$+0.0011$\\{\scriptsize $[+0.0002,+0.0020]$}} & \shortstack[r]{$+5.9838$\\{\scriptsize $[+5.6883,+6.2727]$}} & \shortstack[r]{$+0.0011$\\{\scriptsize $[+0.0002,+0.0020]$}} \\
Zero-preserving, 0/32 & \shortstack[r]{$+0.0127$\\{\scriptsize $[+0.0085,+0.0176]$}} & \shortstack[r]{$+6.1723$\\{\scriptsize $[+5.9387,+6.4432]$}} & \shortstack[r]{$+0.0129$\\{\scriptsize $[+0.0086,+0.0179]$}} \\
Zero-preserving, 1/16 & \shortstack[r]{$+0.0013$\\{\scriptsize $[0.0000,+0.0024]$}} & \shortstack[r]{$+0.0196$\\{\scriptsize $[+0.0156,+0.0247]$}} & \shortstack[r]{$+0.0016$\\{\scriptsize $[+0.0003,+0.0028]$}} \\
Zero-preserving, 14/16 & \shortstack[r]{$0.0000$\\{\scriptsize $[-0.0004,+0.0004]$}} & \shortstack[r]{$-0.0001$\\{\scriptsize $[-0.0006,+0.0003]$}} & \shortstack[r]{$0.0000$\\{\scriptsize $[-0.0003,+0.0003]$}} \\
\multicolumn{4}{l}{\textit{Qwen2.5-1.5B, WikiText}}\\*
Zero-preserving, 0/16 & \shortstack[r]{$+0.0062$\\{\scriptsize $[+0.0050,+0.0075]$}} & \shortstack[r]{$+6.9475$\\{\scriptsize $[+6.8511,+7.0453]$}} & \shortstack[r]{$+0.0063$\\{\scriptsize $[+0.0050,+0.0075]$}} \\
Symmetric, 0/16 & \shortstack[r]{$+0.0065$\\{\scriptsize $[+0.0052,+0.0078]$}} & \shortstack[r]{$+2.0473$\\{\scriptsize $[+1.8482,+2.2608]$}} & \shortstack[r]{$+0.0065$\\{\scriptsize $[+0.0052,+0.0078]$}} \\
Zero-preserving, 0/8 & \shortstack[r]{$+0.0013$\\{\scriptsize $[+0.0007,+0.0018]$}} & \shortstack[r]{$+6.9474$\\{\scriptsize $[+6.8152,+7.0747]$}} & \shortstack[r]{$+0.0012$\\{\scriptsize $[+0.0007,+0.0018]$}} \\
Zero-preserving, 0/32 & \shortstack[r]{$+0.0192$\\{\scriptsize $[+0.0168,+0.0216]$}} & \shortstack[r]{$+6.9177$\\{\scriptsize $[+6.8182,+7.0143]$}} & \shortstack[r]{$+0.0191$\\{\scriptsize $[+0.0168,+0.0215]$}} \\
Zero-preserving, 1/16 & \shortstack[r]{$+0.0005$\\{\scriptsize $[+0.0003,+0.0008]$}} & \shortstack[r]{$+0.0013$\\{\scriptsize $[+0.0003,+0.0023]$}} & \shortstack[r]{$+0.0005$\\{\scriptsize $[+0.0002,+0.0008]$}} \\
Zero-preserving, 14/16 & \shortstack[r]{$-0.0001$\\{\scriptsize $[-0.0003,+0.0002]$}} & \shortstack[r]{$-0.0001$\\{\scriptsize $[-0.0004,+0.0002]$}} & \shortstack[r]{$0.0000$\\{\scriptsize $[-0.0003,+0.0002]$}} \\
\multicolumn{4}{l}{\textit{StableLM-2-1.6B, PG19}}\\*
Zero-preserving, 0/16 & \shortstack[r]{$+0.0071$\\{\scriptsize $[+0.0042,+0.0098]$}} & \shortstack[r]{$+0.0146$\\{\scriptsize $[+0.0105,+0.0179]$}} & \shortstack[r]{$+0.0072$\\{\scriptsize $[+0.0042,+0.0101]$}} \\
Symmetric, 0/16 & \shortstack[r]{$+0.0085$\\{\scriptsize $[+0.0047,+0.0119]$}} & \shortstack[r]{$+0.0197$\\{\scriptsize $[+0.0143,+0.0268]$}} & \shortstack[r]{$+0.0082$\\{\scriptsize $[+0.0037,+0.0122]$}} \\
\multicolumn{4}{l}{\textit{StableLM-2-1.6B, WikiText}}\\*
Zero-preserving, 0/16 & \shortstack[r]{$+0.0058$\\{\scriptsize $[+0.0046,+0.0071]$}} & \shortstack[r]{$+0.0105$\\{\scriptsize $[+0.0084,+0.0127]$}} & \shortstack[r]{$+0.0056$\\{\scriptsize $[+0.0045,+0.0067]$}} \\
Symmetric, 0/16 & \shortstack[r]{$+0.0075$\\{\scriptsize $[+0.0057,+0.0095]$}} & \shortstack[r]{$+0.0164$\\{\scriptsize $[+0.0140,+0.0189]$}} & \shortstack[r]{$+0.0074$\\{\scriptsize $[+0.0055,+0.0094]$}} \\
\multicolumn{4}{l}{\textit{Qwen3-1.7B, PG19}}\\*
Zero-preserving, 0/16 & \shortstack[r]{$-0.0016$\\{\scriptsize $[-0.0038,+0.0007]$}} & \shortstack[r]{$+0.0067$\\{\scriptsize $[+0.0025,+0.0111]$}} & \shortstack[r]{$-0.0015$\\{\scriptsize $[-0.0042,+0.0012]$}} \\
Symmetric, 0/16 & \shortstack[r]{$+0.0023$\\{\scriptsize $[-0.0010,+0.0050]$}} & \shortstack[r]{$+0.0289$\\{\scriptsize $[+0.0198,+0.0398]$}} & \shortstack[r]{$+0.0016$\\{\scriptsize $[-0.0017,+0.0046]$}} \\
\multicolumn{4}{l}{\textit{Qwen3-1.7B, WikiText}}\\*
Zero-preserving, 0/16 & \shortstack[r]{$+0.0007$\\{\scriptsize $[-0.0008,+0.0022]$}} & \shortstack[r]{$-0.0052$\\{\scriptsize $[-0.0078,-0.0027]$}} & \shortstack[r]{$+0.0001$\\{\scriptsize $[-0.0015,+0.0017]$}} \\
Symmetric, 0/16 & \shortstack[r]{$+0.0030$\\{\scriptsize $[+0.0004,+0.0055]$}} & \shortstack[r]{$-0.0126$\\{\scriptsize $[-0.0168,-0.0085]$}} & \shortstack[r]{$+0.0021$\\{\scriptsize $[-0.0003,+0.0045]$}} \\
\end{longtable}
\endgroup

\begingroup\footnotesize
\setlength{\tabcolsep}{3pt}
\begin{longtable}{lrrrrr}
\caption{First-layer parameter-bias/prefix-mean NLL (nats/token). Only layer-$0$ keys change; other keys and all values stay native. Cast subtracts/restores without quantization. All three grids use four-bit channel groups of $16$.}
\label{tab:bias_absolute}\\
\toprule
Key grid & FP16 & Baseline & Prefix & Bias & Cast \\
\midrule
\endfirsthead
\multicolumn{6}{l}{\tablename\ \thetable\ (continued)}\\
\toprule
Key grid & FP16 & Baseline & Prefix & Bias & Cast \\
\midrule
\endhead
\midrule
\multicolumn{6}{r}{Continued on next page}\\
\endfoot
\bottomrule
\endlastfoot
\multicolumn{6}{l}{\textit{Qwen2.5-1.5B, PG19}}\\*
Zero-preserving & $2.5630$ & $8.7000$ & $2.5634$ & $2.5633$ & $2.5629$ \\
Min-offset & $2.5630$ & $7.2013$ & $2.5625$ & $2.5633$ & $2.5629$ \\
Symmetric & $2.5630$ & $4.2837$ & $2.5639$ & $2.5629$ & $2.5629$ \\
\multicolumn{6}{l}{\textit{Qwen2.5-1.5B, WikiText}}\\*
Zero-preserving & $2.1986$ & $9.0370$ & $2.1990$ & $2.1986$ & $2.1986$ \\
Min-offset & $2.1986$ & $6.9397$ & $2.1986$ & $2.1987$ & $2.1986$ \\
Symmetric & $2.1986$ & $4.0486$ & $2.1990$ & $2.1987$ & $2.1986$ \\
\multicolumn{6}{l}{\textit{StableLM-2-1.6B, PG19}}\\*
Zero-preserving & $2.5021$ & $2.5354$ & $2.5139$ & $2.5022$ & $2.5021$ \\
Min-offset & $2.5021$ & $2.5361$ & $2.5133$ & $2.5020$ & $2.5021$ \\
Symmetric & $2.5021$ & $2.5378$ & $2.5170$ & $2.5024$ & $2.5021$ \\
\multicolumn{6}{l}{\textit{StableLM-2-1.6B, WikiText}}\\*
Zero-preserving & $2.1852$ & $2.2057$ & $2.1902$ & $2.1854$ & $2.1853$ \\
Min-offset & $2.1852$ & $2.2137$ & $2.1886$ & $2.1853$ & $2.1853$ \\
Symmetric & $2.1852$ & $2.2154$ & $2.1920$ & $2.1855$ & $2.1853$ \\
\end{longtable}
\endgroup

\begingroup\footnotesize
\setlength{\tabcolsep}{3pt}
\begin{longtable}{lrrr}
\caption{First-layer NLL contrasts: baseline minus reconstruction (first two columns), bias minus prefix (last). Brackets: paired text-bootstrap $95\%$ intervals. Values and other layers stay native.}
\label{tab:bias_contrasts}\\
\toprule
Key grid & Prefix gain & Bias gain & Bias $-$ prefix \\
\midrule
\endfirsthead
\multicolumn{4}{l}{\tablename\ \thetable\ (continued)}\\
\toprule
Key grid & Prefix gain & Bias gain & Bias $-$ prefix \\
\midrule
\endhead
\midrule
\multicolumn{4}{r}{Continued on next page}\\
\endfoot
\bottomrule
\endlastfoot
\multicolumn{4}{l}{\textit{Qwen2.5-1.5B, PG19}}\\*
Zero-preserving & \shortstack[r]{$+6.1366$\\{\scriptsize $[+5.9237,+6.4275]$}} & \shortstack[r]{$+6.1368$\\{\scriptsize $[+5.9244,+6.4269]$}} & \shortstack[r]{$-0.0001$\\{\scriptsize $[-0.0010,+0.0007]$}} \\
Min-offset & \shortstack[r]{$+4.6388$\\{\scriptsize $[+4.2733,+5.0027]$}} & \shortstack[r]{$+4.6381$\\{\scriptsize $[+4.2727,+5.0020]$}} & \shortstack[r]{$+0.0007$\\{\scriptsize $[+0.0005,+0.0010]$}} \\
Symmetric & \shortstack[r]{$+1.7197$\\{\scriptsize $[+1.4603,+1.9665]$}} & \shortstack[r]{$+1.7207$\\{\scriptsize $[+1.4608,+1.9678]$}} & \shortstack[r]{$-0.0010$\\{\scriptsize $[-0.0018,-0.0002]$}} \\
\multicolumn{4}{l}{\textit{Qwen2.5-1.5B, WikiText}}\\*
Zero-preserving & \shortstack[r]{$+6.8381$\\{\scriptsize $[+6.7168,+6.9604]$}} & \shortstack[r]{$+6.8384$\\{\scriptsize $[+6.7171,+6.9607]$}} & \shortstack[r]{$-0.0004$\\{\scriptsize $[-0.0006,-0.0001]$}} \\
Min-offset & \shortstack[r]{$+4.7412$\\{\scriptsize $[+4.5995,+4.8730]$}} & \shortstack[r]{$+4.7411$\\{\scriptsize $[+4.5995,+4.8729]$}} & \shortstack[r]{$+0.0001$\\{\scriptsize $[-0.0001,+0.0003]$}} \\
Symmetric & \shortstack[r]{$+1.8496$\\{\scriptsize $[+1.7129,+1.9832]$}} & \shortstack[r]{$+1.8499$\\{\scriptsize $[+1.7135,+1.9834]$}} & \shortstack[r]{$-0.0003$\\{\scriptsize $[-0.0006,-0.0001]$}} \\
\multicolumn{4}{l}{\textit{StableLM-2-1.6B, PG19}}\\*
Zero-preserving & \shortstack[r]{$+0.0214$\\{\scriptsize $[+0.0142,+0.0285]$}} & \shortstack[r]{$+0.0332$\\{\scriptsize $[+0.0267,+0.0398]$}} & \shortstack[r]{$-0.0118$\\{\scriptsize $[-0.0138,-0.0094]$}} \\
Min-offset & \shortstack[r]{$+0.0228$\\{\scriptsize $[+0.0169,+0.0290]$}} & \shortstack[r]{$+0.0341$\\{\scriptsize $[+0.0302,+0.0385]$}} & \shortstack[r]{$-0.0113$\\{\scriptsize $[-0.0169,-0.0068]$}} \\
Symmetric & \shortstack[r]{$+0.0207$\\{\scriptsize $[+0.0167,+0.0255]$}} & \shortstack[r]{$+0.0354$\\{\scriptsize $[+0.0307,+0.0404]$}} & \shortstack[r]{$-0.0146$\\{\scriptsize $[-0.0175,-0.0126]$}} \\
\multicolumn{4}{l}{\textit{StableLM-2-1.6B, WikiText}}\\*
Zero-preserving & \shortstack[r]{$+0.0155$\\{\scriptsize $[+0.0130,+0.0181]$}} & \shortstack[r]{$+0.0203$\\{\scriptsize $[+0.0174,+0.0234]$}} & \shortstack[r]{$-0.0048$\\{\scriptsize $[-0.0061,-0.0037]$}} \\
Min-offset & \shortstack[r]{$+0.0251$\\{\scriptsize $[+0.0216,+0.0286]$}} & \shortstack[r]{$+0.0284$\\{\scriptsize $[+0.0247,+0.0322]$}} & \shortstack[r]{$-0.0034$\\{\scriptsize $[-0.0044,-0.0024]$}} \\
Symmetric & \shortstack[r]{$+0.0234$\\{\scriptsize $[+0.0203,+0.0265]$}} & \shortstack[r]{$+0.0299$\\{\scriptsize $[+0.0264,+0.0335]$}} & \shortstack[r]{$-0.0065$\\{\scriptsize $[-0.0081,-0.0050]$}} \\
\end{longtable}
\endgroup

\begingroup\footnotesize
\setlength{\tabcolsep}{3pt}
\begin{longtable}{lrrr}
\caption{First-layer cast-control NLL and paired difference from FP16, with paired $95\%$ intervals. Each control is shared across the three key grids and shown once.}
\label{tab:bias_cast_complete}\\
\toprule
Model / corpus & FP16 & Cast & Cast $-$ FP16 \\
\midrule
\endfirsthead
\multicolumn{4}{l}{\tablename\ \thetable\ (continued)}\\
\toprule
Model / corpus & FP16 & Cast & Cast $-$ FP16 \\
\midrule
\endhead
\midrule
\multicolumn{4}{r}{Continued on next page}\\
\endfoot
\bottomrule
\endlastfoot
Qwen2.5-1.5B / PG19 & $2.562967$ & $2.562913$ & \shortstack[r]{$-0.000054$\\{\scriptsize $[-0.000144,+0.000036]$}} \\
Qwen2.5-1.5B / WikiText & $2.198611$ & $2.198645$ & \shortstack[r]{$+0.000034$\\{\scriptsize $[-0.000012,+0.000082]$}} \\
StableLM-2-1.6B / PG19 & $2.502097$ & $2.502069$ & \shortstack[r]{$-0.000029$\\{\scriptsize $[-0.000089,+0.000028]$}} \\
StableLM-2-1.6B / WikiText & $2.185245$ & $2.185256$ & \shortstack[r]{$+0.000011$\\{\scriptsize $[-0.000033,+0.000055]$}} \\
\end{longtable}
\endgroup

\begingroup\footnotesize
\setlength{\tabcolsep}{4pt}
\renewcommand{\arraystretch}{1.15}
\begin{longtable}{lcc}
\caption{All fourteen Qwen2.5-7B arms: absolute and paired arm-minus-FP16 NLL, with marginal $95\%$ text-bootstrap intervals. Each text scores $1920$ labels after $128$ native-prefix tokens, including one common boundary prediction. Keys are zero-preserving, $g=16$. Layer-$0$ interventions keep other keys/values native; all-layer quantized arms share per-token value quantization. Both bias-cast controls keep values native. $B,C,F$: baseline, selective centring, native; untouched blocks retain $B$. Full-prefix centring differs from selective $C$.}
\label{tab:large_complete}\\
\toprule
Reconstruction & Absolute NLL & NLL minus FP16 \\
\midrule
\endfirsthead
\multicolumn{3}{l}{\tablename\ \thetable\ (continued)}\\
\toprule
Reconstruction & Absolute NLL & NLL minus FP16 \\
\midrule
\endhead
\midrule
\multicolumn{3}{r}{Continued on next page}\\
\endfoot
\bottomrule
\endlastfoot
\multicolumn{3}{l}{\textit{PG19, 8 texts}}\\*
Native FP16 & \shortstack{$2.251028$\\{\scriptsize$[2.014825,\,2.461167]$}} & \shortstack{$+0.000000$\\{\scriptsize$[+0.000000,\,+0.000000]$}} \\
Layer 0: $B_SB_N$ & \shortstack{$5.489516$\\{\scriptsize$[5.144512,\,5.887769]$}} & \shortstack{$+3.238488$\\{\scriptsize$[+2.974037,\,+3.522830]$}} \\
Layer 0: $C_SB_N$ & \shortstack{$2.261642$\\{\scriptsize$[2.024142,\,2.472138]$}} & \shortstack{$+0.010614$\\{\scriptsize$[+0.007052,\,+0.014545]$}} \\
Layer 0: $B_SC_N$ & \shortstack{$5.681604$\\{\scriptsize$[5.308051,\,6.131480]$}} & \shortstack{$+3.430576$\\{\scriptsize$[+3.148241,\,+3.764394]$}} \\
Layer 0: $C_SC_N$ & \shortstack{$2.251056$\\{\scriptsize$[2.014795,\,2.461150]$}} & \shortstack{$+0.000029$\\{\scriptsize$[-0.000197,\,+0.000300]$}} \\
Layer 0: $F_SB_N$ & \shortstack{$2.261652$\\{\scriptsize$[2.024044,\,2.472337]$}} & \shortstack{$+0.010624$\\{\scriptsize$[+0.007106,\,+0.014493]$}} \\
Layer 0: $F_SC_N$ & \shortstack{$2.251012$\\{\scriptsize$[2.014702,\,2.461255]$}} & \shortstack{$-0.000016$\\{\scriptsize$[-0.000169,\,+0.000156]$}} \\
Layer 0: prefix mean & \shortstack{$2.251081$\\{\scriptsize$[2.014922,\,2.461108]$}} & \shortstack{$+0.000053$\\{\scriptsize$[-0.000258,\,+0.000389]$}} \\
Layer 0: parameter bias & \shortstack{$2.251058$\\{\scriptsize$[2.014960,\,2.461207]$}} & \shortstack{$+0.000030$\\{\scriptsize$[-0.000152,\,+0.000235]$}} \\
Layer 0: bias cast & \shortstack{$2.250993$\\{\scriptsize$[2.014751,\,2.461215]$}} & \shortstack{$-0.000035$\\{\scriptsize$[-0.000100,\,+0.000050]$}} \\
All layers: baseline & \shortstack{$5.632306$\\{\scriptsize$[5.279578,\,6.041592]$}} & \shortstack{$+3.381278$\\{\scriptsize$[+3.098230,\,+3.678992]$}} \\
All layers: prefix mean & \shortstack{$2.265672$\\{\scriptsize$[2.029638,\,2.475648]$}} & \shortstack{$+0.014644$\\{\scriptsize$[+0.012259,\,+0.017384]$}} \\
All layers: parameter bias & \shortstack{$2.260066$\\{\scriptsize$[2.022360,\,2.471888]$}} & \shortstack{$+0.009039$\\{\scriptsize$[+0.006713,\,+0.011517]$}} \\
All layers: bias cast & \shortstack{$2.251015$\\{\scriptsize$[2.014750,\,2.461269]$}} & \shortstack{$-0.000013$\\{\scriptsize$[-0.000085,\,+0.000083]$}} \\
\multicolumn{3}{l}{\textit{WikiText, 30 texts}}\\*
Native FP16 & \shortstack{$1.874089$\\{\scriptsize$[1.785005,\,1.954627]$}} & \shortstack{$+0.000000$\\{\scriptsize$[+0.000000,\,+0.000000]$}} \\
Layer 0: $B_SB_N$ & \shortstack{$4.015706$\\{\scriptsize$[3.869048,\,4.168666]$}} & \shortstack{$+2.141617$\\{\scriptsize$[+2.009124,\,+2.281212]$}} \\
Layer 0: $C_SB_N$ & \shortstack{$1.886436$\\{\scriptsize$[1.797314,\,1.966607]$}} & \shortstack{$+0.012347$\\{\scriptsize$[+0.009396,\,+0.016208]$}} \\
Layer 0: $B_SC_N$ & \shortstack{$3.390852$\\{\scriptsize$[3.276175,\,3.502352]$}} & \shortstack{$+1.516763$\\{\scriptsize$[+1.436671,\,+1.599200]$}} \\
Layer 0: $C_SC_N$ & \shortstack{$1.874052$\\{\scriptsize$[1.784944,\,1.954618]$}} & \shortstack{$-0.000037$\\{\scriptsize$[-0.000274,\,+0.000208]$}} \\
Layer 0: $F_SB_N$ & \shortstack{$1.886381$\\{\scriptsize$[1.797283,\,1.966630]$}} & \shortstack{$+0.012292$\\{\scriptsize$[+0.009397,\,+0.016030]$}} \\
Layer 0: $F_SC_N$ & \shortstack{$1.874097$\\{\scriptsize$[1.784974,\,1.954637]$}} & \shortstack{$+0.000008$\\{\scriptsize$[-0.000194,\,+0.000229]$}} \\
Layer 0: prefix mean & \shortstack{$1.874174$\\{\scriptsize$[1.785169,\,1.954879]$}} & \shortstack{$+0.000085$\\{\scriptsize$[-0.000110,\,+0.000290]$}} \\
Layer 0: parameter bias & \shortstack{$1.874054$\\{\scriptsize$[1.784998,\,1.954628]$}} & \shortstack{$-0.000035$\\{\scriptsize$[-0.000202,\,+0.000134]$}} \\
Layer 0: bias cast & \shortstack{$1.874080$\\{\scriptsize$[1.785013,\,1.954610]$}} & \shortstack{$-0.000009$\\{\scriptsize$[-0.000049,\,+0.000032]$}} \\
All layers: baseline & \shortstack{$4.248398$\\{\scriptsize$[4.076602,\,4.432317]$}} & \shortstack{$+2.374309$\\{\scriptsize$[+2.217730,\,+2.545601]$}} \\
All layers: prefix mean & \shortstack{$1.885015$\\{\scriptsize$[1.796723,\,1.964608]$}} & \shortstack{$+0.010926$\\{\scriptsize$[+0.008175,\,+0.014334]$}} \\
All layers: parameter bias & \shortstack{$1.883875$\\{\scriptsize$[1.795537,\,1.963683]$}} & \shortstack{$+0.009786$\\{\scriptsize$[+0.007067,\,+0.013175]$}} \\
All layers: bias cast & \shortstack{$1.874070$\\{\scriptsize$[1.784988,\,1.954654]$}} & \shortstack{$-0.000019$\\{\scriptsize$[-0.000066,\,+0.000027]$}} \\
\end{longtable}
\endgroup

\begingroup\footnotesize
\setlength{\tabcolsep}{4pt}
\renewcommand{\arraystretch}{1.15}
\begin{longtable}{lcc}
\caption{Complete Qwen2.5-7B layer-$0$ factorial contrasts. Positive gains lower NLL; interaction may have either sign. $B,C,F$: selected/neighbour output sources in Table~\ref{tab:large_complete}. Marginal $95\%$ intervals use $20{,}000$ paired text-bootstrap resamples per corpus, conditional on the fixed calibration mask.}
\label{tab:large_factorial_complete}\\
\toprule
Contrast (nats/token) & PG19 & WikiText \\
\midrule
\endfirsthead
\multicolumn{3}{l}{\tablename\ \thetable\ (continued)}\\
\toprule
Contrast (nats/token) & PG19 & WikiText \\
\midrule
\endhead
\midrule
\multicolumn{3}{r}{Continued on next page}\\
\endfoot
\bottomrule
\endlastfoot
Selected: $L_{BB}-L_{CB}$ & \shortstack{$+3.227874$\\{\scriptsize$[+2.964890,\,+3.512141]$}} & \shortstack{$+2.129270$\\{\scriptsize$[+1.997566,\,+2.268512]$}} \\
Neighbours: $L_{BB}-L_{BC}$ & \shortstack{$-0.192088$\\{\scriptsize$[-0.305719,\,-0.079556]$}} & \shortstack{$+0.624855$\\{\scriptsize$[+0.541546,\,+0.725459]$}} \\
Neighbours given $C_S$: $L_{CB}-L_{CC}$ & \shortstack{$+0.010585$\\{\scriptsize$[+0.007100,\,+0.014493]$}} & \shortstack{$+0.012384$\\{\scriptsize$[+0.009509,\,+0.016097]$}} \\
Selected given $C_N$: $L_{BC}-L_{CC}$ & \shortstack{$+3.430548$\\{\scriptsize$[+3.148387,\,+3.764135]$}} & \shortstack{$+1.516800$\\{\scriptsize$[+1.436714,\,+1.599261]$}} \\
Joint: $L_{BB}-L_{CC}$ & \shortstack{$+3.238459$\\{\scriptsize$[+2.974263,\,+3.522573]$}} & \shortstack{$+2.141654$\\{\scriptsize$[+2.009223,\,+2.281175]$}} \\
Interaction: $L_{CB}+L_{BC}-L_{BB}-L_{CC}$ & \shortstack{$+0.202674$\\{\scriptsize$[+0.091284,\,+0.315397]$}} & \shortstack{$-0.612470$\\{\scriptsize$[-0.712623,\,-0.529267]$}} \\
Neighbours given $F_S$: $L_{FB}-L_{FC}$ & \shortstack{$+0.010640$\\{\scriptsize$[+0.007207,\,+0.014423]$}} & \shortstack{$+0.012284$\\{\scriptsize$[+0.009478,\,+0.015891]$}} \\
\end{longtable}
\endgroup

\begingroup\footnotesize
\setlength{\tabcolsep}{4pt}
\renewcommand{\arraystretch}{1.15}
\begin{longtable}{lcc}
\caption{Complete Qwen2.5-7B parameter-bias, prefix-mean and casting contrasts: first arm minus second NLL, with marginal paired text-bootstrap $95\%$ intervals, separately by corpus. Positive baseline-minus-repair favours repair; negative bias-minus-prefix favours the parameter shift. All-layer bias-quantization-minus-bias-cast also includes value quantization because the cast control keeps values native.}
\label{tab:large_bias_complete}\\
\toprule
Contrast (nats/token) & PG19 & WikiText \\
\midrule
\endfirsthead
\multicolumn{3}{l}{\tablename\ \thetable\ (continued)}\\
\toprule
Contrast (nats/token) & PG19 & WikiText \\
\midrule
\endhead
\midrule
\multicolumn{3}{r}{Continued on next page}\\
\endfoot
\bottomrule
\endlastfoot
\multicolumn{3}{l}{\textit{Layer 0}}\\*
Baseline minus prefix mean & \shortstack{$+3.238435$\\{\scriptsize$[+2.974272,\,+3.522394]$}} & \shortstack{$+2.141532$\\{\scriptsize$[+2.008910,\,+2.281133]$}} \\
Baseline minus parameter bias & \shortstack{$+3.238458$\\{\scriptsize$[+2.973921,\,+3.522780]$}} & \shortstack{$+2.141652$\\{\scriptsize$[+2.009089,\,+2.281314]$}} \\
Parameter bias minus prefix mean & \shortstack{$-0.000023$\\{\scriptsize$[-0.000493,\,+0.000437]$}} & \shortstack{$-0.000120$\\{\scriptsize$[-0.000371,\,+0.000128]$}} \\
Bias cast minus FP16 & \shortstack{$-0.000035$\\{\scriptsize$[-0.000100,\,+0.000050]$}} & \shortstack{$-0.000009$\\{\scriptsize$[-0.000049,\,+0.000032]$}} \\
Bias quantization minus bias cast & \shortstack{$+0.000065$\\{\scriptsize$[-0.000083,\,+0.000265]$}} & \shortstack{$-0.000026$\\{\scriptsize$[-0.000200,\,+0.000148]$}} \\
\multicolumn{3}{l}{\textit{All layers}}\\*
Baseline minus prefix mean & \shortstack{$+3.366634$\\{\scriptsize$[+3.083510,\,+3.665151]$}} & \shortstack{$+2.363383$\\{\scriptsize$[+2.207645,\,+2.534083]$}} \\
Baseline minus parameter bias & \shortstack{$+3.372240$\\{\scriptsize$[+3.088677,\,+3.670471]$}} & \shortstack{$+2.364523$\\{\scriptsize$[+2.208300,\,+2.535198]$}} \\
Parameter bias minus prefix mean & \shortstack{$-0.005606$\\{\scriptsize$[-0.009196,\,-0.003094]$}} & \shortstack{$-0.001140$\\{\scriptsize$[-0.003110,\,+0.000797]$}} \\
Bias cast minus FP16 & \shortstack{$-0.000013$\\{\scriptsize$[-0.000085,\,+0.000083]$}} & \shortstack{$-0.000019$\\{\scriptsize$[-0.000066,\,+0.000027]$}} \\
Bias quantization minus bias cast & \shortstack{$+0.009052$\\{\scriptsize$[+0.006707,\,+0.011503]$}} & \shortstack{$+0.009805$\\{\scriptsize$[+0.007084,\,+0.013186]$}} \\
\end{longtable}
\endgroup

\subsection{Precision dependence of the first-layer intervention}
\label{app:precision}
The precision comparison holds the selected mask and channel groups fixed
while varying the number of quantization levels. For $b\in\{2,3,4\}$,
the min-offset grid on a group with minimum $m$ and maximum $M$ is
\begin{align*}
 s_b&=\max\!\left(\frac{M-m}{2^b-1},10^{-8}\right),\\
 Q_b(x)&=s_b\operatorname{clip}_{[0,2^b-1]}
       \!\left(R\!\left(\frac{x-m}{s_b}\right)\right)+m.
\end{align*}
The range, division, rounding, and reconstruction use FP32 before the
final FP16 cast. Centring retains both FP16 casts defined in
Appendix~\ref{app:grids}.

Each precision uses the seven reconstruction choices $BB$, $CB$, $BC$,
$CC$, $FB$, $FC$, and full-prefix centring, with one common FP16 reference.
The comparison targets layer $0$ in Qwen2.5-1.5B, StableLM-2-1.6B, and
Qwen3-1.7B, using groups of $16$ channels. Every value and all other
layers' keys remain FP16. The independently calibrated masks, the
eight PG19 books and thirty WikiText windows, and the complete
continuation schedule are those of Appendix~\ref{app:protocol}.
Each arm fits its means from the same native prefix and keeps them fixed.
Subsequent hidden states can respond to the first-layer intervention.

The analysis uses the same paired text resamples across all arms and
precisions. Alongside the seven factorial contrasts defined above, we
report the baseline-to-full-centring gain. For every contrast, paired
changes compare its two- and three-bit values with its four-bit value.
These experiments measure how key precision changes the conditional
first-layer effects; value precision and whole-model quantization are
held outside this comparison.

\begingroup\footnotesize
\setlength{\tabcolsep}{3pt}
\begin{longtable}{lrrrrrrrr}
\caption{First-layer absolute NLL (nats/token): min-offset keys, channel groups of $16$, at each bit width. $BB,CB,BC,CC,FB,FC$ use complete-grid substitutions; Full centres every first-layer key coordinate. Values and other keys remain FP16. Masks are fixed across precisions; protocol: Appendix~\ref{app:precision}.}
\label{tab:precision_absolute}\\
\toprule
Bits & FP16 & $BB$ & $CB$ & $BC$ & $CC$ & $FB$ & $FC$ & Full \\
\midrule
\endfirsthead
\multicolumn{9}{l}{\tablename\ \thetable\ (continued)}\\
\toprule
Bits & FP16 & $BB$ & $CB$ & $BC$ & $CC$ & $FB$ & $FC$ & Full \\
\midrule
\endhead
\midrule
\multicolumn{9}{r}{Continued on next page}\\
\endfoot
\bottomrule
\endlastfoot
\multicolumn{9}{l}{\textit{Qwen2.5-1.5B, PG19}}\\*
2 & $2.5630$ & $9.6438$ & $5.6308$ & $9.4953$ & $2.5702$ & $5.3681$ & $2.5680$ & $2.5705$ \\
3 & $2.5630$ & $9.1910$ & $2.8289$ & $9.2764$ & $2.5643$ & $2.8503$ & $2.5642$ & $2.5646$ \\
4 & $2.5630$ & $7.2013$ & $2.5845$ & $6.9460$ & $2.5630$ & $2.5847$ & $2.5629$ & $2.5625$ \\
\multicolumn{9}{l}{\textit{Qwen2.5-1.5B, WikiText}}\\*
2 & $2.1986$ & $9.0292$ & $4.5744$ & $8.9178$ & $2.2028$ & $4.3818$ & $2.2012$ & $2.2026$ \\
3 & $2.1986$ & $9.0312$ & $2.4001$ & $9.0270$ & $2.1992$ & $2.3809$ & $2.1991$ & $2.1996$ \\
4 & $2.1986$ & $6.9397$ & $2.2181$ & $6.7683$ & $2.1987$ & $2.2180$ & $2.1987$ & $2.1986$ \\
\multicolumn{9}{l}{\textit{StableLM-2-1.6B, PG19}}\\*
2 & $2.5021$ & $2.8232$ & $2.7606$ & $2.7197$ & $2.6303$ & $2.7756$ & $2.6403$ & $2.6036$ \\
3 & $2.5021$ & $2.5976$ & $2.5576$ & $2.5875$ & $2.5289$ & $2.5561$ & $2.5273$ & $2.5326$ \\
4 & $2.5021$ & $2.5361$ & $2.5168$ & $2.5316$ & $2.5118$ & $2.5166$ & $2.5117$ & $2.5133$ \\
\multicolumn{9}{l}{\textit{StableLM-2-1.6B, WikiText}}\\*
2 & $2.1852$ & $2.3471$ & $2.3118$ & $2.3243$ & $2.2748$ & $2.3192$ & $2.2744$ & $2.2817$ \\
3 & $2.1852$ & $2.2542$ & $2.2226$ & $2.2507$ & $2.2019$ & $2.2216$ & $2.2009$ & $2.2036$ \\
4 & $2.1852$ & $2.2137$ & $2.1923$ & $2.2084$ & $2.1874$ & $2.1921$ & $2.1873$ & $2.1886$ \\
\multicolumn{9}{l}{\textit{Qwen3-1.7B, PG19}}\\*
2 & $3.0038$ & $6.3859$ & $5.5585$ & $6.2404$ & $5.5085$ & $3.6560$ & $3.6527$ & $3.4493$ \\
3 & $3.0038$ & $3.6352$ & $3.7876$ & $3.5639$ & $3.7116$ & $3.1012$ & $3.0691$ & $3.0372$ \\
4 & $3.0038$ & $3.0488$ & $3.0458$ & $3.0411$ & $3.0413$ & $3.0346$ & $3.0287$ & $3.0086$ \\
\multicolumn{9}{l}{\textit{Qwen3-1.7B, WikiText}}\\*
2 & $2.7972$ & $5.8490$ & $4.5696$ & $5.6101$ & $4.6653$ & $3.2064$ & $3.2084$ & $3.0935$ \\
3 & $2.7972$ & $3.2047$ & $3.2908$ & $3.1940$ & $3.2432$ & $2.8616$ & $2.8614$ & $2.8189$ \\
4 & $2.7972$ & $2.9901$ & $2.9651$ & $2.9183$ & $2.8976$ & $2.9199$ & $2.8628$ & $2.7993$ \\
\end{longtable}
\endgroup

\begingroup\footnotesize
\setlength{\tabcolsep}{3pt}
\begin{longtable}{lrrrr}
\caption{Precision-dependent factorial gains (nats/token): $L_{BB}-L_{CB}$, $L_{BB}-L_{BC}$, $L_{BB}-L_{CC}$, $L_{CB}+L_{BC}-L_{BB}-L_{CC}$. Positive gain lowers loss. Brackets: pointwise paired percentile $95\%$ intervals from $20{,}000$ text resamples, conditional on fixed calibration.}
\label{tab:precision_primary}\\
\toprule
Bits & $S$ gain & $N$ gain & Joint gain & Interaction \\
\midrule
\endfirsthead
\multicolumn{5}{l}{\tablename\ \thetable\ (continued)}\\
\toprule
Bits & $S$ gain & $N$ gain & Joint gain & Interaction \\
\midrule
\endhead
\midrule
\multicolumn{5}{r}{Continued on next page}\\
\endfoot
\bottomrule
\endlastfoot
\multicolumn{5}{l}{\textit{Qwen2.5-1.5B, PG19}}\\*
2 & \shortstack[r]{$+4.0130$\\{\scriptsize $[+3.5330,+4.4680]$}} & \shortstack[r]{$+0.1485$\\{\scriptsize $[-0.0342,+0.3536]$}} & \shortstack[r]{$+7.0736$\\{\scriptsize $[+6.7312,+7.3690]$}} & \shortstack[r]{$+2.9121$\\{\scriptsize $[+2.6453,+3.1519]$}} \\
3 & \shortstack[r]{$+6.3621$\\{\scriptsize $[+5.6811,+6.8526]$}} & \shortstack[r]{$-0.0854$\\{\scriptsize $[-0.2984,+0.1164]$}} & \shortstack[r]{$+6.6267$\\{\scriptsize $[+6.2255,+6.9792]$}} & \shortstack[r]{$+0.3500$\\{\scriptsize $[+0.0195,+0.8330]$}} \\
4 & \shortstack[r]{$+4.6169$\\{\scriptsize $[+4.2511,+4.9789]$}} & \shortstack[r]{$+0.2553$\\{\scriptsize $[+0.1056,+0.4115]$}} & \shortstack[r]{$+4.6384$\\{\scriptsize $[+4.2728,+5.0024]$}} & \shortstack[r]{$-0.2338$\\{\scriptsize $[-0.3900,-0.0825]$}} \\
\multicolumn{5}{l}{\textit{Qwen2.5-1.5B, WikiText}}\\*
2 & \shortstack[r]{$+4.4548$\\{\scriptsize $[+4.1352,+4.7570]$}} & \shortstack[r]{$+0.1114$\\{\scriptsize $[+0.0025,+0.2281]$}} & \shortstack[r]{$+6.8264$\\{\scriptsize $[+6.6830,+6.9821]$}} & \shortstack[r]{$+2.2602$\\{\scriptsize $[+1.9546,+2.5776]$}} \\
3 & \shortstack[r]{$+6.6312$\\{\scriptsize $[+6.4153,+6.8492]$}} & \shortstack[r]{$+0.0043$\\{\scriptsize $[-0.0796,+0.0883]$}} & \shortstack[r]{$+6.8320$\\{\scriptsize $[+6.6434,+7.0244]$}} & \shortstack[r]{$+0.1966$\\{\scriptsize $[+0.0643,+0.3522]$}} \\
4 & \shortstack[r]{$+4.7216$\\{\scriptsize $[+4.5817,+4.8519]$}} & \shortstack[r]{$+0.1714$\\{\scriptsize $[+0.0736,+0.2637]$}} & \shortstack[r]{$+4.7410$\\{\scriptsize $[+4.5994,+4.8729]$}} & \shortstack[r]{$-0.1521$\\{\scriptsize $[-0.2421,-0.0558]$}} \\
\multicolumn{5}{l}{\textit{StableLM-2-1.6B, PG19}}\\*
2 & \shortstack[r]{$+0.0626$\\{\scriptsize $[+0.0354,+0.0899]$}} & \shortstack[r]{$+0.1036$\\{\scriptsize $[+0.0837,+0.1242]$}} & \shortstack[r]{$+0.1929$\\{\scriptsize $[+0.1622,+0.2205]$}} & \shortstack[r]{$+0.0268$\\{\scriptsize $[-0.0035,+0.0561]$}} \\
3 & \shortstack[r]{$+0.0400$\\{\scriptsize $[+0.0355,+0.0439]$}} & \shortstack[r]{$+0.0101$\\{\scriptsize $[+0.0060,+0.0151]$}} & \shortstack[r]{$+0.0687$\\{\scriptsize $[+0.0593,+0.0770]$}} & \shortstack[r]{$+0.0186$\\{\scriptsize $[+0.0114,+0.0263]$}} \\
4 & \shortstack[r]{$+0.0193$\\{\scriptsize $[+0.0143,+0.0236]$}} & \shortstack[r]{$+0.0044$\\{\scriptsize $[+0.0011,+0.0089]$}} & \shortstack[r]{$+0.0243$\\{\scriptsize $[+0.0198,+0.0287]$}} & \shortstack[r]{$+0.0006$\\{\scriptsize $[-0.0029,+0.0032]$}} \\
\multicolumn{5}{l}{\textit{StableLM-2-1.6B, WikiText}}\\*
2 & \shortstack[r]{$+0.0353$\\{\scriptsize $[+0.0266,+0.0451]$}} & \shortstack[r]{$+0.0227$\\{\scriptsize $[+0.0141,+0.0311]$}} & \shortstack[r]{$+0.0722$\\{\scriptsize $[+0.0614,+0.0838]$}} & \shortstack[r]{$+0.0142$\\{\scriptsize $[+0.0077,+0.0212]$}} \\
3 & \shortstack[r]{$+0.0317$\\{\scriptsize $[+0.0273,+0.0358]$}} & \shortstack[r]{$+0.0035$\\{\scriptsize $[+0.0016,+0.0054]$}} & \shortstack[r]{$+0.0523$\\{\scriptsize $[+0.0466,+0.0582]$}} & \shortstack[r]{$+0.0171$\\{\scriptsize $[+0.0138,+0.0205]$}} \\
4 & \shortstack[r]{$+0.0213$\\{\scriptsize $[+0.0183,+0.0247]$}} & \shortstack[r]{$+0.0053$\\{\scriptsize $[+0.0026,+0.0078]$}} & \shortstack[r]{$+0.0263$\\{\scriptsize $[+0.0229,+0.0299]$}} & \shortstack[r]{$-0.0003$\\{\scriptsize $[-0.0026,+0.0020]$}} \\
\multicolumn{5}{l}{\textit{Qwen3-1.7B, PG19}}\\*
2 & \shortstack[r]{$+0.8274$\\{\scriptsize $[+0.6171,+1.0575]$}} & \shortstack[r]{$+0.1455$\\{\scriptsize $[+0.0666,+0.2205]$}} & \shortstack[r]{$+0.8774$\\{\scriptsize $[+0.6626,+1.1069]$}} & \shortstack[r]{$-0.0955$\\{\scriptsize $[-0.1221,-0.0661]$}} \\
3 & \shortstack[r]{$-0.1524$\\{\scriptsize $[-0.2062,-0.1008]$}} & \shortstack[r]{$+0.0713$\\{\scriptsize $[+0.0541,+0.0890]$}} & \shortstack[r]{$-0.0764$\\{\scriptsize $[-0.1311,-0.0250]$}} & \shortstack[r]{$+0.0047$\\{\scriptsize $[-0.0106,+0.0199]$}} \\
4 & \shortstack[r]{$+0.0031$\\{\scriptsize $[-0.0012,+0.0073]$}} & \shortstack[r]{$+0.0077$\\{\scriptsize $[+0.0006,+0.0150]$}} & \shortstack[r]{$+0.0075$\\{\scriptsize $[-0.0015,+0.0167]$}} & \shortstack[r]{$-0.0032$\\{\scriptsize $[-0.0063,-0.0002]$}} \\
\multicolumn{5}{l}{\textit{Qwen3-1.7B, WikiText}}\\*
2 & \shortstack[r]{$+1.2794$\\{\scriptsize $[+1.1280,+1.4408]$}} & \shortstack[r]{$+0.2389$\\{\scriptsize $[+0.2039,+0.2741]$}} & \shortstack[r]{$+1.1837$\\{\scriptsize $[+1.0419,+1.3364]$}} & \shortstack[r]{$-0.3346$\\{\scriptsize $[-0.3807,-0.2884]$}} \\
3 & \shortstack[r]{$-0.0861$\\{\scriptsize $[-0.1257,-0.0435]$}} & \shortstack[r]{$+0.0107$\\{\scriptsize $[-0.0098,+0.0309]$}} & \shortstack[r]{$-0.0385$\\{\scriptsize $[-0.0776,+0.0044]$}} & \shortstack[r]{$+0.0368$\\{\scriptsize $[+0.0192,+0.0557]$}} \\
4 & \shortstack[r]{$+0.0250$\\{\scriptsize $[+0.0092,+0.0411]$}} & \shortstack[r]{$+0.0718$\\{\scriptsize $[+0.0302,+0.1392]$}} & \shortstack[r]{$+0.0925$\\{\scriptsize $[+0.0490,+0.1594]$}} & \shortstack[r]{$-0.0043$\\{\scriptsize $[-0.0200,+0.0102]$}} \\
\end{longtable}
\endgroup

\begingroup\footnotesize
\setlength{\tabcolsep}{3pt}
\begin{longtable}{lrrrr}
\caption{Conditional/full-mean gains (nats/token): $L_{CB}-L_{CC}$, $L_{BC}-L_{CC}$, $L_{FB}-L_{FC}$, $L_{BB}-L_{\rm Full}$. Positive favours repair. Brackets: paired pointwise $95\%$ intervals using Table~\ref{tab:precision_primary}'s text resamples.}
\label{tab:precision_conditional}\\
\toprule
Bits & $N$ given $C_S$ & $S$ given $C_N$ & $N$ given $F_S$ & Full-mean gain \\
\midrule
\endfirsthead
\multicolumn{5}{l}{\tablename\ \thetable\ (continued)}\\
\toprule
Bits & $N$ given $C_S$ & $S$ given $C_N$ & $N$ given $F_S$ & Full-mean gain \\
\midrule
\endhead
\midrule
\multicolumn{5}{r}{Continued on next page}\\
\endfoot
\bottomrule
\endlastfoot
\multicolumn{5}{l}{\textit{Qwen2.5-1.5B, PG19}}\\*
2 & \shortstack[r]{$+3.0606$\\{\scriptsize $[+2.7962,+3.2964]$}} & \shortstack[r]{$+6.9251$\\{\scriptsize $[+6.6389,+7.2003]$}} & \shortstack[r]{$+2.8000$\\{\scriptsize $[+2.4345,+3.1453]$}} & \shortstack[r]{$+7.0733$\\{\scriptsize $[+6.7317,+7.3678]$}} \\
3 & \shortstack[r]{$+0.2646$\\{\scriptsize $[+0.0981,+0.5627]$}} & \shortstack[r]{$+6.7121$\\{\scriptsize $[+6.4653,+6.9594]$}} & \shortstack[r]{$+0.2861$\\{\scriptsize $[+0.0911,+0.6427]$}} & \shortstack[r]{$+6.6265$\\{\scriptsize $[+6.2250,+6.9792]$}} \\
4 & \shortstack[r]{$+0.0215$\\{\scriptsize $[+0.0170,+0.0257]$}} & \shortstack[r]{$+4.3831$\\{\scriptsize $[+3.9086,+4.8110]$}} & \shortstack[r]{$+0.0217$\\{\scriptsize $[+0.0171,+0.0257]$}} & \shortstack[r]{$+4.6388$\\{\scriptsize $[+4.2733,+5.0027]$}} \\
\multicolumn{5}{l}{\textit{Qwen2.5-1.5B, WikiText}}\\*
2 & \shortstack[r]{$+2.3716$\\{\scriptsize $[+2.0444,+2.7201]$}} & \shortstack[r]{$+6.7150$\\{\scriptsize $[+6.5997,+6.8506]$}} & \shortstack[r]{$+2.1806$\\{\scriptsize $[+1.8704,+2.5207]$}} & \shortstack[r]{$+6.8266$\\{\scriptsize $[+6.6833,+6.9824]$}} \\
3 & \shortstack[r]{$+0.2008$\\{\scriptsize $[+0.1020,+0.3453]$}} & \shortstack[r]{$+6.8277$\\{\scriptsize $[+6.6639,+7.0005]$}} & \shortstack[r]{$+0.1817$\\{\scriptsize $[+0.0940,+0.3077]$}} & \shortstack[r]{$+6.8317$\\{\scriptsize $[+6.6431,+7.0241]$}} \\
4 & \shortstack[r]{$+0.0194$\\{\scriptsize $[+0.0166,+0.0225]$}} & \shortstack[r]{$+4.5696$\\{\scriptsize $[+4.4672,+4.6701]$}} & \shortstack[r]{$+0.0193$\\{\scriptsize $[+0.0164,+0.0226]$}} & \shortstack[r]{$+4.7412$\\{\scriptsize $[+4.5995,+4.8730]$}} \\
\multicolumn{5}{l}{\textit{StableLM-2-1.6B, PG19}}\\*
2 & \shortstack[r]{$+0.1303$\\{\scriptsize $[+0.1122,+0.1478]$}} & \shortstack[r]{$+0.0894$\\{\scriptsize $[+0.0647,+0.1143]$}} & \shortstack[r]{$+0.1353$\\{\scriptsize $[+0.1150,+0.1526]$}} & \shortstack[r]{$+0.2196$\\{\scriptsize $[+0.1823,+0.2503]$}} \\
3 & \shortstack[r]{$+0.0287$\\{\scriptsize $[+0.0221,+0.0350]$}} & \shortstack[r]{$+0.0586$\\{\scriptsize $[+0.0488,+0.0679]$}} & \shortstack[r]{$+0.0288$\\{\scriptsize $[+0.0230,+0.0340]$}} & \shortstack[r]{$+0.0650$\\{\scriptsize $[+0.0537,+0.0738]$}} \\
4 & \shortstack[r]{$+0.0050$\\{\scriptsize $[+0.0029,+0.0074]$}} & \shortstack[r]{$+0.0199$\\{\scriptsize $[+0.0161,+0.0234]$}} & \shortstack[r]{$+0.0049$\\{\scriptsize $[+0.0029,+0.0071]$}} & \shortstack[r]{$+0.0228$\\{\scriptsize $[+0.0169,+0.0290]$}} \\
\multicolumn{5}{l}{\textit{StableLM-2-1.6B, WikiText}}\\*
2 & \shortstack[r]{$+0.0370$\\{\scriptsize $[+0.0314,+0.0428]$}} & \shortstack[r]{$+0.0495$\\{\scriptsize $[+0.0389,+0.0605]$}} & \shortstack[r]{$+0.0449$\\{\scriptsize $[+0.0366,+0.0532]$}} & \shortstack[r]{$+0.0653$\\{\scriptsize $[+0.0529,+0.0786]$}} \\
3 & \shortstack[r]{$+0.0206$\\{\scriptsize $[+0.0174,+0.0239]$}} & \shortstack[r]{$+0.0488$\\{\scriptsize $[+0.0430,+0.0547]$}} & \shortstack[r]{$+0.0207$\\{\scriptsize $[+0.0175,+0.0239]$}} & \shortstack[r]{$+0.0507$\\{\scriptsize $[+0.0447,+0.0566]$}} \\
4 & \shortstack[r]{$+0.0050$\\{\scriptsize $[+0.0036,+0.0063]$}} & \shortstack[r]{$+0.0210$\\{\scriptsize $[+0.0180,+0.0240]$}} & \shortstack[r]{$+0.0049$\\{\scriptsize $[+0.0035,+0.0063]$}} & \shortstack[r]{$+0.0251$\\{\scriptsize $[+0.0216,+0.0286]$}} \\
\multicolumn{5}{l}{\textit{Qwen3-1.7B, PG19}}\\*
2 & \shortstack[r]{$+0.0499$\\{\scriptsize $[-0.0112,+0.1092]$}} & \shortstack[r]{$+0.7319$\\{\scriptsize $[+0.5189,+0.9676]$}} & \shortstack[r]{$+0.0033$\\{\scriptsize $[-0.0272,+0.0345]$}} & \shortstack[r]{$+2.9366$\\{\scriptsize $[+2.7724,+3.1281]$}} \\
3 & \shortstack[r]{$+0.0760$\\{\scriptsize $[+0.0621,+0.0903]$}} & \shortstack[r]{$-0.1477$\\{\scriptsize $[-0.1963,-0.0970]$}} & \shortstack[r]{$+0.0321$\\{\scriptsize $[+0.0196,+0.0438]$}} & \shortstack[r]{$+0.5980$\\{\scriptsize $[+0.5431,+0.6485]$}} \\
4 & \shortstack[r]{$+0.0044$\\{\scriptsize $[-0.0017,+0.0104]$}} & \shortstack[r]{$-0.0002$\\{\scriptsize $[-0.0030,+0.0029]$}} & \shortstack[r]{$+0.0059$\\{\scriptsize $[-0.0022,+0.0141]$}} & \shortstack[r]{$+0.0402$\\{\scriptsize $[+0.0313,+0.0490]$}} \\
\multicolumn{5}{l}{\textit{Qwen3-1.7B, WikiText}}\\*
2 & \shortstack[r]{$-0.0957$\\{\scriptsize $[-0.1297,-0.0600]$}} & \shortstack[r]{$+0.9448$\\{\scriptsize $[+0.8108,+1.0874]$}} & \shortstack[r]{$-0.0020$\\{\scriptsize $[-0.0241,+0.0211]$}} & \shortstack[r]{$+2.7555$\\{\scriptsize $[+2.5858,+2.9266]$}} \\
3 & \shortstack[r]{$+0.0476$\\{\scriptsize $[+0.0292,+0.0654]$}} & \shortstack[r]{$-0.0492$\\{\scriptsize $[-0.0799,-0.0156]$}} & \shortstack[r]{$+0.0002$\\{\scriptsize $[-0.0104,+0.0107]$}} & \shortstack[r]{$+0.3859$\\{\scriptsize $[+0.3299,+0.4469]$}} \\
4 & \shortstack[r]{$+0.0675$\\{\scriptsize $[+0.0317,+0.1235]$}} & \shortstack[r]{$+0.0207$\\{\scriptsize $[+0.0126,+0.0289]$}} & \shortstack[r]{$+0.0571$\\{\scriptsize $[+0.0191,+0.1194]$}} & \shortstack[r]{$+0.1908$\\{\scriptsize $[+0.1258,+0.2919]$}} \\
\end{longtable}
\endgroup

\section{Calibration sensitivity and whole-model precision}
\label{app:v5_studies}

\subsection{Alternative coordinate selectors}
\label{app:mask_robustness}

The selector comparison uses the three smaller checkpoints and the
continuation inputs of Appendix~\ref{app:protocol}. It varies only
the selected coordinates in the first layer, using min-offset keys
with $g=16$ at $2$, $3$, and $4$ bits. Values and all other layers'
keys remain native. Each selector supplies the same three output
substitutions, $CB$, $BC$, and $CC$, with common uncentred and
full-centring references. Prefix means are fitted from each evaluation
text's first $128$ native keys, independently of the books used to
select coordinates.

Threshold sensitivity uses strict persistence thresholds $2$, $3$, $5$, and
$10$ on the original eight calibration books. Two further selectors
apply threshold $5$ to the first and second four-book halves. A
separate eight-book PG19 calibration set supplies another threshold-$5$
selector. These books are disjoint from the original calibration and
evaluation books; every calibration window contains $2048$ tokens.
For each set, the persistence statistic is the maximum across its books of absolute temporal
mean divided by sample standard deviation. The two halves measure
within-set stability, while the separate set measures sensitivity
to replacing the calibration books.

Three random selectors match the original threshold-$5$ mask's
occupancy in every $g=16$ block. They sample the required number of
coordinates without replacement from the full block, allowing overlap
with the original mask and with one another. In
the two biased architectures, a parameter selector takes the largest
absolute coordinates of the analytic temporal mean of $R_tb_K$ over
positions $0$--$2047$. Its cardinality equals that of the original
threshold-$5$ mask; ties follow ascending head-major coordinate
index. This selector matches cardinality, whereas the random
selectors match block occupancy.

There are $11$ selectors in each biased architecture and $10$ in
Qwen3. Qwen3's threshold-$10$ mask is empty, so its three substitutions
equal the uncentred reconstruction at every precision. Selectors with
identical masks and reconstruction rules are equivalent independently
of their losses. Calibration subsets and random selectors measure
sensitivity rather than independent model replication.

\paragraph{Selected sets and controls.}
Qwen2.5's two half-sample masks, separate-sample mask, and parameter
mask exactly equal its original threshold-$5$ mask. StableLM's
parameter mask contains $686$ coordinates in $96$ blocks, leaving
$850$ block neighbours; the original mask touches $108$ blocks and
has $1042$ neighbours. Its three- and four-bit primary differences
from the original mask remain unresolved.
At fixed occupancy, all three random controls give smaller selected
gains in Qwen2.5 and smaller conditional neighbour gains in StableLM
than the original threshold-$5$ mask at every precision, with
simultaneous intervals for the paired differences below zero on both corpora and in the WikiText
block analysis. In Qwen3, the random masks give beneficial three-bit
selected substitutions despite the harmful threshold-$5$
substitution.

\paragraph{Precision and calibration comparisons.}
The simultaneous family resolves Qwen2.5's original-mask two-minus-four-bit
increase in conditional neighbour gain on both corpora and in the
WikiText block analysis. The smaller three-minus-four-bit increase,
and the three-bit conditional gain itself, have pointwise intervals
above zero but simultaneous intervals crossing zero. The residual
two-bit conditional gains at thresholds $2$ and $3$ also have
simultaneous intervals crossing zero on PG19 and in the WikiText
block analysis.
In StableLM, replacing the calibration books changes two-bit WikiText
selected gain by $-0.005104$ nats and conditional neighbour gain by
$+0.004697$; both direct differences are resolved in the text and
block analyses despite the preserved gain signs. In Qwen3, the
separate-book threshold-$5$ mask gives an adverse two-bit conditional
neighbour effect on WikiText under the text analysis, but its block
interval crosses zero; the second calibration half is unresolved
under both analyses. The four-bit original-mask selected gain on
WikiText is pointwise positive but unresolved simultaneously.
The first-layer mask comparison does not establish whole-model
robustness to recalibration.

\subsection{Whole-model keys and values}
\label{app:whole_precision}

The whole-model comparison reconstructs keys and values in every
layer of Qwen2.5-1.5B, StableLM-2-1.6B, and Qwen3-1.7B. It tests
five key/value precision pairs: $(4,4)$, $(2,4)$, $(3,4)$, $(2,2)$,
and $(3,3)$. The first three vary key precision at fixed value
precision. Comparing $(2,2)$ with $(2,4)$, and $(3,3)$ with $(3,4)$,
then varies value precision at fixed key precision. All nonnative
arms reconstruct values immediately, using the zero-preserving
per-head, per-token rule at the stated value precision.

Each layer uses its own threshold-$5$ mask from the original eight
calibration books. The total numbers of selected coordinates across
layers are $168$, $1451$, and $305$, respectively. Empty masks remain
part of the policy; Qwen2.5 layers $20$ and $27$ select no coordinates.
Centring uses each layer's fixed FP32 mean from its first $128$ native keys.
The native prefill supplies the common boundary prediction before
cache reconstruction, followed by the same $1919$ one-token updates
as the first-layer experiments.

At each precision pair, immediate channel-grouped keys use the seven
reconstructions $BB$, $CB$, $BC$, $CC$, $FB$, $FC$, and full centring,
with min-offset grids and $g=16$. The two eligible architectures also
include positional parameter-bias reconstruction. Unlike the isolated
first-layer intervention, these policies can change incoming keys
and queries in later layers. The resulting loss contrasts therefore
include feedback through the model. Both complete grids are still
fitted from the same input within an arm; different arms need not
receive the same later-layer input.

Buffered comparisons retain the most recent unsealed keys in native
precision, with residual length $R=128$. They include uncentred and
fully centred channel-$16$ representations, uncentred token-$32$
grouping, and, in the biased architectures, parameter correction
under both grouping axes. Parameter correction subtracts and restores
the same $R_tb_K$ at each absolute position. Prefix centring uses
the layer's fixed prefix mean. The native tail remains unshifted
and unquantized until sealing.

The query that closes a buffer reads its native keys; later queries
read the sealed reconstruction. At the final cache length of $2047$,
each buffered policy has $1920$ sealed keys and a native tail of
$127$ keys. This comparison holds buffer timing fixed, although
channel-$16$ and token-$32$ still
differ in grouping axis, group size, and storage cost. These are
comparisons of the specified representations with a common value
policy, rather than complete implementations of the cited systems
at equal memory.

The matrix contains $66$ policies in each biased architecture and
$51$ in Qwen3, including one common FP16 reference per model. Every
policy uses all eight PG19 evaluation books and all thirty WikiText
windows.

\begin{figure}[p]
\centering
\plotlegenditem{msdata1}{*}{PG19: 8 books}
\quad
\plotlegenditem{msdata3}{square*}{WikiText: 30 windows}
\quad
\plotlegenditem{msdata4}{diamond}{WikiText: 6 blocks}
\par\smallskip
\makebox[.398\linewidth][l]{\hspace{.122\linewidth}\makebox[.244\linewidth]{\shortstack{\footnotesize Selected\\[-1pt]\footnotesize $BB-CB$}}}\hfill\makebox[.287\linewidth]{\shortstack{\footnotesize Neighbours\\[-1pt]\footnotesize $BB-BC$}}\hfill\makebox[.287\linewidth]{\shortstack{\footnotesize Conditional neighbours\\[-1pt]\footnotesize $CB-CC$}}
\par\smallskip
\begin{subfigure}[t]{\linewidth}
\caption{Qwen2.5-1.5B}
\label{fig:whole_primary_qwen25_1p5b}
\centering
\includegraphics[width=.398\linewidth]{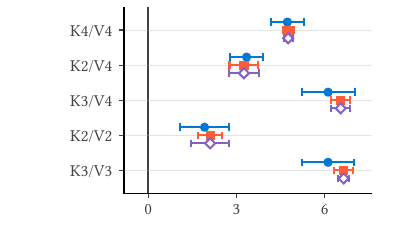}
\hfill
\includegraphics[width=.287\linewidth]{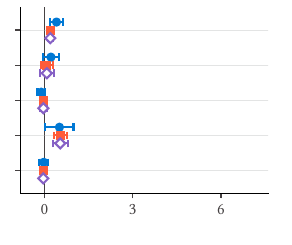}
\hfill
\includegraphics[width=.287\linewidth]{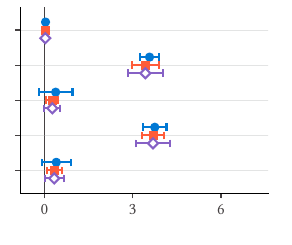}
\end{subfigure}
\par\smallskip
\begin{subfigure}[t]{\linewidth}
\caption{StableLM-2-1.6B}
\label{fig:whole_primary_stablelm2}
\centering
\includegraphics[width=.398\linewidth]{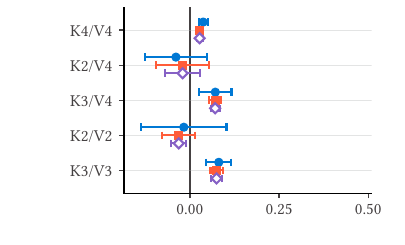}
\hfill
\includegraphics[width=.287\linewidth]{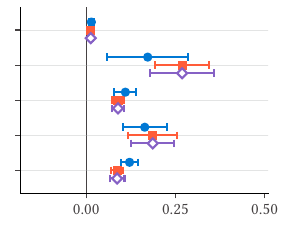}
\hfill
\includegraphics[width=.287\linewidth]{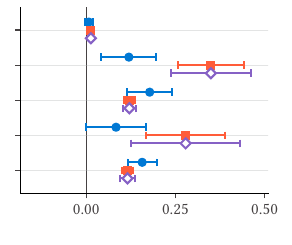}
\end{subfigure}
\par\smallskip
\begin{subfigure}[t]{\linewidth}
\caption{Qwen3-1.7B}
\label{fig:whole_primary_qwen3_1p7b}
\centering
\includegraphics[width=.398\linewidth]{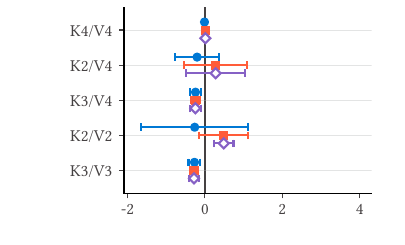}
\hfill
\includegraphics[width=.287\linewidth]{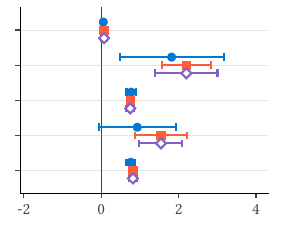}
\hfill
\includegraphics[width=.287\linewidth]{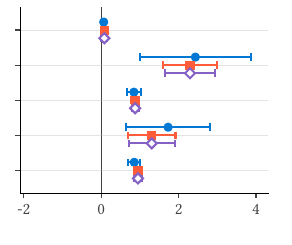}
\end{subfigure}
\par\smallskip
{\footnotesize NLL gain (nats/token).\par}
\caption{Whole-model output effects by key/value precision; positive values lower NLL. Bands give approximate $95\%$ simultaneous coverage for the $30$-contrast output family, calibrated separately by model and corpus. PG19 resamples eight books; WikiText resamples thirty windows or six consecutive five-window blocks. Neither article alignment nor block independence is established. WikiText means agree up to rounding. Each model row shares a horizontal scale.}
\label{fig:whole_primary}
\end{figure}

\begin{figure}[p]
\centering
\plotlegenditem{msdata1}{*}{PG19: 8 books}
\quad
\plotlegenditem{msdata3}{square*}{WikiText: 30 windows}
\quad
\plotlegenditem{msdata4}{diamond}{WikiText: 6 blocks}
\par\smallskip
\makebox[.398\linewidth][l]{\hspace{.122\linewidth}\makebox[.244\linewidth]{\shortstack{\footnotesize Selected\\[-1pt]\footnotesize $BB-CB$}}}\hfill\makebox[.287\linewidth]{\shortstack{\footnotesize Neighbours\\[-1pt]\footnotesize $BB-BC$}}\hfill\makebox[.287\linewidth]{\shortstack{\footnotesize Conditional neighbours\\[-1pt]\footnotesize $CB-CC$}}
\par\smallskip
\begin{subfigure}[t]{\linewidth}
\caption{Qwen2.5-1.5B}
\label{fig:whole_changes_qwen25_1p5b}
\centering
\includegraphics[width=.398\linewidth]{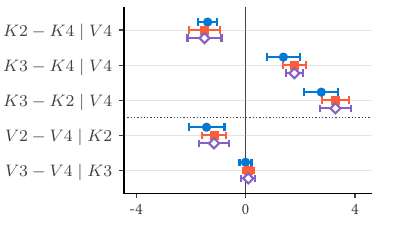}
\hfill
\includegraphics[width=.287\linewidth]{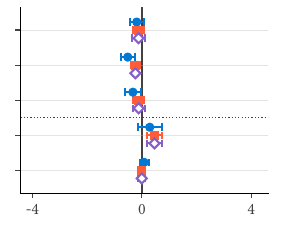}
\hfill
\includegraphics[width=.287\linewidth]{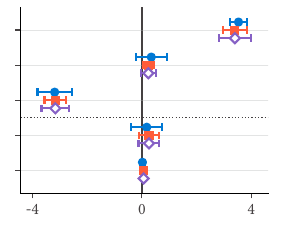}
\end{subfigure}
\par\smallskip
\begin{subfigure}[t]{\linewidth}
\caption{StableLM-2-1.6B}
\label{fig:whole_changes_stablelm2}
\centering
\includegraphics[width=.398\linewidth]{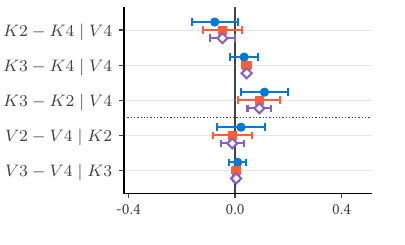}
\hfill
\includegraphics[width=.287\linewidth]{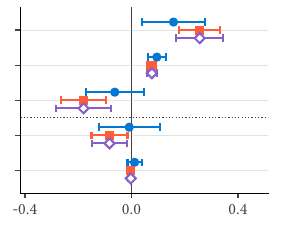}
\hfill
\includegraphics[width=.287\linewidth]{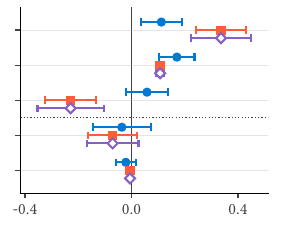}
\end{subfigure}
\par\smallskip
\begin{subfigure}[t]{\linewidth}
\caption{Qwen3-1.7B}
\label{fig:whole_changes_qwen3_1p7b}
\centering
\includegraphics[width=.398\linewidth]{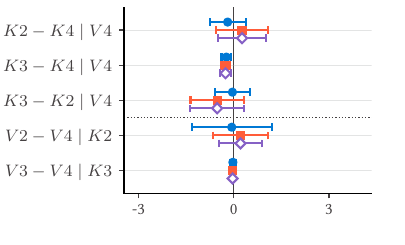}
\hfill
\includegraphics[width=.287\linewidth]{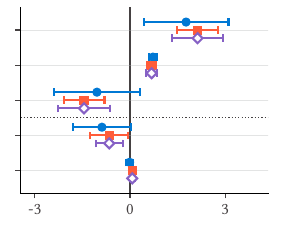}
\hfill
\includegraphics[width=.287\linewidth]{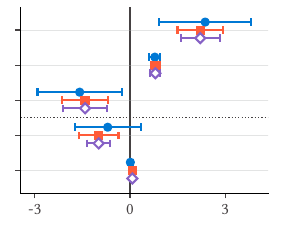}
\end{subfigure}
\par\smallskip
{\footnotesize Change in NLL gain (nats/token).\par}
\caption{Precision-induced changes in whole-model output effects. The first three rows vary key precision at four-bit values; the last two vary value precision at fixed key precision. Positive changes indicate larger gains at the left precision. Contrasts are paired within texts before averaging or resampling. Bands use Figure~\ref{fig:whole_primary}'s $30$-contrast family and sampling units, without simultaneous coverage across models or corpora.}
\label{fig:whole_changes}
\end{figure}

\paragraph{Absolute loss and output effects.}
Table~\ref{tab:whole_pg19} complements the main-text WikiText losses.
Figures~\ref{fig:whole_primary} and~\ref{fig:whole_changes} report the
complete primary output family, including effects whose intervals cross
zero. Joint gains, interactions, native-selected controls, and absolute
differences from FP16 use pointwise intervals. For example, Qwen2.5's K3/V4 conditional neighbour gain has
a positive simultaneous interval on WikiText under text resampling, but
not under block resampling or on PG19. Qwen3's K4/V4 conditional gain
has a positive WikiText block interval but an unresolved text interval.
Its K2/V2 selected gain likewise has a positive WikiText block interval
and an unresolved text interval.
The displayed analyses can therefore differ in whether they resolve an effect.

\paragraph{Changing value precision.}
At fixed two-bit keys, lowering value precision from four to two bits
reduces Qwen2.5's selected gain on both corpora, including WikiText
blocking, while its change in conditional neighbour gain is unresolved.
In Qwen3, the same value-precision change reduces the WikiText
conditional neighbour gain by $0.9893$ nats $[0.3634,1.6152]$, also
resolved under blocking; the PG19 change is unresolved. StableLM's
WikiText neighbour-only gain decreases by $0.0823$ nats
$[0.0148,0.1498]$, also resolved under blocking, while its conditional
change is unresolved. At fixed three-bit keys, most value-precision
effects are unresolved. Qwen3's WikiText conditional gain increases by
$0.0726$ nats $[0.0025,0.1427]$, also resolved under blocking; its
smaller neighbour-only increase is unresolved in the block analysis.
Thus a change in value reconstruction can change the measured effect
of a key substitution, even with key precision and masks held fixed.

\paragraph{Common-buffer representations.}
Tables~\ref{tab:whole_representations_wikitext}
and~\ref{tab:whole_representations_pg19} retain all specified reference
representations. Their pairwise contrasts use the separate
representation family. The token-bias benefit at two-bit keys does
not extend uniformly to higher precision: four-bit differences are
unresolved on both corpora in both eligible models, and the three-bit
benefit is resolved only for StableLM K3/V4 on WikiText, including
blocking. Corrected channel and token representations can also be
unresolved relative to one another. In StableLM, every WikiText
comparison between buffered channel bias correction and unshifted
token grouping is unresolved under both text and block resampling.
These intervals do not establish equivalence.

\begin{table}[t]
\centering\small
\setlength{\tabcolsep}{4.5pt}
\caption{Whole-model PG19 NLL (nats/token), with Table~\ref{tab:whole_wikitext}'s per-layer masks, precisions and reconstructions. Average $1920$ labels per book, then eight books. Figures~\ref{fig:whole_primary} and~\ref{fig:whole_changes} give simultaneous primary-effect/precision-comparison uncertainty.}
\label{tab:whole_pg19}
\begin{tabular}{@{}rrrrrrr@{}}
\toprule
K/V & BB & CB & BC & CC & FB & Full \\
\midrule
\multicolumn{7}{l}{\textbf{Qwen2.5-1.5B}; FP16 = 2.5630} \\
4/4 & 7.3471 & 2.6172 & 6.9392 & 2.5814 & 2.6138 & 2.5850 \\
2/4 & 9.7964 & 6.4523 & 9.5765 & 2.8830 & 6.3096 & 2.9709 \\
3/4 & 9.1132 & 2.9986 & 9.2213 & 2.6184 & 3.0178 & 2.6214 \\
2/2 & 10.0337 & 8.1162 & 9.5254 & 4.3686 & 7.9477 & 4.5452 \\
3/3 & 9.1728 & 3.0601 & 9.1994 & 2.6581 & 3.0708 & 2.6610 \\
\midrule
\multicolumn{7}{l}{\textbf{StableLM-2-1.6B}; FP16 = 2.5021} \\
4/4 & 2.6550 & 2.6178 & 2.6406 & 2.6106 & 2.6153 & 2.6341 \\
2/4 & 5.5006 & 5.5398 & 5.3283 & 5.4202 & 5.4330 & 5.0530 \\
3/4 & 3.1801 & 3.1088 & 3.0703 & 2.9310 & 3.0594 & 3.0346 \\
2/2 & 5.7405 & 5.7576 & 5.5765 & 5.6741 & 5.6320 & 5.3327 \\
3/3 & 3.1920 & 3.1110 & 3.0706 & 2.9542 & 3.0736 & 3.0805 \\
\midrule
\multicolumn{7}{l}{\textbf{Qwen3-1.7B}; FP16 = 3.0038} \\
4/4 & 3.1704 & 3.1803 & 3.1162 & 3.1160 & 3.1574 & 3.0770 \\
2/4 & 9.5566 & 9.7579 & 7.7373 & 7.3262 & 8.4936 & 5.5556 \\
3/4 & 4.8058 & 5.0477 & 4.0300 & 4.2031 & 3.9570 & 3.3312 \\
2/2 & 9.4801 & 9.7438 & 8.5471 & 8.0159 & 8.6477 & 6.1136 \\
3/3 & 4.8731 & 5.1416 & 4.1117 & 4.2875 & 4.0238 & 3.3658 \\
\bottomrule
\end{tabular}
\end{table}

\begin{table}[t]
\centering\small
\setlength{\tabcolsep}{4.5pt}
\caption{Whole-model WikiText representation NLL (nats/token). Channel groups contain $16$ coordinates; token groups, $32$ tokens; both buffered policies seal at $R=128$. Quantized arms reconstruct values immediately per head/token at the stated precision. Full uses fixed native-prefix means; Bias subtracts/restores position-dependent projection bias, unavailable in Qwen3. Common buffering does not equalize storage.}
\label{tab:whole_representations_wikitext}
\begin{tabular}{@{}rrrrrrrrr@{}}
\toprule
 & \multicolumn{3}{c}{Immediate channel} & \multicolumn{3}{c}{Buffered channel, R128} & \multicolumn{2}{c}{Token, G32/R128} \\
\cmidrule(lr){2-4}\cmidrule(lr){5-7}\cmidrule(l){8-9}
K/V & Base & Full & Bias & Base & Full & Bias & Base & Bias \\
\midrule
\multicolumn{9}{l}{\textbf{Qwen2.5-1.5B}; FP16 = 2.1986} \\
4/4 & 6.9991 & 2.2122 & 2.2123 & 7.2960 & 2.2086 & 2.2080 & 2.2062 & 2.2073 \\
2/4 & 9.2057 & 2.4941 & 2.4092 & 9.2557 & 2.3241 & 2.2809 & 2.2636 & 2.2509 \\
3/4 & 9.0524 & 2.2426 & 2.2326 & 7.8326 & 2.2215 & 2.2169 & 2.2126 & 2.2119 \\
2/2 & 9.8291 & 4.1008 & 3.7169 & 9.8107 & 3.5555 & 3.2881 & 3.3216 & 3.2324 \\
3/3 & 9.2506 & 2.2741 & 2.2649 & 7.9418 & 2.2505 & 2.2456 & 2.2435 & 2.2426 \\
\midrule
\multicolumn{9}{l}{\textbf{StableLM-2-1.6B}; FP16 = 2.1852} \\
4/4 & 2.2566 & 2.2305 & 2.1954 & 2.2104 & 2.1963 & 2.1903 & 2.1907 & 2.1910 \\
2/4 & 5.1982 & 4.7434 & 2.4310 & 4.3556 & 3.5697 & 2.2375 & 2.2356 & 2.2220 \\
3/4 & 2.5993 & 2.4680 & 2.2229 & 2.3557 & 2.2380 & 2.1962 & 2.1958 & 2.1932 \\
2/2 & 5.5242 & 5.0967 & 2.6378 & 4.7456 & 3.8442 & 2.3454 & 2.3488 & 2.3238 \\
3/3 & 2.6207 & 2.4891 & 2.2368 & 2.3722 & 2.2511 & 2.2086 & 2.2088 & 2.2072 \\
\midrule
\multicolumn{9}{l}{\textbf{Qwen3-1.7B}; FP16 = 2.7972} \\
4/4 & 3.0573 & 2.8020 & \textemdash & 2.8744 & 2.7898 & \textemdash & 2.8160 & \textemdash \\
2/4 & 10.2127 & 5.0265 & \textemdash & 8.6200 & 3.4177 & \textemdash & 2.8583 & \textemdash \\
3/4 & 4.2776 & 3.1149 & \textemdash & 3.0196 & 3.0521 & \textemdash & 2.8194 & \textemdash \\
2/2 & 10.2431 & 5.6733 & \textemdash & 8.7793 & 4.1192 & \textemdash & 2.9464 & \textemdash \\
3/3 & 4.4205 & 3.1085 & \textemdash & 2.9967 & 3.0481 & \textemdash & 2.8174 & \textemdash \\
\bottomrule
\end{tabular}
\end{table}

\begin{table}[t]
\centering\small
\setlength{\tabcolsep}{4.5pt}
\caption{Whole-model PG19 representation NLL (nats/token), averaged over eight books; policies and buffer schedule match Table~\ref{tab:whole_representations_wikitext}. Pairwise reference-representation contrasts use a separate simultaneous family; WikiText also uses block resampling.}
\label{tab:whole_representations_pg19}
\begin{tabular}{@{}rrrrrrrrr@{}}
\toprule
 & \multicolumn{3}{c}{Immediate channel} & \multicolumn{3}{c}{Buffered channel, R128} & \multicolumn{2}{c}{Token, G32/R128} \\
\cmidrule(lr){2-4}\cmidrule(lr){5-7}\cmidrule(l){8-9}
K/V & Base & Full & Bias & Base & Full & Bias & Base & Bias \\
\midrule
\multicolumn{9}{l}{\textbf{Qwen2.5-1.5B}; FP16 = 2.5630} \\
4/4 & 7.3471 & 2.5850 & 2.5776 & 7.9184 & 2.5754 & 2.5718 & 2.5728 & 2.5740 \\
2/4 & 9.7964 & 2.9709 & 2.7830 & 9.8670 & 2.6880 & 2.6358 & 2.6169 & 2.6033 \\
3/4 & 9.1132 & 2.6214 & 2.6032 & 7.8982 & 2.5821 & 2.5798 & 2.5750 & 2.5733 \\
2/2 & 10.0337 & 4.5452 & 3.9866 & 9.8823 & 3.8839 & 3.5380 & 3.5596 & 3.4648 \\
3/3 & 9.1728 & 2.6610 & 2.6450 & 7.9594 & 2.6210 & 2.6220 & 2.6121 & 2.6119 \\
\midrule
\multicolumn{9}{l}{\textbf{StableLM-2-1.6B}; FP16 = 2.5021} \\
4/4 & 2.6550 & 2.6341 & 2.5172 & 2.5419 & 2.5280 & 2.5092 & 2.5073 & 2.5077 \\
2/4 & 5.5006 & 5.0530 & 2.7963 & 4.9442 & 4.0226 & 2.5583 & 2.5507 & 2.5369 \\
3/4 & 3.1801 & 3.0346 & 2.5515 & 2.7560 & 2.5992 & 2.5156 & 2.5112 & 2.5103 \\
2/2 & 5.7405 & 5.3327 & 3.0036 & 5.1813 & 4.1978 & 2.6759 & 2.6615 & 2.6401 \\
3/3 & 3.1920 & 3.0805 & 2.5664 & 2.7706 & 2.6146 & 2.5286 & 2.5242 & 2.5246 \\
\midrule
\multicolumn{9}{l}{\textbf{Qwen3-1.7B}; FP16 = 3.0038} \\
4/4 & 3.1704 & 3.0770 & \textemdash & 3.0577 & 3.0311 & \textemdash & 3.0140 & \textemdash \\
2/4 & 9.5566 & 5.5556 & \textemdash & 8.5560 & 3.9213 & \textemdash & 3.0695 & \textemdash \\
3/4 & 4.8058 & 3.3312 & \textemdash & 3.2387 & 3.1545 & \textemdash & 3.0147 & \textemdash \\
2/2 & 9.4801 & 6.1136 & \textemdash & 8.1868 & 4.5473 & \textemdash & 3.2063 & \textemdash \\
3/3 & 4.8731 & 3.3658 & \textemdash & 3.2737 & 3.1780 & \textemdash & 3.0156 & \textemdash \\
\bottomrule
\end{tabular}
\end{table}

\subsection{Paired effects and simultaneous uncertainty}
\label{app:v5_statistics}

The primary effects are selected gain $L_{BB}-L_{CB}$,
neighbour-only gain $L_{BB}-L_{BC}$, and conditional neighbour gain
$L_{CB}-L_{CC}$. Joint gain, native-selected controls when present,
interaction, absolute NLL, and differences from FP16 are also
reported. Precision and selector changes compare paired effects
within each text before averaging or resampling.

For each model and corpus, the selector family contains all three
primary effects at each precision and selector, all three pairwise
precision changes, and each effect's change from the original
threshold-$5$ selector. Symbolically identical contrasts share one
family member after substituting reconstruction aliases and cancelling
coefficients, retaining exact-zero contrasts. This gives $181$, $289$, and $244$ distinct family
members in Qwen2.5, StableLM, and Qwen3.

The whole-model output family contains $30$ effects: the three
primary gains at each of five precision pairs, and their changes
for $(2,4)-(4,4)$, $(3,4)-(4,4)$, $(3,4)-(2,4)$,
$(2,2)-(2,4)$, and $(3,3)-(3,4)$. A separate reference-representation
family compares all unordered pairs among immediate channel baseline,
full centring, and eligible bias correction; their buffered channel
counterparts; and buffered token baseline and eligible bias
correction, at each precision pair. This family has $140$ comparisons
in each biased model and $50$ in Qwen3. The factorial $CC$ is also
an implementable policy and is assessed through the output family.

All intervals use $20{,}000$ paired bootstrap draws and linear quantiles. Let $\widehat\theta_j$ be the mean paired
effect for contrast $j$, $s_j$ its original-sample standard error,
and $\widehat\theta_j^*$ its bootstrap mean. An approximate
simultaneous interval within a family is
\[
 \widehat\theta_j\pm q_{0.95}s_j,\qquad
 q_{0.95}=\operatorname{quantile}_{0.95}
 \left(\max_{j:s_j>0}
 \frac{|\widehat\theta_j^*-\widehat\theta_j|}{s_j}\right).
\]
Exactly constant effects retain their exact interval. Standard errors
are computed from the original sample, not re-estimated in each draw.
Pointwise percentile intervals accompany these bands. Intervals outside
the selector and whole-model precision studies are pointwise; each
experiment's sampling units are specified in its methods.
Each family is calibrated separately by model and corpus, so the
bands do not provide simultaneous coverage across the entire study.

For WikiText dependence sensitivity, we also average paired effects
within six consecutive blocks of five windows and repeat the
bootstrap with these six units. Equal block sizes preserve the mean
effect. These blocks are not verified article boundaries and need
not be independent. Both the text and block analyses condition on
the specified calibration sets; the selector comparison does not
estimate a distribution over all possible calibration samples.

\section{Quantization arithmetic and diagnostic scope}
\label{app:arithmetic}

\subsection{Fixed shifts and positional shifts}
For a fixed shift $\mu$ within a head of dimension $d$, restoring it adds
$q^\top\mu/\sqrt d$ to every visible logit for query $q$.
Ordinary softmax cancels this common addition, including in the presence
of fixed position-dependent additive biases. The identity concerns a
shift common to the participating keys, not the error produced when
those keys are quantized. Quantization can turn small differences in
inputs or fitted ranges into changes of a coarse reconstruction code.
A nonlinear transformation of logits before softmax can also break
common-shift invariance. Gemma-2's logit soft-cap requires restoring
the mean before that transformation.

\subsection{Endpoint error and round-to-nearest ties}
\label{app:endpoint}

Consider one four-bit block with minimum $m<0<M$, exact real arithmetic,
and an inactive scale floor. Let
\[
s=\frac{M-m}{15},\qquad r=-\frac{m}{s},\qquad
z=R(r),\qquad d=r-R(r),
\]
where $R$ rounds to the nearest integer with ties to even.
Here $0<r<15$, so clipping the integer zero point does not change it.
The zero-preserving quantizer rounds before adding that zero point:
\[
q(x)=\operatorname{clip}_{[0,15]}\!\left(R(x/s)+z\right),
\qquad Q_{\rm zp}(x)=s(q(x)-z).
\]
Its endpoint errors are
\begin{equation}
Q_{\rm zp}(m)-m=sd,\qquad
Q_{\rm zp}(M)-M=s\left(d-\mathbf{1}\{d=1/2\}\right).
\label{eq:endpoint_error}
\end{equation}
Thus both endpoints have the same error away from the exceptional
half tie, and each endpoint error has magnitude at most $s/2$.

\paragraph{Proof.}
Round-to-nearest-even is odd, so $R(-r)=-R(r)$ and $q(m)=0$.
The minimum therefore reconstructs to $-sz$, with error $sd$.
For the maximum, $M/s=15-r$. If $r$ is not a half-integer, its unique
nearest integer gives $R(15-r)=15-R(r)$, hence $q(M)=15$ and error $sd$.
At a half tie, write $r=n+1/2$ for $n\in\{0,\ldots,14\}$.
When $n$ is even, $z=n$ and $R(15-r)=14-n$, so the maximum receives code
$14$: its error is $-s/2$, whereas the minimum's is $+s/2$.
When $n$ is odd, $z=n+1$ and $R(15-r)=15-n$, giving raw code $16$.
Clipping yields code $15$ and error $-s/2$ at both endpoints.
These two cases give Eq.~\eqref{eq:endpoint_error}.
Integer-translation invariance of rounding across an odd shift cannot
be used at an exact half tie. For example, with $s=1$, $m=-1/2$, and
$M=14.5$, the reconstructed endpoints are $0$ and $14$.

The min-offset quantizer uses the same step on this block but retains
the real-valued origin:
\[
Q_{\min}(x)=s\operatorname{clip}_{[0,15]}
\!\left(R((x-m)/s)\right)+m.
\]
Its normalized endpoints are exactly $0$ and $15$, so
$Q_{\min}(m)=m$ and $Q_{\min}(M)=M$. This property protects extrema;
interior coordinates still round on the shared grid.

\paragraph{A constant endpoint can acquire temporal error.}
Suppose a channel equals a fixed positive maximum $A$ at every position,
while another channel supplies a minimum $m_t$ satisfying
$-A/29<m_t<0$. All remaining entries lie between these extrema.
Then
\[
0<r_t=\frac{-15m_t}{A-m_t}<\frac12,
\qquad z_t=0,
\qquad Q_{{\rm zp},t}(A)=A-m_t.
\]
The constant channel therefore acquires error $-m_t$. For $A=30$,
changing the minimum from $-0.5$ to $-0.75$ changes its reconstruction
from $30.5$ to $30.75$; min-offset reconstructs $30$ in both cases.
A fixed query sees a common logit contribution from the original
constant channel, but the reconstructed contribution can vary across
key positions. This is one possible source of attention-relevant error.
Its prevalence in a native sequence requires measurement: selected
channels can be interior, several can share a block, and endpoint
ownership can change over time.

The proof assumes a strictly spanning-zero block and $s=(M-m)/15$.
A one-sided block uses the zero-expanded calibration interval, and an
active floor changes the relation $M/s=15-r$. Implemented FP32 range
arithmetic and the final model-dtype cast can also change endpoint codes
or errors near a tie. The numerical diagnostics below distinguish these
operations from the exact-arithmetic identity.

\subsection{Native-key arithmetic measurements}
\label{app:native_arithmetic}
The arithmetic diagnostic uses all $114$ native layer-$0$ captures from
the three smaller models: eight PG19 and thirty WikiText texts each,
with keys at positions $0$--$2046$. Each window uses the same
calibration mask and one CPU-fitted FP32 first-$128$ mean across all
three grids. We compare complete baseline and selectively centred
reconstructions at $g=16$, retaining $S$, $N$, and $U$.
The traced reconstructions use the same cache transformation on CPU inputs.

For each coordinate, reconstruction error is decomposed into its
temporal mean and a zero-mean temporal residual. Squared errors average
over positions and coordinates, then equally over texts within each
corpus. Endpoint membership is measured on each grid's input: native
keys for $B$ and FP16-centred residuals for $C$. Ties at either block
extremum count as endpoint events; constant blocks are counted once. Endpoint and interior event
allocations use a common denominator and sum to total squared error.
Their separately masked temporal variances require the signed covariance
term and are not additive in isolation. An endpoint-only predictor uses
Eq.~\eqref{eq:endpoint_error} on eligible spanning-zero blocks, with
zero prediction on interior or ineligible events.

FP32 grid reconstruction, the quantizer's FP16 output cast, and the
subtraction/add-back casts are measured separately. Cast-increment MSE
is not an additive share of total error because it has a cross term with
grid error. For example, Qwen2.5 WikiText selected baseline MSE is
$113.0196$ before the final quantizer cast and $113.0236$ afterward;
the cast increment has MSE $0.001245$. The coarse-grid error is already
present before FP16 reconstruction.

Endpoint arithmetic accounts for part of the selected error. For baseline
zero-preserving grids on WikiText,
endpoint events carry $34.9\%$, $30.8\%$, and $9.9\%$ of selected
temporal squared error for Qwen2.5, Qwen3, and StableLM, respectively;
the endpoint-only predictor reduces temporal residual variance by
$31.1\%$, $28.8\%$, and $9.6\%$. These fractions pool squared-error
numerators and denominators within each model/corpus. The median selected
coordinate's endpoint frequency is zero on Qwen2.5 and StableLM.
The example in Appendix~\ref{app:endpoint} therefore describes one
mechanism rather than the typical selected coordinate.

Changing the grid can also separate selected and neighbour effects.
On Qwen3 WikiText, min-offset selective centring increases selected MSE
from $0.8607$ to $1.7941$ while reducing neighbour MSE from $2.9335$
to $0.9896$; PG19 has the same directions. Lower neighbour error alone
does not establish a uniformly better reconstruction.

Exact-arithmetic predictions and implemented codes are also separate.
Among $982{,}434$ eligible Qwen2.5 WikiText baseline groups, $2455$
have exact half ties. FP32 arithmetic changes $318$ zero points and
$318$ endpoint codes relative to exact real arithmetic.
CPU and GPU reductions can produce different prefix means. Across
windows, groups, and baseline/centred states, the largest
relative CPU/GPU total-MSE difference is $0.01535\%$ and the largest
varying-MSE difference is $1.016\%$. The CPU measurements describe
quantizer arithmetic; the GPU native-query measurements below retain
their own numerical values.

\begingroup\footnotesize
\setlength{\tabcolsep}{4pt}
\begin{longtable}{lrrrr}
\caption{Native-key error before/after selective centring ($B\to C$) in complete fitted blocks; $S$: selected coordinates; $N$: unselected block neighbours. Temporal MSE removes each coordinate's mean error. Layer-$0$ CPU arithmetic uses FP32 four-bit grids, $g=16$ and FP16 cache reconstruction, including casts. Average over positions/coordinates, then equally over eight PG19 books or thirty WikiText windows. Endpoint and cast decompositions use the same native captures.}
\label{tab:arithmetic_diagnostics}\\
\toprule
& \multicolumn{2}{c}{Selected $S$} & \multicolumn{2}{c}{Neighbours $N$} \\
\cmidrule(lr){2-3}\cmidrule(lr){4-5}
Key grid & MSE & Temporal MSE & MSE & Temporal MSE \\
\midrule
\endfirsthead
\multicolumn{5}{l}{\tablename\ \thetable\ (continued)}\\
\toprule
& \multicolumn{2}{c}{Selected $S$} & \multicolumn{2}{c}{Neighbours $N$} \\
\cmidrule(lr){2-3}\cmidrule(lr){4-5}
Key grid & MSE & Temporal MSE & MSE & Temporal MSE \\
\midrule
\endhead
\midrule
\multicolumn{5}{r}{Continued on next page}\\
\endfoot
\bottomrule
\endlastfoot
\multicolumn{5}{l}{\textit{Qwen2.5-1.5B, PG19}}\\*
Zero-preserving & $113.1\!\to\!0.01745$ & $26.64\!\to\!0.01735$ & $3.388\!\to\!0.01435$ & $0.594\!\to\!0.01426$ \\
Min-offset & $77.48\!\to\!0.016$ & $17.45\!\to\!0.01597$ & $74.5\!\to\!0.01181$ & $24.74\!\to\!0.01177$ \\
Symmetric & $102.3\!\to\!0.02992$ & $25.28\!\to\!0.02982$ & $3.428\!\to\!0.02539$ & $0.6322\!\to\!0.02523$ \\
\multicolumn{5}{l}{\textit{Qwen2.5-1.5B, WikiText}}\\*
Zero-preserving & $113\!\to\!0.01761$ & $27.62\!\to\!0.01755$ & $3.332\!\to\!0.01481$ & $0.6353\!\to\!0.01469$ \\
Min-offset & $78.12\!\to\!0.01616$ & $20.27\!\to\!0.01613$ & $74.32\!\to\!0.01175$ & $25.16\!\to\!0.01169$ \\
Symmetric & $103.4\!\to\!0.02986$ & $24.89\!\to\!0.02977$ & $3.372\!\to\!0.02628$ & $0.6753\!\to\!0.02604$ \\
\multicolumn{5}{l}{\textit{Qwen3-1.7B, PG19}}\\*
Zero-preserving & $2.437\!\to\!0.1522$ & $1.596\!\to\!0.1465$ & $1.13\!\to\!0.5676$ & $0.8733\!\to\!0.4259$ \\
Min-offset & $0.8655\!\to\!1.806$ & $0.6497\!\to\!1.699$ & $2.97\!\to\!0.9985$ & $1.961\!\to\!0.8755$ \\
Symmetric & $4.307\!\to\!0.1392$ & $1.819\!\to\!0.1332$ & $1.523\!\to\!0.76$ & $0.9431\!\to\!0.4192$ \\
\multicolumn{5}{l}{\textit{Qwen3-1.7B, WikiText}}\\*
Zero-preserving & $2.351\!\to\!0.1525$ & $1.648\!\to\!0.1503$ & $1.153\!\to\!0.5745$ & $0.9133\!\to\!0.4416$ \\
Min-offset & $0.8607\!\to\!1.794$ & $0.6737\!\to\!1.619$ & $2.934\!\to\!0.9896$ & $1.939\!\to\!0.8396$ \\
Symmetric & $4.4\!\to\!0.1326$ & $1.864\!\to\!0.1304$ & $1.585\!\to\!0.7717$ & $1.003\!\to\!0.4197$ \\
\multicolumn{5}{l}{\textit{StableLM-2-1.6B, PG19}}\\*
Zero-preserving & $0.2794\!\to\!0.007182$ & $0.1342\!\to\!0.006806$ & $0.07726\!\to\!0.03703$ & $0.07561\!\to\!0.03695$ \\
Min-offset & $0.2478\!\to\!0.007634$ & $0.1411\!\to\!0.007563$ & $0.07482\!\to\!0.03329$ & $0.07328\!\to\!0.03324$ \\
Symmetric & $0.3393\!\to\!0.01329$ & $0.117\!\to\!0.01221$ & $0.1314\!\to\!0.06354$ & $0.1303\!\to\!0.06342$ \\
\multicolumn{5}{l}{\textit{StableLM-2-1.6B, WikiText}}\\*
Zero-preserving & $0.2804\!\to\!0.007072$ & $0.1359\!\to\!0.006612$ & $0.07727\!\to\!0.03717$ & $0.07604\!\to\!0.03708$ \\
Min-offset & $0.2467\!\to\!0.007541$ & $0.1382\!\to\!0.007467$ & $0.07492\!\to\!0.03341$ & $0.07325\!\to\!0.03336$ \\
Symmetric & $0.3402\!\to\!0.01302$ & $0.1174\!\to\!0.01196$ & $0.1309\!\to\!0.06391$ & $0.1296\!\to\!0.06377$ \\
\end{longtable}
\endgroup

\subsection{Constant inputs under sequence-dependent grids}
\label{app:constant_input}
Equation~\eqref{eq:code_residual} separates changes in the fitted grid
from code changes induced by the native input's deviation from a fixed
reference. A one-code disagreement introduces a full grid step, which
can be large relative to that deviation. The measurements below include
all implemented casts.

A complementary diagnostic asks whether the grids fitted to a native
sequence reproduce its temporal reconstruction error when channel
inputs are held constant. It uses all $38$ Qwen2.5-1.5B captures and
the same three $g=16$ grids. For each channel, let $\bar K$ be its
FP32 full-window mean. We retain each position's original fitted grid
$G_t$, including its step and offset, and form
\[
e_t=Q_{G_t}(K_t)-K_t,\qquad
p_t=Q_{G_t}(\bar K)-\bar K,\qquad r_t=e_t-p_t.
\]
The full-window mean is a descriptive constant that uses future
positions; it is not an inference-time centring rule. An FP16 sensitivity
variant casts the constant once before applying the grids. Neither variant refits the
grids. Both retain the $S/N/U$ partition and the subset of selected
coordinates that never reaches a native block endpoint in that window.

We report temporally centred error variance, the relative residual
variance reduction $1-\operatorname{Var}(r)/\operatorname{Var}(e)$,
and the signed covariance in
$\operatorname{Var}(e)=\operatorname{Var}(p)+\operatorname{Var}(r)+
2\operatorname{Cov}(p,r)$. A negative reduction means that subtracting
the constant-input error increases residual variance.
Original and constant-input code agreement, clipping, and squared-error
allocations at code mismatches describe the error not reproduced by
the constant input. This diagnostic tests the sufficiency of fixed
channel inputs under the native grids; it does not intervene on the
model's continuation loss.

For the FP32 constant, pooled selected-coordinate residual reductions
are $4.52\%$ on PG19 and $7.25\%$ on WikiText under the zero-preserving
grid. They are negative for min-offset ($-15.99\%$, $-18.98\%$) and
symmetric quantization ($-38.55\%$, $-22.48\%$). The selected coordinates
that never attain a native endpoint have negative reductions under all
three grids on both corpora. Casting the constant to FP16 preserves
these signs. Thus token-dependent grids acting on a constant channel
vector provide only a limited account of the native temporal error.
Actual and constant-input codes nevertheless agree in more than
$94.7\%$ of selected events in every comparison. Code agreement alone
does not establish agreement in reconstruction-error variance.

For the $33$ selected coordinates that never attain a native endpoint,
the FP32-constant probe disagrees with the native code on $2.83\%$,
$2.91\%$, and $2.48\%$ of WikiText events under zero-preserving,
min-offset, and symmetric quantization. Those events carry $74.40\%$,
$60.00\%$, and $45.17\%$ of actual temporal-error squared energy,
respectively; PG19 gives $68.07\%$, $61.19\%$, and $48.64\%$.
Each disagreement is exactly one code, without clipping or exceeding
the fitted support in this subset. These compare the native value and
the constant under the same position's grid, not adjacent-token code
switches. A small fraction of changed rounding decisions can therefore
carry a substantial error share even on coordinates that do not set
the block range, though the symmetric-grid share is below one half.

\begingroup\footnotesize
\setlength{\tabcolsep}{4pt}
\begin{longtable}{llrrrrr}
\caption{Constant-input probe on all $44$ selected layer-$0$ Qwen2.5-1.5B coordinates: four-bit grids, $g=16$, FP16 reconstruction. Each constant is the coordinate's full-window mean at the indicated precision; native position-dependent grids stay fixed. For actual error $e$, probe error $p$ and $r=e-p$, reduction is $1-\operatorname{Var}(r)/\operatorname{Var}(e)$; negative means the probe increases temporal error. $E$/$M$: equal/mismatched native/probe codes under the same position's grid. Demean each coordinate's full-window errors before assigning SSE to $E$/$M$; pool numerators/denominators within each corpus. The future-inclusive mean is diagnostic only.}
\label{tab:constant_input_diagnostic}\\
\toprule
& & & \multicolumn{2}{c}{Actual-error SSE (\%)} & \multicolumn{2}{c}{Residual SSE (\%)} \\
\cmidrule(lr){4-5}\cmidrule(lr){6-7}
Key grid & Constant & Reduction (\%) & $E$ & $M$ & $E$ & $M$ \\
\midrule
\endfirsthead
\multicolumn{7}{l}{\tablename\ \thetable\ (continued)}\\
\toprule
& & & \multicolumn{2}{c}{Actual-error SSE (\%)} & \multicolumn{2}{c}{Residual SSE (\%)} \\
\cmidrule(lr){4-5}\cmidrule(lr){6-7}
Key grid & Constant & Reduction (\%) & $E$ & $M$ & $E$ & $M$ \\
\midrule
\endhead
\midrule
\multicolumn{7}{r}{Continued on next page}\\
\endfoot
\bottomrule
\endlastfoot
\multicolumn{7}{l}{\textit{PG19}}\\*
Zero-preserving & FP32 & $+4.52$ & $50.14$ & $49.86$ & $16.48$ & $83.52$ \\
Zero-preserving & FP16 & $+5.48$ & $50.39$ & $49.61$ & $16.41$ & $83.59$ \\
Min-offset & FP32 & $-15.99$ & $38.95$ & $61.05$ & $11.59$ & $88.41$ \\
Min-offset & FP16 & $-17.00$ & $39.06$ & $60.94$ & $11.39$ & $88.61$ \\
Symmetric & FP32 & $-38.55$ & $51.86$ & $48.14$ & $12.56$ & $87.44$ \\
Symmetric & FP16 & $-38.42$ & $51.92$ & $48.08$ & $12.63$ & $87.37$ \\
\multicolumn{7}{l}{\textit{WikiText}}\\*
Zero-preserving & FP32 & $+7.25$ & $43.57$ & $56.43$ & $19.60$ & $80.40$ \\
Zero-preserving & FP16 & $+7.84$ & $43.79$ & $56.21$ & $19.50$ & $80.50$ \\
Min-offset & FP32 & $-18.98$ & $40.15$ & $59.85$ & $11.98$ & $88.02$ \\
Min-offset & FP16 & $-19.25$ & $40.14$ & $59.86$ & $11.91$ & $88.09$ \\
Symmetric & FP32 & $-22.48$ & $55.23$ & $44.77$ & $13.41$ & $86.59$ \\
Symmetric & FP16 & $-20.50$ & $55.39$ & $44.61$ & $14.19$ & $85.81$ \\
\end{longtable}
\endgroup

\begin{table}[t]
\centering\small
\setlength{\tabcolsep}{6pt}
\caption{Rounding on Qwen2.5-1.5B's $33$ always-interior selected coordinates: thirty WikiText windows, $g=16$, FP16 reconstruction. Compare native-key and FP32 full-window-mean codes under each position's native grid. Mismatch frequency pools token-coordinate events; error share is their fraction of temporally centred actual-error SSE. Variance ratio compares reconstructed/native temporal variance. Pool fractions and variances across coordinates and texts.}
\label{tab:rounding_summary}
\begin{tabular}{lrrr}
\toprule
Key grid & Code mismatch (\%) & Error share (\%) & Variance ratio \\
\midrule
Zero-preserving & $2.83$ & $74.40$ & $13.73$ \\
Min-offset & $2.91$ & $60.00$ & $15.36$ \\
Symmetric & $2.48$ & $45.17$ & $18.33$ \\
\bottomrule
\end{tabular}
\end{table}

\section{Native attention geometry}
\label{app:geometry}

\subsection{Capture and error decomposition}
The native attention diagnostic uses the same $38$ evaluation texts
per smaller model, with batch size one. It captures actual layer-$0$
queries after normalization and positional transformation at the first
scaled dot-product attention call, together with the keys supplied to
attention. A clean $128$-token prefix is followed by one causal chunk,
yielding $1919$ queries at positions $128$--$2046$ and $2047$ keys.
Grouped-query heads are mapped to their KV heads. Supplied attention
keys and values and the visible causal set are checked against the cache.
This capture has its own numerical execution, separate from the
tokenwise continuation-loss evaluation.

The four-bit diagnostic uses those same native keys and queries, with
means fitted from the first $128$ captured keys and zero-preserving
key grids with $g=16$. For each query, we
project key error onto the query and subtract its uniform mean across
visible key positions. We measure visible-pair-weighted and
equal-query-weighted logit RMS error, together with native-to-reconstructed
attention KL and total variation on the same causal set. Products and
softmax use FP32 with TF32 disabled; summary statistics use FP64.
These explicit formulas are not assumed to reproduce a fused attention
kernel bitwise; small negative computed KL values from rounding are
retained.

Table~\ref{tab:attention_components} reports selected and neighbour
key MSE and projected logit MSE. Each text receives equal weight.
For logit MSE, visible keys are averaged within each query before
averaging queries and query heads. Coordinate-group logit errors can
reinforce or cancel, so their squared errors require signed cross terms.
The temporal-mean and residual components of key error use all captured
positions for description, without changing the prefix calibration.

On Qwen2.5 WikiText, selected-coordinate error alone produces
row-centred logit MSE $558.3$, compared with $0.836$ from neighbours.
Selected repair reduces attention KL from $10.96$ to $0.133$;
neighbour repair alone leaves it at $10.64$ despite reducing neighbour
key MSE by more than $99\%$. This local ordering supports the large
selected-coordinate loss recovery. Lower divergence is not sufficient
for lower NLL, however: neighbour-only repair lowers Qwen2.5 attention
KL while increasing its WikiText loss. Qwen3 selected repair has the
same mismatch under the zero-preserving grid. Every reconstruction
here uses the same native tensors, captured separately from the
one-token loss evaluation.

\begin{table}[t]
\centering\small
\setlength{\tabcolsep}{4pt}
\caption{Layer-$0$ key MSE and equal-query row-centred component logit MSE: $S$, selected coordinates; $N$, unselected block neighbours; $B$, baseline; $C$, joint selective centring. Per-window MSEs average over eight PG19 books or 30 WikiText windows. Key MSE averages partition scalars at 2,047 positions. Each separately projected component averages row-centred squared logit error over visible keys, then equally over queries/heads. Full logit error also requires cross terms.}
\label{tab:attention_components}
\begin{tabular}{llcrrrr}
\toprule
& & & \multicolumn{2}{c}{Key MSE} & \multicolumn{2}{c}{Logit MSE} \\
\cmidrule(lr){4-5}\cmidrule(lr){6-7}
Model & Corpus & Part & $B$ & $C$ & $B$ & $C$ \\
\midrule
Qwen2.5-1.5B & PG19 & $S$ & $113.1271$ & $0.0174$ & $540.9896$ & $0.5783$ \\
 &  & $N$ & $3.3885$ & $0.0143$ & $0.7076$ & $0.0110$ \\
 & WikiText & $S$ & $113.0224$ & $0.0176$ & $558.3290$ & $0.6625$ \\
 &  & $N$ & $3.3317$ & $0.0148$ & $0.8362$ & $0.0125$ \\
\midrule
StableLM-2-1.6B & PG19 & $S$ & $0.2794$ & $0.0072$ & $0.1133$ & $0.0180$ \\
 &  & $N$ & $0.0773$ & $0.0370$ & $0.2747$ & $0.1290$ \\
 & WikiText & $S$ & $0.2804$ & $0.0071$ & $0.1135$ & $0.0167$ \\
 &  & $N$ & $0.0773$ & $0.0372$ & $0.2833$ & $0.1326$ \\
\midrule
Qwen3-1.7B & PG19 & $S$ & $2.4370$ & $0.1522$ & $0.1855$ & $0.0104$ \\
 &  & $N$ & $1.1302$ & $0.5676$ & $0.1775$ & $0.0691$ \\
 & WikiText & $S$ & $2.3514$ & $0.1525$ & $0.2100$ & $0.0105$ \\
 &  & $N$ & $1.1528$ & $0.5745$ & $0.1872$ & $0.0799$ \\
\bottomrule
\end{tabular}
\end{table}

\begin{table}[t]
\centering\small
\setlength{\tabcolsep}{4pt}
\caption{Layer-$0$ attention divergence on fixed native queries/keys: mean $D_{\mathrm{KL}}(p\Vert\widehat p)$ (nats), averaged over query heads/rows within texts, then over eight PG19 books or thirty WikiText windows. $S$ only, $N$ only and both substitute selectively centred outputs on selected coordinates, unselected block neighbours or both. Captures use batch size one.}
\label{tab:attention_diagnostic}
\begin{tabular}{llrrrr}
\toprule
Model & Text & Baseline & $S$ only & $N$ only & Both \\
\midrule
Qwen2.5-1.5B & PG19 & $11.31$ & $0.1133$ & $11.24$ & $0.02372$ \\
Qwen2.5-1.5B & WikiText & $10.96$ & $0.1327$ & $10.64$ & $0.0371$ \\
StableLM-2-1.6B & PG19 & $0.134$ & $0.1081$ & $0.08344$ & $0.06072$ \\
StableLM-2-1.6B & WikiText & $0.1351$ & $0.1075$ & $0.08505$ & $0.05989$ \\
Qwen3-1.7B & PG19 & $0.1978$ & $0.1414$ & $0.1539$ & $0.0969$ \\
Qwen3-1.7B & WikiText & $0.1881$ & $0.1365$ & $0.1507$ & $0.1$ \\
\bottomrule
\end{tabular}
\end{table}

\begin{table}[t]
\centering\small
\setlength{\tabcolsep}{3pt}
\caption{Signed layer-$0$ equal-query logit-MSE cross terms ($10^{-3}$): twice the inner product of two row-centred projected error components. $S$: selected; $N$: unselected block neighbours; $U$: untouched-block coordinates; $B$: baseline; $C$: joint selective centring. Adding these three terms to component MSEs recovers full logit MSE up to FP32 projection rounding. Diagnostics use native queries/keys, zero-preserving grids, $g=16$, and equal weighting of eight PG19 books or 30 WikiText windows.}
\label{tab:attention_cross_terms}
\begin{tabular}{llrrrrrr}
\toprule
& & \multicolumn{3}{c}{Baseline $B$} & \multicolumn{3}{c}{Centred $C$} \\
\cmidrule(lr){3-5}\cmidrule(lr){6-8}
Model & Corpus & $SN$ & $SU$ & $NU$ & $SN$ & $SU$ & $NU$ \\
\midrule
Qwen2.5-1.5B & PG19 & $-720.8$ & $-174.1$ & $2.39$ & $-2.501$ & $3.937$ & $0.3293$ \\
 & WikiText & $-2059$ & $-302.5$ & $0.1148$ & $1.595$ & $5.644$ & $-0.6058$ \\
\midrule
StableLM-2-1.6B & PG19 & $-0.47$ & $0.03851$ & $0.03999$ & $0.2945$ & $-0.07773$ & $0.02225$ \\
 & WikiText & $-0.09382$ & $0.001921$ & $0.08042$ & $0.5562$ & $-0.01955$ & $0.02775$ \\
\midrule
Qwen3-1.7B & PG19 & $34.01$ & $-0.8489$ & $1.763$ & $-8.302$ & $0.2654$ & $0.01904$ \\
 & WikiText & $45.14$ & $-1.239$ & $1.826$ & $-12.77$ & $0.4424$ & $-0.1437$ \\
\bottomrule
\end{tabular}
\end{table}

On Qwen2.5, the ratio of centred to baseline neighbour MSE is $0.00423$
on PG19 and $0.00444$ on WikiText. These are ratios of text-averaged
estimators. Selected-coordinate projected errors remain much larger than
neighbour errors. StableLM and Qwen3 have different projected-error
balances. These measurements locate local reconstruction changes on
native inputs; their effect on prediction is assessed by the factorial.

\subsection{KL identity and local expansion}
\label{app:proof}
Fix one attention head and query $q$, and let $\mathcal J$ be the common finite
set of unmasked key positions. Hold the query, attention scale, and additive
biases $b_j$ fixed, and assume finite logits on $\mathcal J$. Write
\[
z_j=\frac{q^\top K_j}{\sqrt d}+b_j,
\qquad
\delta_j=\frac{q^\top(\widehat K_j-K_j)}{\sqrt d},
\qquad
p_j=\operatorname{softmax}(z)_j.
\]
The biases may differ across positions. Normalizing the perturbed logits gives
\[
\widehat p_j
=\frac{e^{z_j+\delta_j}}{\sum_{i\in\mathcal J}e^{z_i+\delta_i}}
=\frac{p_j e^{\delta_j}}{\mathbb E_p[e^\delta]}.
\]
Thus, with natural logarithms,
\begin{align}
D_{\mathrm{KL}}(p\Vert\widehat p)
&=\sum_{j\in\mathcal J}p_j\log\frac{p_j}{\widehat p_j}\notag\\
&=\log\mathbb E_p[e^\delta]-\mathbb E_p[\delta].
\label{eq:attention_kl}
\end{align}
This expression is unchanged by adding
the same constant to every $\delta_j$. In particular, if
$\widehat K_j-K_j=c$ for every participating position, the logit error is the
common shift $q^\top c/\sqrt d$, and $\widehat p=p$.

For a local expansion, let $\delta=\varepsilon u$ with fixed finite $u$, and
define $\psi(\varepsilon)=\log\mathbb E_p[e^{\varepsilon u}]$.
Since $\psi'(0)=\mathbb E_p[u]$ and
$\psi''(0)=\operatorname{Var}_p(u)$, Taylor expansion yields
\[
D_{\mathrm{KL}}\!\left(p\,\Vert\,
\operatorname{softmax}(z+\varepsilon u)\right)
=\frac{\varepsilon^2}{2}\operatorname{Var}_p(u)
+O(|\varepsilon|^3)
\qquad (\varepsilon\to0).
\]
The approximation concerns query-projected logit error; small unweighted key
MSE alone does not establish its validity. Neither the identity nor the local
expansion identifies the effect of a coordinate group on model loss, which also
depends on values, other heads, and subsequent computation.

\subsection{Interaction in projected squared error}
\label{app:projected_interaction}

For a native query $q$ and its visible keys $\mathcal J$, let $a_S^B$
denote the selected coordinates' projected key error, divided by
$\sqrt d$ and centred over $\mathcal J$. Define $a_S^C$, $a_N^B$,
$a_N^C$, and $a_U^B$ in the same way. Projection and row centring
are linear. The baseline projected error is therefore
$a=a_S^B+a_N^B+a_U^B$, and the two substitutions add
\[
 \delta_S=a_S^C-a_S^B,\qquad
 \delta_N=a_N^C-a_N^B.
\]
With $\langle x,y\rangle_{\mathcal J}
=|\mathcal J|^{-1}\sum_{t\in\mathcal J}x_ty_t$, the four squared
errors are $M_{BB}=\langle a,a\rangle_{\mathcal J}$,
$M_{CB}=\langle a+\delta_S,a+\delta_S\rangle_{\mathcal J}$,
$M_{BC}=\langle a+\delta_N,a+\delta_N\rangle_{\mathcal J}$, and
$M_{CC}=\langle a+\delta_S+\delta_N,a+\delta_S+\delta_N\rangle_{\mathcal J}$.
Expanding these products gives
\begin{equation}
 M_{CB}+M_{BC}-M_{BB}-M_{CC}
 =-2\langle\delta_S,\delta_N\rangle_{\mathcal J}.
 \label{eq:projected_interaction}
\end{equation}
The identity holds for each query and under either equal-query or
visible-pair averaging. It measures the interaction between the two
projected error changes, including their reinforcement or cancellation.
It applies to squared projected error; taking square roots, applying
softmax, or measuring model loss introduces further nonlinearities.
Full centring is a separate reconstruction and is outside this factorial.

\subsection{Min-offset precision comparison}
\label{app:minoffset_attention}

The min-offset comparison uses the same native captures, selected
coordinates, and fixed prefix means as the four-bit zero-preserving
diagnostic. It applies $BB$, $CB$, $BC$, $CC$, $FB$, $FC$, and full
centring at $2$, $3$, and $4$ bits, with channel groups of $16$.
Quantization retains the FP32 range arithmetic and FP16 residual and
reconstruction casts used in the loss experiments. Diagnostic products,
row centring, softmax, and sums instead use FP64. Each captured prefix
supplies one FP32 mean vector, reused across all reconstructions.
These means are fitted in the native attention capture; bitwise equality
to the prefix means from the corpus-batched loss execution is not assumed.

For each reconstruction, we retain key MSE, row-centred projected MSE
and RMS error, native-to-reconstructed attention KL, and total variation.
Projected errors use both equal-query and visible-pair weighting.
The former averages each visible row's MSE over queries and heads;
the latter divides their total squared error by their total number
of visible pairs. Both produce one statistic per text before texts
are averaged. The temporal error decomposition and selected,
neighbour, and untouched-coordinate projections use the same
partitions as the output substitutions.

The mixed selected--neighbour term in
Eq.~\eqref{eq:projected_interaction} is measured separately from the
four complete projected errors, under both weightings. This tests the
squared-error interaction identity for each head and text. Full
centring remains outside that factorial.

Absolute metrics and the eight signed contrasts use $20{,}000$ paired
text-bootstrap resamples and pointwise percentile
$95\%$ intervals. The same draws are used across metrics, arms, and
precisions within each model and corpus. Precision changes subtract
each four-bit gain from the corresponding two- or three-bit gain
within each text. Query rows and heads are not resampled as
independent observations. The intervals condition on the fixed
captures and masks.

Each text contributes $1919$ captured queries per head at input positions
$128$--$2046$, predicting labels $129$--$2047$.
The common native-prefix prediction of label $128$
is outside this diagnostic; the loss comparisons retain their
$1920$-label denominator. The batch-one chunk capture is not assumed
bitwise equal to the corpus-batched, tokenwise loss execution.
These measurements assess
attention weights, excluding value mixing and later model computation.

Tables~\ref{tab:attention-loss-wikitext} and~\ref{tab:attention-loss-pg19}
compare selected-output and conditional neighbour gains at each precision.
Both projected-MSE weightings show the Qwen2.5 conditional improvements
and the Qwen3 and StableLM disagreements with NLL described in
Section~\ref{sec:attention_error}.

\begin{table*}[t]
\centering\footnotesize
\setlength{\tabcolsep}{2pt}
\begin{tabular}{llrrrr}
\toprule
Bits & Gain & $M_q$ & $M_p$ & $\mathrm{KL}$ & $\mathrm{NLL}$ \\
\midrule
\multicolumn{6}{l}{\textit{Qwen2.5-1.5B}}\\
2 & $BB-CB$ & \shortstack[r]{$+769$\\{\scriptsize $[+717,+826]$}} & \shortstack[r]{$+818$\\{\scriptsize $[+763,+877]$}} & \shortstack[r]{$+24.2$\\{\scriptsize $[+23.9,+24.5]$}} & \shortstack[r]{$+4.45$\\{\scriptsize $[+4.14,+4.76]$}} \\
2 & $CB-CC$ & \shortstack[r]{$+430$\\{\scriptsize $[+383,+479]$}} & \shortstack[r]{$+456$\\{\scriptsize $[+404,+514]$}} & \shortstack[r]{$+18.6$\\{\scriptsize $[+18.3,+18.9]$}} & \shortstack[r]{$+2.37$\\{\scriptsize $[+2.04,+2.72]$}} \\
3 & $BB-CB$ & \shortstack[r]{$+402$\\{\scriptsize $[+367,+440]$}} & \shortstack[r]{$+403$\\{\scriptsize $[+369,+440]$}} & \shortstack[r]{$+20.4$\\{\scriptsize $[+19.9,+20.7]$}} & \shortstack[r]{$+6.63$\\{\scriptsize $[+6.42,+6.85]$}} \\
3 & $CB-CC$ & \shortstack[r]{$+76.7$\\{\scriptsize $[+68.3,+85.7]$}} & \shortstack[r]{$+81.5$\\{\scriptsize $[+72.0,+92.0]$}} & \shortstack[r]{$+5.77$\\{\scriptsize $[+5.67,+5.87]$}} & \shortstack[r]{$+0.201$\\{\scriptsize $[+0.102,+0.345]$}} \\
4 & $BB-CB$ & \shortstack[r]{$+413$\\{\scriptsize $[+364,+465]$}} & \shortstack[r]{$+418$\\{\scriptsize $[+370,+469]$}} & \shortstack[r]{$+9.78$\\{\scriptsize $[+9.29,+10.3]$}} & \shortstack[r]{$+4.72$\\{\scriptsize $[+4.58,+4.85]$}} \\
4 & $CB-CC$ & \shortstack[r]{$+16.1$\\{\scriptsize $[+14.3,+17.9]$}} & \shortstack[r]{$+17.1$\\{\scriptsize $[+15.1,+19.2]$}} & \shortstack[r]{$+2.00$\\{\scriptsize $[+1.97,+2.04]$}} & \shortstack[r]{$+0.0194$\\{\scriptsize $[+0.0166,+0.0225]$}} \\
\multicolumn{6}{l}{\textit{Qwen3-1.7B}}\\
2 & $BB-CB$ & \shortstack[r]{$+1.37$\\{\scriptsize $[+1.31,+1.42]$}} & \shortstack[r]{$+1.37$\\{\scriptsize $[+1.32,+1.42]$}} & \shortstack[r]{$+0.681$\\{\scriptsize $[+0.649,+0.715]$}} & \shortstack[r]{$+1.28$\\{\scriptsize $[+1.13,+1.44]$}} \\
2 & $CB-CC$ & \shortstack[r]{$-0.326$\\{\scriptsize $[-0.340,-0.314]$}} & \shortstack[r]{$-0.285$\\{\scriptsize $[-0.297,-0.273]$}} & \shortstack[r]{$+0.426$\\{\scriptsize $[+0.379,+0.476]$}} & \shortstack[r]{$-0.0957$\\{\scriptsize $[-0.130,-0.0600]$}} \\
3 & $BB-CB$ & \shortstack[r]{$+1.22$\\{\scriptsize $[+1.19,+1.25]$}} & \shortstack[r]{$+1.21$\\{\scriptsize $[+1.17,+1.24]$}} & \shortstack[r]{$+0.127$\\{\scriptsize $[+0.121,+0.132]$}} & \shortstack[r]{$-0.0861$\\{\scriptsize $[-0.126,-0.0435]$}} \\
3 & $CB-CC$ & \shortstack[r]{$+1.88$\\{\scriptsize $[+1.85,+1.91]$}} & \shortstack[r]{$+1.94$\\{\scriptsize $[+1.90,+1.97]$}} & \shortstack[r]{$+0.449$\\{\scriptsize $[+0.438,+0.461]$}} & \shortstack[r]{$+0.0476$\\{\scriptsize $[+0.0292,+0.0654]$}} \\
4 & $BB-CB$ & \shortstack[r]{$+0.201$\\{\scriptsize $[+0.187,+0.214]$}} & \shortstack[r]{$+0.200$\\{\scriptsize $[+0.186,+0.213]$}} & \shortstack[r]{$+0.0748$\\{\scriptsize $[+0.0702,+0.0793]$}} & \shortstack[r]{$+0.0250$\\{\scriptsize $[+0.00923,+0.0411]$}} \\
4 & $CB-CC$ & \shortstack[r]{$+0.324$\\{\scriptsize $[+0.313,+0.334]$}} & \shortstack[r]{$+0.322$\\{\scriptsize $[+0.313,+0.331]$}} & \shortstack[r]{$+0.205$\\{\scriptsize $[+0.197,+0.212]$}} & \shortstack[r]{$+0.0675$\\{\scriptsize $[+0.0317,+0.123]$}} \\
\multicolumn{6}{l}{\textit{StableLM-2-1.6B}}\\
2 & $BB-CB$ & \shortstack[r]{$-0.0509$\\{\scriptsize $[-0.0630,-0.0382]$}} & \shortstack[r]{$-0.0331$\\{\scriptsize $[-0.0444,-0.0214]$}} & \shortstack[r]{$-0.0705$\\{\scriptsize $[-0.0765,-0.0642]$}} & \shortstack[r]{$+0.0353$\\{\scriptsize $[+0.0266,+0.0451]$}} \\
2 & $CB-CC$ & \shortstack[r]{$+2.39$\\{\scriptsize $[+2.37,+2.40]$}} & \shortstack[r]{$+2.73$\\{\scriptsize $[+2.72,+2.75]$}} & \shortstack[r]{$+0.572$\\{\scriptsize $[+0.567,+0.577]$}} & \shortstack[r]{$+0.0370$\\{\scriptsize $[+0.0314,+0.0428]$}} \\
3 & $BB-CB$ & \shortstack[r]{$+1.08$\\{\scriptsize $[+1.04,+1.13]$}} & \shortstack[r]{$+1.08$\\{\scriptsize $[+1.04,+1.13]$}} & \shortstack[r]{$+0.227$\\{\scriptsize $[+0.220,+0.233]$}} & \shortstack[r]{$+0.0317$\\{\scriptsize $[+0.0273,+0.0358]$}} \\
3 & $CB-CC$ & \shortstack[r]{$+0.823$\\{\scriptsize $[+0.820,+0.826]$}} & \shortstack[r]{$+0.789$\\{\scriptsize $[+0.787,+0.792]$}} & \shortstack[r]{$+0.232$\\{\scriptsize $[+0.230,+0.233]$}} & \shortstack[r]{$+0.0206$\\{\scriptsize $[+0.0174,+0.0239]$}} \\
4 & $BB-CB$ & \shortstack[r]{$+0.192$\\{\scriptsize $[+0.185,+0.200]$}} & \shortstack[r]{$+0.192$\\{\scriptsize $[+0.186,+0.200]$}} & \shortstack[r]{$+0.0476$\\{\scriptsize $[+0.0464,+0.0487]$}} & \shortstack[r]{$+0.0213$\\{\scriptsize $[+0.0183,+0.0247]$}} \\
4 & $CB-CC$ & \shortstack[r]{$+0.164$\\{\scriptsize $[+0.163,+0.164]$}} & \shortstack[r]{$+0.157$\\{\scriptsize $[+0.156,+0.157]$}} & \shortstack[r]{$+0.0573$\\{\scriptsize $[+0.0569,+0.0577]$}} & \shortstack[r]{$+0.00496$\\{\scriptsize $[+0.00362,+0.00631]$}} \\
\bottomrule
\end{tabular}
\caption{WikiText gains from selected outputs ($BB-CB$) and neighbours conditional on centred selected outputs ($CB-CC$). Positive lowers the metric; brackets are paired pointwise $95\%$ text intervals. Projected MSE uses equal-query ($M_q$) or visible-pair ($M_p$) weighting; KL references native attention; NLL is nats/token. Local diagnostics score $1{,}919$ queries/head; NLL uses $1{,}920$ labels. Native Q/K captures are batch-one/chunked; NLL is corpus-batched/tokenwise. Local and downstream columns are separate outcomes of corresponding interventions.}
\label{tab:attention-loss-wikitext}
\end{table*}

\begin{table*}[t]
\centering\footnotesize
\setlength{\tabcolsep}{2pt}
\begin{tabular}{llrrrr}
\toprule
Bits & Gain & $M_q\;(\times10^{3})$ & $M_p\;(\times10^{3})$ & $\mathrm{KL}$ & $\mathrm{NLL}$ \\
\midrule
\multicolumn{6}{l}{\textit{Qwen2.5-1.5B}}\\
2 & $BB-CB$ & \shortstack[r]{$+0.847$\\{\scriptsize $[+0.613,+1.14]$}} & \shortstack[r]{$+0.872$\\{\scriptsize $[+0.645,+1.15]$}} & \shortstack[r]{$+24.5$\\{\scriptsize $[+23.2,+25.9]$}} & \shortstack[r]{$+4.01$\\{\scriptsize $[+3.53,+4.47]$}} \\
2 & $CB-CC$ & \shortstack[r]{$+0.277$\\{\scriptsize $[+0.238,+0.317]$}} & \shortstack[r]{$+0.287$\\{\scriptsize $[+0.250,+0.324]$}} & \shortstack[r]{$+17.1$\\{\scriptsize $[+16.5,+17.6]$}} & \shortstack[r]{$+3.06$\\{\scriptsize $[+2.80,+3.30]$}} \\
3 & $BB-CB$ & \shortstack[r]{$+0.289$\\{\scriptsize $[+0.261,+0.322]$}} & \shortstack[r]{$+0.289$\\{\scriptsize $[+0.266,+0.316]$}} & \shortstack[r]{$+20.3$\\{\scriptsize $[+19.7,+20.9]$}} & \shortstack[r]{$+6.36$\\{\scriptsize $[+5.68,+6.85]$}} \\
3 & $CB-CC$ & \shortstack[r]{$+0.0494$\\{\scriptsize $[+0.0424,+0.0567]$}} & \shortstack[r]{$+0.0513$\\{\scriptsize $[+0.0446,+0.0580]$}} & \shortstack[r]{$+5.28$\\{\scriptsize $[+5.11,+5.43]$}} & \shortstack[r]{$+0.265$\\{\scriptsize $[+0.0981,+0.563]$}} \\
4 & $BB-CB$ & \shortstack[r]{$+0.272$\\{\scriptsize $[+0.228,+0.326]$}} & \shortstack[r]{$+0.274$\\{\scriptsize $[+0.238,+0.318]$}} & \shortstack[r]{$+7.42$\\{\scriptsize $[+6.20,+8.56]$}} & \shortstack[r]{$+4.62$\\{\scriptsize $[+4.25,+4.98]$}} \\
4 & $CB-CC$ & \shortstack[r]{$+0.0106$\\{\scriptsize $[+0.00924,+0.0120]$}} & \shortstack[r]{$+0.0110$\\{\scriptsize $[+0.00964,+0.0123]$}} & \shortstack[r]{$+1.73$\\{\scriptsize $[+1.66,+1.80]$}} & \shortstack[r]{$+0.0215$\\{\scriptsize $[+0.0170,+0.0257]$}} \\
\multicolumn{6}{l}{\textit{Qwen3-1.7B}}\\
2 & $BB-CB$ & \shortstack[r]{$+0.00155$\\{\scriptsize $[+0.00145,+0.00163]$}} & \shortstack[r]{$+0.00156$\\{\scriptsize $[+0.00148,+0.00164]$}} & \shortstack[r]{$+0.632$\\{\scriptsize $[+0.587,+0.683]$}} & \shortstack[r]{$+0.827$\\{\scriptsize $[+0.617,+1.06]$}} \\
2 & $CB-CC$ & \shortstack[r]{$-0.000278$\\{\scriptsize $[-0.000325,-0.000238]$}} & \shortstack[r]{$-0.000247$\\{\scriptsize $[-0.000297,-0.000204]$}} & \shortstack[r]{$+0.458$\\{\scriptsize $[+0.382,+0.530]$}} & \shortstack[r]{$+0.0499$\\{\scriptsize $[-0.0112,+0.109]$}} \\
3 & $BB-CB$ & \shortstack[r]{$+0.00101$\\{\scriptsize $[+0.000932,+0.00109]$}} & \shortstack[r]{$+0.00101$\\{\scriptsize $[+0.000932,+0.00109]$}} & \shortstack[r]{$+0.162$\\{\scriptsize $[+0.148,+0.175]$}} & \shortstack[r]{$-0.152$\\{\scriptsize $[-0.206,-0.101]$}} \\
3 & $CB-CC$ & \shortstack[r]{$+0.00157$\\{\scriptsize $[+0.00149,+0.00165]$}} & \shortstack[r]{$+0.00165$\\{\scriptsize $[+0.00158,+0.00174]$}} & \shortstack[r]{$+0.511$\\{\scriptsize $[+0.489,+0.537]$}} & \shortstack[r]{$+0.0760$\\{\scriptsize $[+0.0621,+0.0903]$}} \\
4 & $BB-CB$ & \shortstack[r]{$+0.000177$\\{\scriptsize $[+0.000166,+0.000189]$}} & \shortstack[r]{$+0.000189$\\{\scriptsize $[+0.000177,+0.000202]$}} & \shortstack[r]{$+0.0830$\\{\scriptsize $[+0.0774,+0.0876]$}} & \shortstack[r]{$+0.00306$\\{\scriptsize $[-0.00120,+0.00732]$}} \\
4 & $CB-CC$ & \shortstack[r]{$+0.000326$\\{\scriptsize $[+0.000317,+0.000336]$}} & \shortstack[r]{$+0.000321$\\{\scriptsize $[+0.000309,+0.000334]$}} & \shortstack[r]{$+0.208$\\{\scriptsize $[+0.201,+0.214]$}} & \shortstack[r]{$+0.00444$\\{\scriptsize $[-0.00168,+0.0104]$}} \\
\multicolumn{6}{l}{\textit{StableLM-2-1.6B}}\\
2 & $BB-CB$ & \shortstack[r]{$-0.0000267$\\{\scriptsize $[-0.0000402,-0.0000147]$}} & \shortstack[r]{$-0.0000180$\\{\scriptsize $[-0.0000342,-0.00000290]$}} & \shortstack[r]{$-0.0833$\\{\scriptsize $[-0.106,-0.0618]$}} & \shortstack[r]{$+0.0626$\\{\scriptsize $[+0.0354,+0.0899]$}} \\
2 & $CB-CC$ & \shortstack[r]{$+0.00240$\\{\scriptsize $[+0.00238,+0.00242]$}} & \shortstack[r]{$+0.00273$\\{\scriptsize $[+0.00271,+0.00275]$}} & \shortstack[r]{$+0.581$\\{\scriptsize $[+0.570,+0.592]$}} & \shortstack[r]{$+0.130$\\{\scriptsize $[+0.112,+0.148]$}} \\
3 & $BB-CB$ & \shortstack[r]{$+0.000987$\\{\scriptsize $[+0.000939,+0.00104]$}} & \shortstack[r]{$+0.00100$\\{\scriptsize $[+0.000949,+0.00107]$}} & \shortstack[r]{$+0.199$\\{\scriptsize $[+0.193,+0.206]$}} & \shortstack[r]{$+0.0400$\\{\scriptsize $[+0.0355,+0.0439]$}} \\
3 & $CB-CC$ & \shortstack[r]{$+0.000812$\\{\scriptsize $[+0.000808,+0.000816]$}} & \shortstack[r]{$+0.000781$\\{\scriptsize $[+0.000776,+0.000786]$}} & \shortstack[r]{$+0.230$\\{\scriptsize $[+0.227,+0.234]$}} & \shortstack[r]{$+0.0287$\\{\scriptsize $[+0.0221,+0.0350]$}} \\
4 & $BB-CB$ & \shortstack[r]{$+0.000173$\\{\scriptsize $[+0.000162,+0.000184]$}} & \shortstack[r]{$+0.000174$\\{\scriptsize $[+0.000163,+0.000187]$}} & \shortstack[r]{$+0.0377$\\{\scriptsize $[+0.0358,+0.0398]$}} & \shortstack[r]{$+0.0193$\\{\scriptsize $[+0.0143,+0.0236]$}} \\
4 & $CB-CC$ & \shortstack[r]{$+0.000160$\\{\scriptsize $[+0.000159,+0.000162]$}} & \shortstack[r]{$+0.000154$\\{\scriptsize $[+0.000153,+0.000155]$}} & \shortstack[r]{$+0.0547$\\{\scriptsize $[+0.0537,+0.0556]$}} & \shortstack[r]{$+0.00498$\\{\scriptsize $[+0.00293,+0.00735]$}} \\
\bottomrule
\end{tabular}
\caption{PG19 gains from selected outputs ($BB-CB$) and neighbours conditional on centred selected outputs ($CB-CC$). Positive lowers the metric; brackets are paired pointwise $95\%$ text intervals. Projected MSE uses equal-query ($M_q$) or visible-pair ($M_p$) weighting; KL references native attention; NLL is nats/token. Column multipliers scale estimates and both interval endpoints. Local diagnostics score $1{,}919$ queries/head; NLL uses $1{,}920$ labels. Native Q/K captures are batch-one/chunked; NLL is corpus-batched/tokenwise. Local and downstream columns are separate outcomes of corresponding interventions.}
\label{tab:attention-loss-pg19}
\end{table*}

\clearpage
\section{Parameter-derived reconstruction and key representations}
\label{app:representations}

\subsection{Parameter-derived bias reconstruction}
\label{app:bias_reconstruction}
In exact arithmetic, an eligible layer's post-rotary key has the linear decomposition
\[
K_t=R_t(W_Kh_t+b_K)=R_tW_Kh_t+s_t,\qquad s_t=R_tb_K.
\]
We read $b_K$ from the checkpoint and construct $s_t$ for absolute
positions $0$--$2047$ using that layer's full or partial rotary rule.
Inverse frequencies are recomputed in FP32 on the key device.
Trigonometric calculations use FP32, then cosine and sine are cast to
FP16 before rotary products, following the model's operation order.
The recomputed frequencies can differ in their last bits from the model's
FP32 frequency buffer initialized on CPU and then transferred.
Each layer's cache begins at position zero and indexes the shift by its
own current sequence length during continuation.

The bias reconstruction is
\[
u_t=\operatorname{FP16}(K_t-s_t),\qquad
\widehat K_t=\operatorname{FP16}\!\left(Q(u_t)+s_t\right),
\]
with the same FP32 subtraction and addition as prefix centring.
The shift requires no text calibration, while the quantizer still fits
its range on each residual group. The model's projection bias is
retained: $s_t$ is restored in every reconstructed key. A generally
position-dependent $R_tb_K$ cannot be omitted by invoking common-shift
softmax invariance.

For each of Qwen2.5-1.5B and StableLM, the comparison contains $21$ arms:
FP16; a subtract/add casting control at layer $0$ and at all layers;
and baseline, full-prefix centring, and bias reconstruction for each of
three grids and two scopes. Keys use $g=16$. All-layer quantized arms
share zero-preserving per-token values; layer-$0$ arms retain every
value and all other keys at FP16. The casting controls skip key
quantization but keep the residual and final casts, with every value
native. They measure arithmetic introduced by subtraction and restoration.

The matched subtract/add controls in the smaller models change mean
loss by less than $0.000054$ nats, with all intervals including zero.

The Qwen2.5-7B replication uses $14$ arms: FP16; the seven layer-$0$
zero-preserving $g=16$ reconstructions; layer-$0$ bias reconstruction
and its casting control; and all-layer baseline, full-prefix centring,
bias reconstruction, and casting control. Its mask is selected from
its own calibration activations, yielding $95$ selected coordinates,
$113$ neighbours, and $304$ untouched coordinates across $512$ total;
$13$ blocks contain selected coordinates. This replication holds the grid fixed;
the three-grid comparison uses the smaller checkpoints.

\subsection{Fixed and positional shift comparison}
\label{app:tracking}
The shift comparison uses Qwen2.5-1.5B and StableLM-2-1.6B, the same
$38$ texts, a native $128$-token prefix, and $1919$ one-token updates. All-layer quantization uses the common
zero-preserving per-head/token value grid. For each key grid, the
five shift choices are $0$, the prefix key mean $\mu$, positional
parameter bias $s_t=R_tb_K$, fixed prefix-average parameter bias $c$,
and $s_t+r$, where
\[
 c=\frac1{128}\sum_{u<128}s_u,\qquad
 r=\frac1{128}\sum_{u<128}(k_u-s_u).
\]
Each layer fits its own fixed means from its native prefix and keeps
them unchanged. In exact arithmetic, $\mu=c+r$. Comparing $s_t$
with $s_t+r$ adds the activation-dependent residual prefix mean;
comparing $\mu$ with $s_t+r$ instead adds positional tracking to
prefix centring.

The positional bias values use the arithmetic specified above.
The fixed means, residual means, and combined shifts use FP32.
In particular, the hybrid shift is not rounded to FP16 before
subtraction. Each arm then casts the residual to FP16, applies its
unchanged grid, adds back the same shift in FP32, and casts the final
reconstruction to FP16. Casting controls for $s_t$, $c$, and $s_t+r$
bypass key quantization and retain native values. The control with
parameter-shifted keys and native values retains zero-preserving key
quantization throughout the model. The mixed-precision control instead uses
uncentred zero-preserving keys in every layer except layer $0$, whose keys
remain native; all values remain quantized. Together with FP16, these
give $21$ arms per model.

Fixed-versus-positional bias is an intervention that holds the parameter
source fixed. Its loss difference is not an additive share of the
bias-versus-prefix difference: quantization and later model computation
can interact with each representation. Every comparison uses paired
texts and the uncertainty procedure above.

On StableLM, the hybrid improves on prefix centring in every text/grid
pair. Adding the residual prefix mean to the positional parameter
shift, however, improves neither model's mean loss: the hybrid has
higher NLL in all twelve grid/corpus comparisons, with six intervals
excluding zero. The all-layer tracking comparisons do not identify
which layers account for the improvement.

The fixed and hybrid subtract/add controls have three resolved mean
changes: $-0.000097$ nats for Qwen2.5 PG19 with $c$, and
$-0.000063$ and $-0.000086$ for StableLM PG19 with $c$ and $s_t+r$,
respectively. All remaining fixed/hybrid control intervals include
zero, as do the positional-bias controls. These small changes do not
establish exact loss invariance of the implemented arithmetic.
\begin{table}[p]
\centering
\caption{Qwen2.5-1.5B shift-reconstruction NLL (nats/token), with pointwise $95\%$ intervals. Four-bit channel groups of $16$ use zero-preserving (ZP), min-offset or symmetric grids. Includes cast, native-value and native-layer-$0$-key controls. Appendices~\ref{app:tracking} and~\ref{app:protocol} define reconstructions, common value quantization, continuation and text bootstrap.}
\label{tab:v3_shifts_arms_qwen25_1p5b}
\scriptsize
\setlength{\tabcolsep}{2pt}
\begin{tabular}{@{}llrr@{}}
\toprule
Grid & Representation & PG19 NLL [95\% CI] & WikiText NLL [95\% CI] \\
\midrule
Native & FP16 & $2.562967\;[2.324655, 2.783667]$ & $2.198611\;[2.112623, 2.276632]$ \\
\addlinespace[2pt]
ZP & Base & $8.702171\;[8.469632, 8.959866]$ & $9.116227\;[8.995128, 9.239533]$ \\
ZP & Prefix mean & $2.588499\;[2.348484, 2.810002]$ & $2.214143\;[2.128135, 2.292406]$ \\
ZP & Positional bias & $2.582221\;[2.339351, 2.806445]$ & $2.213466\;[2.127786, 2.291128]$ \\
ZP & Fixed bias mean & $2.583444\;[2.343692, 2.804989]$ & $2.215613\;[2.129226, 2.294258]$ \\
ZP & Hybrid shift & $2.585830\;[2.344214, 2.809351]$ & $2.214059\;[2.128277, 2.291881]$ \\
\addlinespace[2pt]
Min-offset & Base & $7.347069\;[7.097348, 7.611679]$ & $6.999136\;[6.828417, 7.148736]$ \\
Min-offset & Prefix mean & $2.584951\;[2.344149, 2.807953]$ & $2.212163\;[2.126425, 2.290335]$ \\
Min-offset & Positional bias & $2.577621\;[2.338135, 2.799538]$ & $2.212293\;[2.126194, 2.290258]$ \\
Min-offset & Fixed bias mean & $2.584204\;[2.342019, 2.808599]$ & $2.213758\;[2.128096, 2.291781]$ \\
Min-offset & Hybrid shift & $2.578461\;[2.338897, 2.799814]$ & $2.212417\;[2.126748, 2.290465]$ \\
\addlinespace[2pt]
Symmetric & Base & $4.502783\;[4.248474, 4.750937]$ & $4.385614\;[4.095306, 4.791950]$ \\
Symmetric & Prefix mean & $2.601016\;[2.361462, 2.823812]$ & $2.223557\;[2.137796, 2.301508]$ \\
Symmetric & Positional bias & $2.583849\;[2.342753, 2.806392]$ & $2.218768\;[2.132795, 2.297328]$ \\
Symmetric & Fixed bias mean & $2.590204\;[2.351122, 2.812588]$ & $2.219386\;[2.134451, 2.297069]$ \\
Symmetric & Hybrid shift & $2.590694\;[2.351300, 2.811391]$ & $2.220750\;[2.134534, 2.298943]$ \\
\addlinespace[2pt]
Control & Bias cast & $2.562937\;[2.324610, 2.783652]$ & $2.198604\;[2.112629, 2.276625]$ \\
Control & Fixed-bias cast & $2.562870\;[2.324577, 2.783575]$ & $2.198621\;[2.112650, 2.276626]$ \\
Control & Hybrid cast & $2.562943\;[2.324632, 2.783623]$ & $2.198625\;[2.112640, 2.276648]$ \\
Control & Positional bias, native V & $2.574969\;[2.335554, 2.796429]$ & $2.205635\;[2.119423, 2.283679]$ \\
Control & Base, native layer-0 K & $2.618332\;[2.377584, 2.837629]$ & $2.226493\;[2.140458, 2.304681]$ \\
\bottomrule
\end{tabular}

\end{table}

\begin{table}[p]
\centering
\caption{Qwen2.5-1.5B fixed/positional shift contrasts: left-minus-right NLL (nats/token), with paired pointwise $95\%$ text-bootstrap intervals; negative favours left. Fixed $c$ averages parameter trajectory $s_t$ over the native prefix; $\mu=c+r$ and the hybrid is $s_t+r$. All three grids use four-bit channel groups of $16$; native-cache controls use zero-preserving keys. Appendix~\ref{app:tracking} defines these controls.}
\label{tab:v3_shifts_contrasts_qwen25_1p5b}
{\footnotesize\setlength{\tabcolsep}{3pt}
\begin{tabular}{@{}llrr@{}}
\toprule
Grid & Difference (left $-$ right) & PG19 [95\% CI] & WikiText [95\% CI] \\
\midrule
\multicolumn{4}{@{}l}{\textit{Mean removal and positional tracking}} \\
ZP & Bias $-$ fixed bias & \shortstack[r]{$-0.001223$\\$[-0.005924, +0.004089]$} & \shortstack[r]{$-0.002147$\\$[-0.004301, -0.000212]$} \\
ZP & Hybrid $-$ bias & \shortstack[r]{$+0.003609$\\$[+0.000014, +0.006658]$} & \shortstack[r]{$+0.000594$\\$[-0.001506, +0.002705]$} \\
ZP & Hybrid $-$ prefix & \shortstack[r]{$-0.002669$\\$[-0.006391, +0.000336]$} & \shortstack[r]{$-0.000083$\\$[-0.002237, +0.002169]$} \\
\addlinespace[3pt]
Min-offset & Bias $-$ fixed bias & \shortstack[r]{$-0.006584$\\$[-0.011246, -0.002543]$} & \shortstack[r]{$-0.001465$\\$[-0.003330, +0.000374]$} \\
Min-offset & Hybrid $-$ bias & \shortstack[r]{$+0.000840$\\$[-0.002883, +0.004338]$} & \shortstack[r]{$+0.000124$\\$[-0.002028, +0.002478]$} \\
Min-offset & Hybrid $-$ prefix & \shortstack[r]{$-0.006490$\\$[-0.008446, -0.004581]$} & \shortstack[r]{$+0.000254$\\$[-0.001453, +0.002124]$} \\
\addlinespace[3pt]
Symmetric & Bias $-$ fixed bias & \shortstack[r]{$-0.006355$\\$[-0.012325, -0.000135]$} & \shortstack[r]{$-0.000618$\\$[-0.002676, +0.001540]$} \\
Symmetric & Hybrid $-$ bias & \shortstack[r]{$+0.006845$\\$[+0.002209, +0.011250]$} & \shortstack[r]{$+0.001981$\\$[-0.001030, +0.004990]$} \\
Symmetric & Hybrid $-$ prefix & \shortstack[r]{$-0.010322$\\$[-0.017030, -0.003791]$} & \shortstack[r]{$-0.002807$\\$[-0.005165, -0.000447]$} \\
\addlinespace[3pt]
\multicolumn{4}{@{}l}{\textit{Numerical and native-cache controls}} \\
Control & Bias cast $-$ FP16 & \shortstack[r]{$-0.000030$\\$[-0.000114, +0.000059]$} & \shortstack[r]{$-0.000007$\\$[-0.000062, +0.000047]$} \\
Control & Fixed-bias cast $-$ FP16 & \shortstack[r]{$-0.000097$\\$[-0.000171, -0.000019]$} & \shortstack[r]{$+0.000010$\\$[-0.000029, +0.000047]$} \\
Control & Hybrid cast $-$ FP16 & \shortstack[r]{$-0.000024$\\$[-0.000084, +0.000052]$} & \shortstack[r]{$+0.000014$\\$[-0.000019, +0.000050]$} \\
Control & Native V bias $-$ bias & \shortstack[r]{$-0.007252$\\$[-0.011626, -0.003521]$} & \shortstack[r]{$-0.007830$\\$[-0.009982, -0.005675]$} \\
Control & Native layer-0 K $-$ base & \shortstack[r]{$-6.083839$\\$[-6.324719, -5.844278]$} & \shortstack[r]{$-6.889734$\\$[-7.011276, -6.773442]$} \\
Control & Native layer-0 K $-$ bias & \shortstack[r]{$+0.036110$\\$[+0.027195, +0.044904]$} & \shortstack[r]{$+0.013027$\\$[+0.009729, +0.016394]$} \\
\bottomrule
\end{tabular}

}
\end{table}

\begin{table}[p]
\centering
\caption{StableLM-2-1.6B shift-reconstruction NLL (nats/token), with pointwise $95\%$ intervals. Four-bit channel groups of $16$ use zero-preserving (ZP), min-offset or symmetric grids. Includes cast, native-value and native-layer-$0$-key controls. Appendices~\ref{app:tracking} and~\ref{app:protocol} define reconstructions, common value quantization, continuation and text bootstrap.}
\label{tab:v3_shifts_arms_stablelm2}
\scriptsize
\setlength{\tabcolsep}{2pt}
\begin{tabular}{@{}llrr@{}}
\toprule
Grid & Representation & PG19 NLL [95\% CI] & WikiText NLL [95\% CI] \\
\midrule
Native & FP16 & $2.502097\;[2.277131, 2.715535]$ & $2.185245\;[2.089013, 2.275933]$ \\
\addlinespace[2pt]
ZP & Base & $2.658735\;[2.434385, 2.872980]$ & $2.261708\;[2.167754, 2.350520]$ \\
ZP & Prefix mean & $2.647283\;[2.413095, 2.869399]$ & $2.238443\;[2.143484, 2.328435]$ \\
ZP & Positional bias & $2.520252\;[2.293555, 2.734148]$ & $2.198394\;[2.102262, 2.289144]$ \\
ZP & Fixed bias mean & $2.637362\;[2.406161, 2.853679]$ & $2.229109\;[2.135000, 2.318441]$ \\
ZP & Hybrid shift & $2.524715\;[2.299376, 2.738791]$ & $2.203242\;[2.107252, 2.293953]$ \\
\addlinespace[2pt]
Min-offset & Base & $2.655042\;[2.426343, 2.869211]$ & $2.256577\;[2.162841, 2.345463]$ \\
Min-offset & Prefix mean & $2.634069\;[2.405736, 2.849446]$ & $2.230461\;[2.135064, 2.321196]$ \\
Min-offset & Positional bias & $2.517213\;[2.291464, 2.730705]$ & $2.195435\;[2.099090, 2.285987]$ \\
Min-offset & Fixed bias mean & $2.617675\;[2.389510, 2.833190]$ & $2.220129\;[2.125315, 2.309298]$ \\
Min-offset & Hybrid shift & $2.519266\;[2.292072, 2.733884]$ & $2.200172\;[2.104126, 2.290927]$ \\
\addlinespace[2pt]
Symmetric & Base & $2.765769\;[2.531372, 2.988920]$ & $2.319272\;[2.225950, 2.408027]$ \\
Symmetric & Prefix mean & $2.732966\;[2.489265, 2.966034]$ & $2.277891\;[2.182726, 2.368239]$ \\
Symmetric & Positional bias & $2.524048\;[2.298866, 2.737417]$ & $2.202055\;[2.105823, 2.293343]$ \\
Symmetric & Fixed bias mean & $2.700159\;[2.465455, 2.922342]$ & $2.255915\;[2.161467, 2.344970]$ \\
Symmetric & Hybrid shift & $2.533376\;[2.308711, 2.745435]$ & $2.212289\;[2.115973, 2.303037]$ \\
\addlinespace[2pt]
Control & Bias cast & $2.502072\;[2.277092, 2.715557]$ & $2.185228\;[2.088992, 2.275947]$ \\
Control & Fixed-bias cast & $2.502034\;[2.277026, 2.715510]$ & $2.185223\;[2.089004, 2.275932]$ \\
Control & Hybrid cast & $2.502012\;[2.277031, 2.715486]$ & $2.185210\;[2.088996, 2.275912]$ \\
Control & Positional bias, native V & $2.515815\;[2.288690, 2.730447]$ & $2.194865\;[2.099087, 2.285550]$ \\
Control & Base, native layer-0 K & $2.619652\;[2.394330, 2.833851]$ & $2.231903\;[2.136429, 2.322346]$ \\
\bottomrule
\end{tabular}

\end{table}

\begin{table}[p]
\centering
\caption{StableLM-2-1.6B fixed/positional shift contrasts: left-minus-right NLL (nats/token), with paired pointwise $95\%$ text-bootstrap intervals; negative favours left. Fixed $c$ averages parameter trajectory $s_t$ over the native prefix; $\mu=c+r$ and the hybrid is $s_t+r$. All three grids use four-bit channel groups of $16$; native-cache controls use zero-preserving keys. Appendix~\ref{app:tracking} defines these controls.}
\label{tab:v3_shifts_contrasts_stablelm2}
{\footnotesize\setlength{\tabcolsep}{3pt}
\begin{tabular}{@{}llrr@{}}
\toprule
Grid & Difference (left $-$ right) & PG19 [95\% CI] & WikiText [95\% CI] \\
\midrule
\multicolumn{4}{@{}l}{\textit{Mean removal and positional tracking}} \\
ZP & Bias $-$ fixed bias & \shortstack[r]{$-0.117111$\\$[-0.127805, -0.107583]$} & \shortstack[r]{$-0.030715$\\$[-0.034297, -0.027194]$} \\
ZP & Hybrid $-$ bias & \shortstack[r]{$+0.004464$\\$[-0.001558, +0.010794]$} & \shortstack[r]{$+0.004848$\\$[+0.003104, +0.006672]$} \\
ZP & Hybrid $-$ prefix & \shortstack[r]{$-0.122568$\\$[-0.134866, -0.111477]$} & \shortstack[r]{$-0.035201$\\$[-0.040286, -0.030604]$} \\
\addlinespace[3pt]
Min-offset & Bias $-$ fixed bias & \shortstack[r]{$-0.100463$\\$[-0.107290, -0.092875]$} & \shortstack[r]{$-0.024694$\\$[-0.027745, -0.021686]$} \\
Min-offset & Hybrid $-$ bias & \shortstack[r]{$+0.002053$\\$[-0.001117, +0.005348]$} & \shortstack[r]{$+0.004737$\\$[+0.002489, +0.006988]$} \\
Min-offset & Hybrid $-$ prefix & \shortstack[r]{$-0.114803$\\$[-0.120460, -0.109026]$} & \shortstack[r]{$-0.030289$\\$[-0.033887, -0.026693]$} \\
\addlinespace[3pt]
Symmetric & Bias $-$ fixed bias & \shortstack[r]{$-0.176111$\\$[-0.196983, -0.156520]$} & \shortstack[r]{$-0.053860$\\$[-0.059114, -0.048795]$} \\
Symmetric & Hybrid $-$ bias & \shortstack[r]{$+0.009328$\\$[+0.005431, +0.013125]$} & \shortstack[r]{$+0.010234$\\$[+0.007284, +0.013171]$} \\
Symmetric & Hybrid $-$ prefix & \shortstack[r]{$-0.199590$\\$[-0.230744, -0.172071]$} & \shortstack[r]{$-0.065601$\\$[-0.071389, -0.060091]$} \\
\addlinespace[3pt]
\multicolumn{4}{@{}l}{\textit{Numerical and native-cache controls}} \\
Control & Bias cast $-$ FP16 & \shortstack[r]{$-0.000025$\\$[-0.000097, +0.000044]$} & \shortstack[r]{$-0.000017$\\$[-0.000057, +0.000027]$} \\
Control & Fixed-bias cast $-$ FP16 & \shortstack[r]{$-0.000063$\\$[-0.000121, -0.000007]$} & \shortstack[r]{$-0.000022$\\$[-0.000053, +0.000011]$} \\
Control & Hybrid cast $-$ FP16 & \shortstack[r]{$-0.000086$\\$[-0.000131, -0.000043]$} & \shortstack[r]{$-0.000035$\\$[-0.000078, +0.000005]$} \\
Control & Native V bias $-$ bias & \shortstack[r]{$-0.004436$\\$[-0.006653, -0.002207]$} & \shortstack[r]{$-0.003529$\\$[-0.004860, -0.002319]$} \\
Control & Native layer-0 K $-$ base & \shortstack[r]{$-0.039083$\\$[-0.050182, -0.027810]$} & \shortstack[r]{$-0.029805$\\$[-0.034413, -0.025283]$} \\
Control & Native layer-0 K $-$ bias & \shortstack[r]{$+0.099400$\\$[+0.090402, +0.109062]$} & \shortstack[r]{$+0.033509$\\$[+0.030039, +0.037262]$} \\
\bottomrule
\end{tabular}

}
\end{table}
\clearpage

\subsection{Tracking farther into a continuation}
\label{app:tracking_length}

The longer-continuation comparison uses the same models,
PG19 corpus, all-layer min-offset K4 channel groups of $16$, and V4
rule as the fixed-versus-positional experiment above. Each arm starts
from an independent native $128$-token prefill, reconstructs its prefix
cache, and continues one token at a time. The fixed shift $c$ is the FP32 mean over positions
$0$--$127$ of the native FP16 parameter trajectory $s_t=R_tb_K$.
Subtraction and restoration use FP32, with the residual and final
reconstruction cast to FP16 as in Appendix~\ref{app:tracking}.

StableLM endpoints are $2048$ and its native maximum of $4096$ tokens;
Qwen2.5 endpoints are $2048$ and $16384$ within its native rotary
configuration. Each endpoint averages its final $512$ predicted labels,
and the shorter endpoint is a prefix of the same causal trajectory.
The comparison follows text and rotary phase jointly as the book
continuation advances.

The primary StableLM panel comprises seven held-out books. The secondary
eight-book panel includes one book used for protocol development.
Qwen's $16$K panel contains seven eligible books; the eighth contains
$13840$ Qwen tokens. Its $2$K reference uses the same seven books.
Five arms retain native K/V, fixed-shift K4/V4, positional-shift K4/V4,
or the corresponding fixed and positional operations with native keys
and V4. The last two arms measure subtract/add arithmetic with key
quantization bypassed.

Paired increases in tracking gain use $20{,}000$ book-bootstrap draws
and linear percentile quantiles. The same book indices apply to both
shifts and endpoints. Bonferroni adjustment across three contrasts
uses coverage $1-0.05/3$ per interval for nominal $95\%$ family
coverage; all other intervals
below are pointwise $95\%$. This uncertainty is conditional on the
evaluation books, models and arithmetic.

\begin{table}[t]
\centering\footnotesize
\setlength{\tabcolsep}{4pt}
\caption{Endpoint NLL for all five arms and eligible book panels, averaging each book's final $512$ labels. StableLM-7 is primary; StableLM-8 includes the development book; Qwen-7 is the matched $16$K panel. Bypass keeps V4 and shift arithmetic with native keys.}
\label{tab:tracking_length_absolute}
\begin{tabular}{llrrrrr}
\toprule
Panel & $T$ & Native & Fixed K4 & Position K4 & Fixed bypass & Position bypass \\
\midrule
StableLM-7 & 2K & 2.572062 & 2.721245 & 2.584601 & 2.574655 & 2.573218 \\
StableLM-7 & 4K & 2.532111 & 2.805317 & 2.544734 & 2.535763 & 2.536750 \\
StableLM-8 & 2K & 2.588848 & 2.736957 & 2.601454 & 2.591832 & 2.590539 \\
StableLM-8 & 4K & 2.550732 & 2.837513 & 2.563273 & 2.553945 & 2.554832 \\
Qwen-7 & 2K & 2.706652 & 2.724417 & 2.723390 & 2.714630 & 2.716664 \\
Qwen-7 & 16K & 2.378393 & 2.412393 & 2.400055 & 2.387689 & 2.388222 \\
\bottomrule
\end{tabular}

\end{table}

\begin{table}[t]
\centering\footnotesize
\setlength{\tabcolsep}{4pt}
\caption{Fixed-minus-positional endpoint NLL with native keys, V4 and shift arithmetic retained. Positive favours positional arithmetic; brackets are paired pointwise $95\%$ book-bootstrap intervals. These separate arithmetic controls are not additive components of quantized loss.}
\label{tab:tracking_length_bypass}
\begin{tabular}{llrl}
\toprule
Panel & $T$ & Fixed $-$ position & Pointwise $95\%$ interval \\
\midrule
StableLM-7 & 2K & $+0.001437$ & $[-0.001271, +0.003534]$ \\
StableLM-7 & 4K & $-0.000987$ & $[-0.003393, +0.001856]$ \\
StableLM-8 & 2K & $+0.001294$ & $[-0.001064, +0.003219]$ \\
StableLM-8 & 4K & $-0.000887$ & $[-0.003010, +0.001608]$ \\
Qwen-7 & 2K & $-0.002033$ & $[-0.004370, +0.000276]$ \\
Qwen-7 & 16K & $-0.000533$ & $[-0.003576, +0.002698]$ \\
\bottomrule
\end{tabular}

\end{table}

\begin{table}[t]
\centering\small
\setlength{\tabcolsep}{6pt}
\caption{Per-book tracking-gain changes (nats/token); identifiers are evaluation-corpus rows. StableLM row $8$ is the development book excluded from primary inference; Qwen row $15$ is shorter than $16$K. Signs indicate increased or decreased tracking advantage.}
\label{tab:tracking_length_books}
\begin{tabular}{rrr}
\toprule
Book & StableLM $4$K$-2$K & Qwen $16$K$-2$K \\
\midrule
8 & --- & $+0.017441$ \\
9 & $+0.069268$ & $-0.006197$ \\
10 & $+0.063566$ & $+0.012566$ \\
11 & $+0.254911$ & $-0.000840$ \\
12 & $+0.117253$ & $+0.013517$ \\
13 & $+0.127352$ & $+0.035889$ \\
14 & $+0.211525$ & $+0.006796$ \\
15 & $+0.023701$ & --- \\
\bottomrule
\end{tabular}

\end{table}

\subsection{Pre-RoPE and streaming token-grouped keys}
\label{app:layouts}
Table~\ref{tab:v3_layouts} shows the resulting losses. Moving channel
quantization before RoPE leaves the severe Qwen failure and increases
StableLM's uncentred loss under every grid and corpus. Subtracting
the static bias repairs both. With bias correction, pre- and post-RoPE
losses are much closer: nine of twelve paired intervals include zero;
the three resolved comparisons favour post-RoPE under the symmetric
grid. Pre-RoPE placement thus does not by itself address the observed
within-block mean separation.

\begin{table}[t]
\centering\small
\setlength{\tabcolsep}{4pt}
\caption{Key representations with common all-layer continuation and value quantization; NLL in nats/token. Channel groups use $g=16$ and zero-preserving four-bit keys unless marked min-offset. Token groups use min-offset keys, $G=32$ and native buffers of length $R$; their residual precision and storage budgets differ from channel arms. FP16 keeps native keys and values. Appendix~\ref{app:layouts} gives absolute losses and numerical controls.}
\label{tab:v3_layouts}
\begin{tabular}{@{}lrrrr@{}}
\toprule
& \multicolumn{2}{c}{Qwen2.5-1.5B} & \multicolumn{2}{c}{StableLM-2-1.6B} \\
\cmidrule(lr){2-3}\cmidrule(l){4-5}
Representation & PG19 & WikiText & PG19 & WikiText \\
\midrule
FP16 & $2.5630$ & $2.1986$ & $2.5021$ & $2.1852$ \\
Post-RoPE base & $8.7022$ & $9.1162$ & $2.6587$ & $2.2617$ \\
Post-RoPE prefix mean & $2.5885$ & $2.2141$ & $2.6473$ & $2.2384$ \\
Post-RoPE positional bias & $2.5822$ & $2.2135$ & $2.5203$ & $2.1984$ \\
Post-RoPE bias (min-offset) & $2.5776$ & $2.2123$ & $2.5172$ & $2.1954$ \\
Pre-RoPE base & $8.6853$ & $9.1310$ & $2.6769$ & $2.2782$ \\
Pre-RoPE bias & $2.5810$ & $2.2137$ & $2.5208$ & $2.1974$ \\
Token groups G32/R32 & $2.5727$ & $2.2079$ & $2.5073$ & $2.1913$ \\
Token groups G32/R128 & $2.5728$ & $2.2062$ & $2.5073$ & $2.1907$ \\
\bottomrule
\end{tabular}

\end{table}

Token grouping gives lower NLL than prefix centring and positional
bias reconstruction in every channel-grid, model, and corpus comparison;
all paired intervals exclude zero. Its advantage over positional
bias is $0.0042$--$0.0168$ nats across the two residual sizes.
This establishes the ordering of the tested representations under
their stated policies. Because the grouping axis and native residual
policy change together, the full gain cannot be attributed to the
axis alone.

The matched layout comparison contains $20$ arms per model: FP16;
three grids crossed with five representations; two pre-RoPE numerical
controls; and two token-grouped representations. The five representations
are post-RoPE uncentred, post-RoPE prefix-centred, post-RoPE positional
bias, pre-RoPE uncentred, and pre-RoPE static-bias reconstruction.
Channel groups contain $16$ keys. The texts, prefix, scored labels,
one-token schedule, and common value quantizer match the shift comparison.
The FP16 and post-RoPE absolute results are shared with
Tables~\ref{tab:v3_shifts_arms_qwen25_1p5b}
and~\ref{tab:v3_shifts_arms_stablelm2}. The layout tables give the
pre-RoPE and token-grouped results, followed by contrasts for placement,
grouping, and numerical controls.

Read-only projection hooks capture the model's actual pre-RoPE keys
and the cosine and sine tensors supplied to its rotary operation.
We apply the architecture's native operation, including StableLM's
partial rotation. Captured native prefix projections reproduce
the native post-RoPE cache exactly. Each continuation uses the incoming
projection from that arm. For static-bias reconstruction,
\[
 \widehat k_t=R_t\!\left[
 \operatorname{FP16}\!\left(
 Q\!\left(\operatorname{FP16}(k_t^{\rm pre}-b_K)\right)+b_K
 \right)\right],
\]
where subtraction and restoration use FP32. Bias is restored before
rotation. A native pre-RoPE bypass tests capture and rotation; a
separate static-bias casting control retains subtraction and restoration
without quantization. Both controls use native values.

The token-grouped cache fits min-offset ranges over $G=32$ tokens,
independently for each head and channel. Translating every entry in
such a group by a constant translates its grid by the same amount,
preserving reconstruction error in exact arithmetic. At construction, it quantizes
complete blocks of $R=32$ or $128$ prefix keys and retains any tail
in FP16. Later updates contain one token. The query that fills a
residual buffer uses those keys in FP16, after which the buffer is
sealed into $G$-token groups for subsequent queries. Closed groups
are never refitted. This matches the buffer timing of the KIVI
implementation~\citep{Liu2024KIVIAK}; its paper's algorithm instead
seals the buffer before the closing query.
The common value quantizer is unchanged, so neither this comparison
nor the pre-RoPE comparison reproduces a complete KIVI or KVQuant system.

These quality simulations use FP32 scale and origin arithmetic and
reconstructed FP16 caches. Nominal code widths alone therefore do not
measure their memory use. A packed representation must account for
metadata precision, unfinished native keys, fixed means where used,
and any stored rotary state. A full per-position $R_tb_K$ table would
itself have the size of a key cache; it cannot be counted as a free shift.

The native pre-RoPE bypass reproduces every FP16 per-text loss exactly.
The static-bias subtract/add control changes mean NLL by less than
$0.0001$ nats in every model/corpus pair. Its StableLM WikiText change
is $-0.000056$ nats $[-0.000101,-0.000013]$; the other three intervals
include zero. Comparing token residual buffers, $R=128$ improves on
$R=32$ by $0.001635$ nats $[0.000433,0.002919]$ on Qwen2.5 WikiText.
The other three buffer-size intervals include zero.
\begin{table}[p]
\centering
\caption{Qwen2.5-1.5B pre-RoPE/token-grouped NLL (nats/token), with pointwise $95\%$ intervals. Table~\ref{tab:v3_shifts_arms_qwen25_1p5b} gives FP16 and post-RoPE references for all three grids. Pre-RoPE channel groups of $16$ use ZP, min-offset or symmetric grids; token groups use min-offset, $G=32$, $R=32$ or $128$. Includes pre-RoPE bypass/cast controls. Appendices~\ref{app:layouts} and~\ref{app:protocol} specify common value quantization, continuation and text bootstrap.}
\label{tab:v3_layouts_arms_qwen25_1p5b}
\scriptsize
\setlength{\tabcolsep}{2pt}
\begin{tabular}{@{}llrr@{}}
\toprule
Grid & Representation & PG19 NLL [95\% CI] & WikiText NLL [95\% CI] \\
\midrule
ZP & Pre-RoPE base & $8.685289\;[8.540336, 8.819574]$ & $9.130980\;[8.988084, 9.271320]$ \\
ZP & Pre-RoPE bias & $2.581012\;[2.341283, 2.802492]$ & $2.213727\;[2.127810, 2.291701]$ \\
\addlinespace[2pt]
Min-offset & Pre-RoPE base & $7.066350\;[6.817427, 7.317820]$ & $6.805708\;[6.617396, 6.972735]$ \\
Min-offset & Pre-RoPE bias & $2.579035\;[2.337425, 2.800388]$ & $2.212011\;[2.126184, 2.289772]$ \\
\addlinespace[2pt]
Symmetric & Pre-RoPE base & $4.128929\;[3.833079, 4.408301]$ & $3.740924\;[3.583356, 3.909280]$ \\
Symmetric & Pre-RoPE bias & $2.590738\;[2.349505, 2.812774]$ & $2.219387\;[2.133065, 2.297519]$ \\
\addlinespace[2pt]
Control & Pre-RoPE bypass & $2.562967\;[2.324655, 2.783667]$ & $2.198611\;[2.112623, 2.276632]$ \\
Control & Pre-bias cast & $2.562878\;[2.324525, 2.783571]$ & $2.198628\;[2.112647, 2.276622]$ \\
\addlinespace[2pt]
Min-offset & Token G32/R32 & $2.572661\;[2.332383, 2.795108]$ & $2.207882\;[2.121426, 2.285924]$ \\
Min-offset & Token G32/R128 & $2.572806\;[2.331924, 2.795583]$ & $2.206247\;[2.120187, 2.284164]$ \\
\bottomrule
\end{tabular}

\end{table}

\begin{table}[p]
\centering
\caption{Qwen2.5-1.5B representation contrasts: left-minus-right NLL (nats/token), with paired pointwise $95\%$ text-bootstrap intervals; negative favours left. Pre-/post-RoPE comparisons cover all three grids. Token/channel comparisons use min-offset and token $R=32$ or $128$, with different native-residual precision and storage policies. Includes numerical controls. Appendix~\ref{app:layouts} defines the representations.}
\label{tab:v3_layouts_contrasts_qwen25_1p5b}
{\footnotesize\setlength{\tabcolsep}{3pt}
\begin{tabular}{@{}llrr@{}}
\toprule
Grid & Difference (left $-$ right) & PG19 [95\% CI] & WikiText [95\% CI] \\
\midrule
\multicolumn{4}{@{}l}{\textit{Pre- and post-RoPE placement}} \\
ZP & Pre-base $-$ post-base & \shortstack[r]{$-0.016881$\\$[-0.192997, +0.188161]$} & \shortstack[r]{$+0.014753$\\$[-0.073711, +0.103110]$} \\
ZP & Pre-bias $-$ post-bias & \shortstack[r]{$-0.001209$\\$[-0.004424, +0.002505]$} & \shortstack[r]{$+0.000261$\\$[-0.001193, +0.001705]$} \\
\addlinespace[3pt]
Min-offset & Pre-base $-$ post-base & \shortstack[r]{$-0.280719$\\$[-0.541910, +0.050251]$} & \shortstack[r]{$-0.193428$\\$[-0.308597, -0.086275]$} \\
Min-offset & Pre-bias $-$ post-bias & \shortstack[r]{$+0.001414$\\$[-0.003178, +0.005687]$} & \shortstack[r]{$-0.000282$\\$[-0.001977, +0.001498]$} \\
\addlinespace[3pt]
Symmetric & Pre-base $-$ post-base & \shortstack[r]{$-0.373854$\\$[-0.503526, -0.258285]$} & \shortstack[r]{$-0.644690$\\$[-0.927031, -0.457924]$} \\
Symmetric & Pre-bias $-$ post-bias & \shortstack[r]{$+0.006889$\\$[+0.001377, +0.012167]$} & \shortstack[r]{$+0.000619$\\$[-0.001563, +0.002838]$} \\
\addlinespace[3pt]
\multicolumn{4}{@{}l}{\textit{Token grouping under the matched min-offset grid}} \\
Min-offset & Token R32 $-$ post-prefix & \shortstack[r]{$-0.012290$\\$[-0.014230, -0.010019]$} & \shortstack[r]{$-0.004282$\\$[-0.006019, -0.002414]$} \\
Min-offset & Token R32 $-$ post-bias & \shortstack[r]{$-0.004960$\\$[-0.007821, -0.002278]$} & \shortstack[r]{$-0.004411$\\$[-0.006372, -0.002302]$} \\
Min-offset & Token R128 $-$ post-prefix & \shortstack[r]{$-0.012145$\\$[-0.013981, -0.010437]$} & \shortstack[r]{$-0.005916$\\$[-0.007727, -0.004092]$} \\
Min-offset & Token R128 $-$ post-bias & \shortstack[r]{$-0.004815$\\$[-0.008357, -0.001782]$} & \shortstack[r]{$-0.006046$\\$[-0.007859, -0.004100]$} \\
Min-offset & Token R32 $-$ token R128 & \shortstack[r]{$-0.000145$\\$[-0.001442, +0.001075]$} & \shortstack[r]{$+0.001635$\\$[+0.000433, +0.002919]$} \\
\addlinespace[3pt]
\multicolumn{4}{@{}l}{\textit{Numerical controls}} \\
Control & Pre-RoPE bypass $-$ FP16 & \shortstack[r]{$+0.000000$\\$[+0.000000, +0.000000]$} & \shortstack[r]{$+0.000000$\\$[+0.000000, +0.000000]$} \\
Control & Pre-bias cast $-$ FP16 & \shortstack[r]{$-0.000089$\\$[-0.000183, +0.000019]$} & \shortstack[r]{$+0.000017$\\$[-0.000038, +0.000071]$} \\
\bottomrule
\end{tabular}

}
\end{table}

\begin{table}[p]
\centering
\caption{StableLM-2-1.6B pre-RoPE/token-grouped NLL (nats/token), with pointwise $95\%$ intervals. Table~\ref{tab:v3_shifts_arms_stablelm2} gives FP16 and post-RoPE references for all three grids. Pre-RoPE channel groups of $16$ use ZP, min-offset or symmetric grids; token groups use min-offset, $G=32$, $R=32$ or $128$. Includes pre-RoPE bypass/cast controls. Appendices~\ref{app:layouts} and~\ref{app:protocol} specify common value quantization, continuation and text bootstrap.}
\label{tab:v3_layouts_arms_stablelm2}
\scriptsize
\setlength{\tabcolsep}{2pt}
\begin{tabular}{@{}llrr@{}}
\toprule
Grid & Representation & PG19 NLL [95\% CI] & WikiText NLL [95\% CI] \\
\midrule
ZP & Pre-RoPE base & $2.676862\;[2.449601, 2.893677]$ & $2.278157\;[2.183412, 2.368468]$ \\
ZP & Pre-RoPE bias & $2.520847\;[2.294769, 2.735179]$ & $2.197399\;[2.102130, 2.287631]$ \\
\addlinespace[2pt]
Min-offset & Pre-RoPE base & $2.663522\;[2.428631, 2.888157]$ & $2.267345\;[2.173104, 2.355975]$ \\
Min-offset & Pre-RoPE bias & $2.517674\;[2.292296, 2.731210]$ & $2.197298\;[2.101553, 2.288050]$ \\
\addlinespace[2pt]
Symmetric & Pre-RoPE base & $2.854984\;[2.605318, 3.086393]$ & $2.339657\;[2.244997, 2.429906]$ \\
Symmetric & Pre-RoPE bias & $2.531244\;[2.306204, 2.745340]$ & $2.204432\;[2.108390, 2.295162]$ \\
\addlinespace[2pt]
Control & Pre-RoPE bypass & $2.502097\;[2.277131, 2.715535]$ & $2.185245\;[2.089013, 2.275933]$ \\
Control & Pre-bias cast & $2.502052\;[2.277029, 2.715549]$ & $2.185189\;[2.088975, 2.275887]$ \\
\addlinespace[2pt]
Min-offset & Token G32/R32 & $2.507294\;[2.282717, 2.719857]$ & $2.191272\;[2.095322, 2.281778]$ \\
Min-offset & Token G32/R128 & $2.507259\;[2.281823, 2.720387]$ & $2.190655\;[2.094723, 2.281008]$ \\
\bottomrule
\end{tabular}

\end{table}

\begin{table}[p]
\centering
\caption{StableLM-2-1.6B representation contrasts: left-minus-right NLL (nats/token), with paired pointwise $95\%$ text-bootstrap intervals; negative favours left. Pre-/post-RoPE comparisons cover all three grids. Token/channel comparisons use min-offset and token $R=32$ or $128$, with different native-residual precision and storage policies. Includes numerical controls. Appendix~\ref{app:layouts} defines the representations.}
\label{tab:v3_layouts_contrasts_stablelm2}
{\footnotesize\setlength{\tabcolsep}{3pt}
\begin{tabular}{@{}llrr@{}}
\toprule
Grid & Difference (left $-$ right) & PG19 [95\% CI] & WikiText [95\% CI] \\
\midrule
\multicolumn{4}{@{}l}{\textit{Pre- and post-RoPE placement}} \\
ZP & Pre-base $-$ post-base & \shortstack[r]{$+0.018127$\\$[+0.009372, +0.028501]$} & \shortstack[r]{$+0.016450$\\$[+0.011612, +0.021399]$} \\
ZP & Pre-bias $-$ post-bias & \shortstack[r]{$+0.000595$\\$[-0.003252, +0.003969]$} & \shortstack[r]{$-0.000995$\\$[-0.002791, +0.000751]$} \\
\addlinespace[3pt]
Min-offset & Pre-base $-$ post-base & \shortstack[r]{$+0.008480$\\$[-0.008195, +0.024016]$} & \shortstack[r]{$+0.010768$\\$[+0.006969, +0.014842]$} \\
Min-offset & Pre-bias $-$ post-bias & \shortstack[r]{$+0.000461$\\$[-0.002924, +0.004047]$} & \shortstack[r]{$+0.001863$\\$[-0.000156, +0.004055]$} \\
\addlinespace[3pt]
Symmetric & Pre-base $-$ post-base & \shortstack[r]{$+0.089216$\\$[+0.063119, +0.118214]$} & \shortstack[r]{$+0.020385$\\$[+0.013505, +0.027590]$} \\
Symmetric & Pre-bias $-$ post-bias & \shortstack[r]{$+0.007196$\\$[+0.002026, +0.013127]$} & \shortstack[r]{$+0.002378$\\$[+0.000153, +0.004657]$} \\
\addlinespace[3pt]
\multicolumn{4}{@{}l}{\textit{Token grouping under the matched min-offset grid}} \\
Min-offset & Token R32 $-$ post-prefix & \shortstack[r]{$-0.126774$\\$[-0.131876, -0.121171]$} & \shortstack[r]{$-0.039189$\\$[-0.042850, -0.035686]$} \\
Min-offset & Token R32 $-$ post-bias & \shortstack[r]{$-0.009918$\\$[-0.011621, -0.008422]$} & \shortstack[r]{$-0.004163$\\$[-0.005745, -0.002444]$} \\
Min-offset & Token R128 $-$ post-prefix & \shortstack[r]{$-0.126809$\\$[-0.132034, -0.121054]$} & \shortstack[r]{$-0.039806$\\$[-0.043355, -0.036379]$} \\
Min-offset & Token R128 $-$ post-bias & \shortstack[r]{$-0.009953$\\$[-0.010867, -0.009096]$} & \shortstack[r]{$-0.004780$\\$[-0.006237, -0.003202]$} \\
Min-offset & Token R32 $-$ token R128 & \shortstack[r]{$+0.000035$\\$[-0.001263, +0.001464]$} & \shortstack[r]{$+0.000617$\\$[-0.000039, +0.001344]$} \\
\addlinespace[3pt]
\multicolumn{4}{@{}l}{\textit{Numerical controls}} \\
Control & Pre-RoPE bypass $-$ FP16 & \shortstack[r]{$+0.000000$\\$[+0.000000, +0.000000]$} & \shortstack[r]{$+0.000000$\\$[+0.000000, +0.000000]$} \\
Control & Pre-bias cast $-$ FP16 & \shortstack[r]{$-0.000046$\\$[-0.000114, +0.000023]$} & \shortstack[r]{$-0.000056$\\$[-0.000101, -0.000013]$} \\
\bottomrule
\end{tabular}

}
\end{table}
\clearpage

\section{Generation protocol and complete outcomes}
\label{app:generation}
Generation uses Qwen2.5-1.5B and Qwen2.5-7B. Both tokenizers produce the
same $150$ prompt sequences for the selected LongBench examples.
The untruncated prompts contain $1{,}431{,}697$ tokens in total, with
lengths $1192$--$17{,}929$. We use the official LongBench prompt
templates and scoring functions without an extra chat template. Tokenization enables the tokenizer's special tokens without
adding a separate beginning-of-sequence token.

The five cache arms are FP16, uncentred post-RoPE keys, fixed
first-$128$ prefix means, positional parameter bias, and token grouping
with $G=32$, $R=128$. Quantized channel groups use zero-preserving
four-bit grids with $g=16$; all quantized arms share the zero-preserving
per-head/token value grid. Token grouping uses the min-offset ranges
and flush ordering of Appendix~\ref{app:layouts}.

Each example starts at position zero with a fresh native FP16 cache.
The model processes all but the final prompt token in consecutive
chunks of $512$ tokens, followed by any shorter final chunk. Each arm
then receives an independent reconstruction of this entire native
cache. Prefix means still use only its first $128$ keys and remain
fixed. The token-grouped constructor seals the largest multiple of
$128$ available keys into groups of $32$, leaving the remainder native.
All subsequent calls consume exactly one token, starting with the
last prompt token. This schedule avoids fitting ranges with future
keys inside a quantized multi-token continuation.

Decoding uses greedy argmax, with no beam search, sampling, repetition
penalty, or additional logit processor. Positions are contiguous and
absolute, without padding or a sliding window. Generation stops at
the first declared EOS token or the output budget: $128$ tokens for
Qasper, $64$ for MultiFieldQA-EN, and $32$ for each remaining task.
The last sampled token is retained in the output, including EOS, but
is not inserted into the cache unless a later prediction consumes it.
The final cache length is therefore prompt length plus generated
length minus one. The largest permitted prompt-plus-output length is
$18{,}057$, within both models' native context limit.

The full continuation is decoded with special tokens omitted and
tokenization-space cleanup disabled. It is not shortened to its first
line. Scores take the maximum over all original gold answers using
the official task function. QA uses normalized-token F1; retrieval
uses paragraph-number accuracy. Task scores are percentages, and the
overall score is the unweighted average of the five task scores.
It is not pooled F1. Paired bootstrap resampling draws $30$ examples
with replacement within each task, independently across tasks and
with the same examples across arms. We use $20{,}000$ draws and
linearly interpolated percentile $95\%$ intervals.
All ten pairwise arm contrasts are retained, including parameter
bias versus FP16, uncentred, prefix-centred, and token-grouped keys.
\begin{table}[p]
\centering
\caption{Generation scores (percent) after common native FP16 prefill, with pointwise $95\%$ intervals. Four QA tasks use normalized-token F1; passage retrieval uses paragraph accuracy. Mean score weights the five tasks equally. Each checkpoint uses the same $30$ examples per task. Channel keys are zero-preserving four-bit; token keys are min-offset, $G=32$, $R=128$. Appendix~\ref{app:generation} specifies decoding and task-stratified bootstrap.}
\label{tab:generation_absolute_compact}
\begingroup\footnotesize
\setlength{\tabcolsep}{3pt}
\renewcommand{\arraystretch}{1.15}
\begin{tabular}{@{}lccccc@{}}
\toprule
Task / endpoint & FP16 & Base & Prefix mean & Positional bias & Token G32/R128 \\
\midrule
\multicolumn{6}{@{}l}{\textit{Qwen2.5-1.5B}}\\[2pt]
Qasper (F1) & \shortstack{$29.296$\\{\scriptsize$[19.655,\,40.043]$}} & \shortstack{$1.230$\\{\scriptsize$[0.077,\,2.747]$}} & \shortstack{$25.598$\\{\scriptsize$[16.014,\,36.584]$}} & \shortstack{$27.456$\\{\scriptsize$[17.775,\,38.397]$}} & \shortstack{$29.087$\\{\scriptsize$[19.005,\,40.394]$}} \\[3pt]
MultiFieldQA (F1) & \shortstack{$30.153$\\{\scriptsize$[21.684,\,39.136]$}} & \shortstack{$3.279$\\{\scriptsize$[0.188,\,7.158]$}} & \shortstack{$27.273$\\{\scriptsize$[19.640,\,35.578]$}} & \shortstack{$28.749$\\{\scriptsize$[20.553,\,37.649]$}} & \shortstack{$29.628$\\{\scriptsize$[20.818,\,39.265]$}} \\[3pt]
HotpotQA (F1) & \shortstack{$16.220$\\{\scriptsize$[7.631,\,26.597]$}} & \shortstack{$1.053$\\{\scriptsize$[0.000,\,3.158]$}} & \shortstack{$19.834$\\{\scriptsize$[9.623,\,31.810]$}} & \shortstack{$16.487$\\{\scriptsize$[7.680,\,27.001]$}} & \shortstack{$14.925$\\{\scriptsize$[6.432,\,25.326]$}} \\[3pt]
2WikiMQA (F1) & \shortstack{$24.067$\\{\scriptsize$[12.732,\,36.998]$}} & \shortstack{$3.333$\\{\scriptsize$[0.000,\,8.889]$}} & \shortstack{$23.890$\\{\scriptsize$[12.555,\,36.792]$}} & \shortstack{$23.808$\\{\scriptsize$[12.075,\,37.083]$}} & \shortstack{$21.567$\\{\scriptsize$[11.461,\,33.484]$}} \\[3pt]
\shortstack[l]{Passage retrieval\\(accuracy)} & \shortstack{$6.667$\\{\scriptsize$[0.000,\,16.667]$}} & \shortstack{$0.000$\\{\scriptsize$[0.000,\,0.000]$}} & \shortstack{$6.667$\\{\scriptsize$[0.000,\,16.667]$}} & \shortstack{$10.000$\\{\scriptsize$[0.000,\,23.333]$}} & \shortstack{$6.667$\\{\scriptsize$[0.000,\,16.667]$}} \\[3pt]
\addlinespace[3pt]
\shortstack[l]{Mean task score\\(mixed)} & \shortstack{$21.281$\\{\scriptsize$[16.931,\,25.895]$}} & \shortstack{$1.779$\\{\scriptsize$[0.666,\,3.189]$}} & \shortstack{$20.652$\\{\scriptsize$[16.305,\,25.427]$}} & \shortstack{$21.300$\\{\scriptsize$[16.846,\,26.102]$}} & \shortstack{$20.375$\\{\scriptsize$[16.048,\,24.975]$}} \\[3pt]
\addlinespace[5pt]
\multicolumn{6}{@{}l}{\textit{Qwen2.5-7B}}\\[2pt]
Qasper (F1) & \shortstack{$17.115$\\{\scriptsize$[11.572,\,23.695]$}} & \shortstack{$12.919$\\{\scriptsize$[5.042,\,22.409]$}} & \shortstack{$19.125$\\{\scriptsize$[12.783,\,26.559]$}} & \shortstack{$18.307$\\{\scriptsize$[12.320,\,25.196]$}} & \shortstack{$18.822$\\{\scriptsize$[12.426,\,26.276]$}} \\[3pt]
MultiFieldQA (F1) & \shortstack{$33.886$\\{\scriptsize$[21.994,\,46.878]$}} & \shortstack{$11.068$\\{\scriptsize$[5.035,\,18.182]$}} & \shortstack{$32.837$\\{\scriptsize$[21.288,\,45.440]$}} & \shortstack{$29.713$\\{\scriptsize$[19.267,\,41.462]$}} & \shortstack{$34.458$\\{\scriptsize$[22.265,\,47.518]$}} \\[3pt]
HotpotQA (F1) & \shortstack{$28.451$\\{\scriptsize$[15.738,\,42.751]$}} & \shortstack{$19.167$\\{\scriptsize$[7.963,\,31.944]$}} & \shortstack{$30.962$\\{\scriptsize$[17.433,\,46.071]$}} & \shortstack{$25.684$\\{\scriptsize$[13.881,\,38.925]$}} & \shortstack{$28.451$\\{\scriptsize$[15.738,\,42.751]$}} \\[3pt]
2WikiMQA (F1) & \shortstack{$22.886$\\{\scriptsize$[10.687,\,36.920]$}} & \shortstack{$8.300$\\{\scriptsize$[1.667,\,17.088]$}} & \shortstack{$22.886$\\{\scriptsize$[10.578,\,36.703]$}} & \shortstack{$25.918$\\{\scriptsize$[12.901,\,40.675]$}} & \shortstack{$21.033$\\{\scriptsize$[9.133,\,34.991]$}} \\[3pt]
\shortstack[l]{Passage retrieval\\(accuracy)} & \shortstack{$66.667$\\{\scriptsize$[50.000,\,83.333]$}} & \shortstack{$30.476$\\{\scriptsize$[15.476,\,46.667]$}} & \shortstack{$60.000$\\{\scriptsize$[43.333,\,76.667]$}} & \shortstack{$63.333$\\{\scriptsize$[46.667,\,80.000]$}} & \shortstack{$66.667$\\{\scriptsize$[50.000,\,83.333]$}} \\[3pt]
\addlinespace[3pt]
\shortstack[l]{Mean task score\\(mixed)} & \shortstack{$33.801$\\{\scriptsize$[27.995,\,39.603]$}} & \shortstack{$16.386$\\{\scriptsize$[11.688,\,21.382]$}} & \shortstack{$33.162$\\{\scriptsize$[27.202,\,39.112]$}} & \shortstack{$32.591$\\{\scriptsize$[26.892,\,38.327]$}} & \shortstack{$33.886$\\{\scriptsize$[28.081,\,39.712]$}} \\[3pt]
\addlinespace[5pt]
\bottomrule
\end{tabular}
\endgroup

\end{table}

\begin{table}[p]
\centering
\caption{Paired mean-task-score differences (percentage points); positive favours positional bias reconstruction. Pointwise $95\%$ intervals use $20{,}000$ paired task-stratified bootstrap draws. All four positional-bias aggregate comparisons appear per model.}
\label{tab:generation_contrasts_compact}
\begingroup\small
\setlength{\tabcolsep}{5pt}
\begin{tabular}{@{}llr@{}}
\toprule
Model & Difference (left $-$ right) & Mean task score [95\% CI] \\
\midrule
Qwen2.5-1.5B & Positional bias $-$ FP16 & $+0.019\;[-2.753,\,+2.674]$ \\
 & Positional bias $-$ Base & $+19.521\;[+15.056,\,+24.249]$ \\
 & Positional bias $-$ Prefix mean & $+0.648\;[-2.756,\,+3.937]$ \\
 & Positional bias $-$ Token G32/R128 & $+0.925\;[-2.209,\,+3.971]$ \\
\addlinespace[4pt]
Qwen2.5-7B & Positional bias $-$ FP16 & $-1.210\;[-3.798,\,+1.163]$ \\
 & Positional bias $-$ Base & $+16.205\;[+9.973,\,+22.336]$ \\
 & Positional bias $-$ Prefix mean & $-0.571\;[-3.694,\,+2.564]$ \\
 & Positional bias $-$ Token G32/R128 & $-1.295\;[-4.263,\,+1.494]$ \\
\addlinespace[4pt]
\bottomrule
\end{tabular}
\endgroup

\end{table}
\clearpage

\section{Packed storage and execution}
\label{app:packed}

The reference implementation supports the two Qwen2.5 checkpoints at
batch size one with contiguous positions and one-token cache updates.
It stores key and value codes in unsigned bytes, with two codes per
byte. A $128$-coordinate head requires $128$ code bytes for keys and
values together. Eight key groups and one value group each have an
FP32 scale and an unsigned-byte zero point, adding $45$ bytes per
head and token. The combined payload is therefore $173$ bytes,
compared with $512$ bytes for FP16 keys and values. These counts
include grid metadata but exclude capacity slack and positional state.

The parameter-shifted cache owns one shared pair of FP16 cosine and
sine tables of shape $1\times T_{\rm capacity}\times128$, costing
$512T_{\rm capacity}$ bytes. These tables use the shift
arithmetic of Appendix~\ref{app:bias_reconstruction}. A borrowed view
of the model's FP32 inverse-frequency buffer separately validates the
cosine and sine supplied by the model. Layer biases are borrowed views
of model parameters. On a read, the cache reconstructs the needed $R_tb_K$
from these tables and restores it to the decoded residual. It retains
no position-by-head shifted-bias table or decoded key/value cache.
Reconstruction uses chunks of $2048$ positions to bound intermediate
arithmetic storage; its returned FP16 keys and values still span the
visible context for ordinary scaled dot-product attention.

All arms, models, and contexts use the same Qasper passage, long enough
to supply the largest context and continuation. At context length $T$, native prefill
processes prompt positions $0$--$T-2$ in chunks of $512$. Every arm
then consumes the final prompt token and $127$ further source tokens,
giving $128$ forced predictions with no EOS stopping. The comparison
uses FP16, packed uncentred, and packed parameter-shifted caches.
Before timing, we verified bitwise agreement of every prefix layer and
all prediction logits with the corresponding unpacked reconstruction.

We measure native prefill, CPU snapshot setup, device restoration,
cache conversion, and decode separately. Conversion for the parameter
arm includes building its shared rotary state. Native cache construction
also copies the restored prefix, so its conversion peak includes both
input and cache tensors. Before measured decode, every arm releases
the restored input tensors and its equivalence-oracle caches.
Each arm receives one warmup and three measured repetitions; arm
order rotates across repetitions, and reported latency is the median.
Timing includes Python, model execution, cache reconstruction, and
synchronizing validation checks. Allocator measurements distinguish
persistent cache capacity from peak temporary demand. The implementation
uses no fused quantized attention kernel, so its latency characterizes
this reference rather than an optimized serving system.

All initial prefix reconstructions and $2304$ paired prediction-logit
comparisons are bitwise equal to their unpacked counterparts.
Tables~\ref{tab:packed_memory} and~\ref{tab:packed_latency} report
every model, context, and arm. Only the parameter-shifted cache owns
rotary state; the uncentred cache has none. Packed capacity is fixed
at $T+127$ tokens throughout decode, equal to the final native cache
length. Including the shared rotary state, parameter-cache tensor
storage is $64.43\%$ and $65.32\%$ below native FP16 for the two
models at every tested context.

The allocation measurements also include tensor padding and transient
work. At the largest context, the parameter-cache steady allocation
above the model baseline is $187.01$ MiB at $1.5$B and $314.99$ MiB
at $7$B. Decode adds peaks of $24.15$ and $48.28$ MiB above those
steady allocations. Packed decode retains no allocation growth;
the native peak instead combines cache growth with transient demand.
Across the six model/context cases, the parameter-shifted reference
decoder takes $2.70$--$9.21$ times as long as native FP16.

\begin{table}[t]
\centering
\small
\caption{Packed-reference owned storage and decode allocation. Final payload is measured at context length plus 127 tokens; packed rows include allocated capacity and one shared rotary-table pair, excluding borrowed model bias. FP32 scales and uint8 zero points cost 5.40625 bits/KV scalar before shared rotary state. Ranges span all three repetitions. Packed temporaries and native growth plus temporaries are separate; neither is total model memory.}
\label{tab:packed_memory}
\resizebox{\linewidth}{!}{%
\begin{tabular}{lllrrr}
\toprule
Model & Context & Arm & \shortstack{Owned\\storage (MiB)} & \shortstack{Packed temporary\\peak (MiB)} & \shortstack{Native growth +\\temporary peak (MiB)} \\
\midrule
Qwen2.5-1.5B & 2048 & Native FP16 & 59.47 & --- & [34.56, 34.56] \\
 &  & Packed base & 20.10 & [9.58, 9.58] & --- \\
 &  & Packed parameter shift & 21.16 & [10.58, 10.58] & --- \\
\addlinespace
Qwen2.5-1.5B & 8192 & Native FP16 & 227.47 & --- & [7.55, 7.55] \\
 &  & Packed base & 76.86 & [15.14, 15.14] & --- \\
 &  & Packed parameter shift & 80.92 & [16.87, 16.87] & --- \\
\addlinespace
Qwen2.5-1.5B & 16384 & Native FP16 & 451.47 & --- & [11.57, 11.57] \\
 &  & Packed base & 152.55 & [23.14, 23.14] & --- \\
 &  & Packed parameter shift & 160.61 & [24.15, 24.15] & --- \\
\addlinespace
Qwen2.5-7B & 2048 & Native FP16 & 118.95 & --- & [15.81, 15.81] \\
 &  & Packed base & 40.19 & [19.16, 19.16] & --- \\
 &  & Packed parameter shift & 41.25 & [21.16, 21.16] & --- \\
\addlinespace
Qwen2.5-7B & 8192 & Native FP16 & 454.95 & --- & [15.15, 15.15] \\
 &  & Packed base & 153.72 & [30.28, 30.28] & --- \\
 &  & Packed parameter shift & 157.78 & [32.28, 32.28] & --- \\
\addlinespace
Qwen2.5-7B & 16384 & Native FP16 & 902.95 & --- & [23.15, 23.15] \\
 &  & Packed base & 305.10 & [46.28, 46.28] & --- \\
 &  & Packed parameter shift & 313.16 & [48.28, 48.28] & --- \\
\bottomrule
\end{tabular}%
}
\end{table}

\begin{table}[t]
\centering
\small
\caption{Packed-reference conversion and forced-decode latency: median [minimum, maximum] over all three repetitions. Conversion includes parameter-shift rotary-state construction. Native prefill, CPU snapshot setup and restore are timed separately. Decode includes the model, LM head and reference-cache checks; oracle comparison and loss scoring are untimed.}
\label{tab:packed_latency}
\resizebox{\linewidth}{!}{%
\begin{tabular}{lllrr}
\toprule
Model & Context & Arm & \shortstack{Conversion\\(ms)} & \shortstack{Decode\\(ms/token)} \\
\midrule
Qwen2.5-1.5B & 2048 & Native FP16 & 0.44 [0.43, 0.45] & 6.257 [6.105, 6.365] \\
 &  & Packed base & 7.32 [7.25, 7.40] & 21.648 [21.234, 21.828] \\
 &  & Packed parameter shift & 10.96 [10.92, 11.09] & 30.305 [29.940, 30.323] \\
\addlinespace
Qwen2.5-1.5B & 8192 & Native FP16 & 0.84 [0.83, 0.84] & 6.106 [6.095, 6.109] \\
 &  & Packed base & 22.09 [22.06, 22.20] & 29.101 [29.040, 29.110] \\
 &  & Packed parameter shift & 32.47 [32.41, 32.58] & 40.697 [40.616, 40.737] \\
\addlinespace
Qwen2.5-1.5B & 16384 & Native FP16 & 1.47 [1.47, 1.48] & 6.102 [6.084, 6.208] \\
 &  & Packed base & 42.28 [42.11, 42.46] & 39.988 [39.696, 41.002] \\
 &  & Packed parameter shift & 61.31 [61.29, 61.88] & 56.204 [56.203, 57.033] \\
\addlinespace
Qwen2.5-7B & 2048 & Native FP16 & 0.51 [0.51, 0.55] & 12.971 [12.967, 12.983] \\
 &  & Packed base & 7.21 [7.14, 7.31] & 26.896 [26.858, 27.279] \\
 &  & Packed parameter shift & 10.81 [10.80, 10.90] & 35.071 [34.713, 35.403] \\
\addlinespace
Qwen2.5-7B & 8192 & Native FP16 & 1.50 [1.49, 1.50] & 13.795 [13.780, 13.798] \\
 &  & Packed base & 22.60 [22.56, 22.77] & 35.035 [34.989, 35.813] \\
 &  & Packed parameter shift & 33.13 [32.94, 33.59] & 46.677 [46.583, 47.470] \\
\addlinespace
Qwen2.5-7B & 16384 & Native FP16 & 2.81 [2.81, 2.81] & 14.442 [14.433, 14.463] \\
 &  & Packed base & 42.97 [42.90, 43.79] & 46.295 [46.045, 46.517] \\
 &  & Packed parameter shift & 61.92 [61.82, 62.09] & 62.257 [62.199, 62.869] \\
\bottomrule
\end{tabular}%
}
\end{table}

\clearpage
\section{Additional selector, group-size, and depth results}
\label{app:selector_details}

Changing the selected set can change which output substitution recovers
the loss. We compare selectors with the same first-layer min-offset
quantizer and evaluation texts, using simultaneous intervals for the complete
selector family (Appendix~\ref{app:mask_robustness}). In Qwen2.5-1.5B,
lowering the threshold from $5$ to $2$ expands the mask from $44$ to $54$
coordinates. At two bits on WikiText, selected-only NLL falls from
$4.5744$ to $2.6253$, while joint NLL changes from $2.2028$ to $2.2017$.
The selected gain increases by $1.949$ nats $[1.489,2.409]$ and the
conditional neighbour gain decreases by $1.948$ $[1.488,2.408]$.
Both changes remain resolved in the six-block analysis and on PG19;
threshold $3$ gives the same directions. The remaining conditional
neighbour gain at threshold $2$ is $0.424$ nats on WikiText, with a
block interval of $[-0.068,0.915]$. Thus expanding the mask moves most
of the joint recovery into the selected substitution, while the
residual neighbour effect is less certain.

Qwen3 separates threshold choice from calibration-book sensitivity.
At three bits, selected centring remains harmful on both corpora with
the original threshold-$5$ mask, either calibration half, or the
separate eight-book sample. Thresholds $2$ and $3$ instead make it
beneficial; both the harmful and beneficial signs remain resolved in
the WikiText block analysis. For threshold $2$ versus $5$, the selected
gain increases by $0.440$ nats $[0.352,0.527]$ on WikiText and $0.743$
$[0.590,0.897]$ on PG19. Replacing the calibration books preserves the
three-bit finding; changing the threshold reverses it.

StableLM's selected and conditional neighbour gains remain positive
across all four thresholds and all calibration variants, at every
precision on both corpora and in the block analysis. Their magnitudes
still change with the calibration books. Coordinate identity also
matters beyond the number of selected coordinates: all three random
masks with matched block occupancy give smaller selected gains in
Qwen2.5 and smaller conditional neighbour gains in StableLM than the
original mask, with simultaneous intervals excluding zero throughout.
The controls and remaining uncertain effects are reported in
Appendix~\ref{app:mask_robustness}. Changing a mask changes both the
centring intervention and the selected/neighbour partition, so these
comparisons do not assign intrinsic shares of loss to either group.

\subsection{Group size and depth bound the first-layer result}

The severe four-bit Qwen2.5-1.5B failure persists at $g=8,16,32$, with
selected-only repair close to joint repair in each case. Reducing
group size need not separate the large offsets from every affected
coordinate. Effects are much smaller at the two deeper tested layers,
with all selected, neighbour-only, and joint intervals at layer $14$
including zero. These tests use each layer's independently
calibrated mask (Table~\ref{tab:extension_primary}).

\section{Broad survey protocols and scale scope}
\label{app:broad_protocol}

The four-bit surveys use WikiText-103 raw test text joined with two
newlines and $30$ non-overlapping windows of $2048$ tokens. Models run
in FP16 on an H100 NVL.
Quantize--dequantize transformations occur in cache updates on post-RoPE
keys and projected values. All layers are quantized on the indicated
side; an unquantized side remains FP16. Whole windows arrive in one
update. Consequently, per-channel ranges use future positions within
the window. These measurements do not use the continuation study's
native-prefix schedule or loss endpoint.

The key/value sensitivity comparison covers eight models. Each row maximizes value degradation and takes the
key-degradation range across symmetric, min-offset, and zero-preserving
grids at $g=16,64$. The grouping sweep covers five models with symmetric and min-offset
grids at $g=16,32,64,128$. Each experiment uses its own FP16 control.
The survey reports aggregate PPL without paired confidence intervals.

The models are LLaMA-2-7B, LLaMA-3.1-8B, Mistral-7B-v0.1,
Qwen2.5-1.5B, and Qwen3-1.7B, with Qwen3-4B, 8B, and 14B additionally
in the key/value sensitivity panel.

\subsection{Per-channel parameterization and head scope}
\label{app:survey_scope}

Head-wise per-channel scales reduce over positions and retain one range
per KV head and coordinate. Shared-head scales additionally reduce over
heads. A head-specific offset can therefore widen the shared range
without increasing the range required by every individual head.
Table~\ref{tab:survey_scope} reports both scopes. Table~\ref{tab:survey_origin}
reports the affine-origin comparison at head-wise scope. The label
``full KV recipe'' specifies which tensors are quantized; these
whole-window results do not by themselves validate a causal serving
policy. The real per-channel minimum and the integer-zero-point grid
remain different even if their calibration intervals straddle zero.

\begin{table}[p]
\centering\small
\caption{Per-channel survey $\Delta$PPL against each model's whole-window FP16 control, using whole-window calibration and head-wise scales. The full-KV block pairs each key policy with per-token affine values.}
\label{tab:survey_origin}
\begin{tabular}{l|cc}
\toprule
 & Qwen2.5-1.5B & Qwen3-1.7B \\
 & $\Delta$PPL & $\Delta$PPL \\
\midrule
FP16 (abs.\ PPL) & $9.42$ & $17.10$ \\
\midrule
\multicolumn{3}{l}{\emph{$K$-only, $V$ in FP16}} \\
per-channel symmetric & $+5.594$ & $+0.624$ \\
per-channel affine (min-offset) & $+0.152$ & $+0.260$ \\
per-channel affine (zero-pres.) & $+13.95$ & $+0.156$ \\
per-block $g\!=\!16$ affine (min-offset) & $+960.6$ & $+4.741$ \\
per-block $g\!=\!16$ affine (zero-pres.) & $+8186$ & $+1.032$ \\
\midrule
\multicolumn{3}{l}{\emph{full KV recipe}} \\
$K$-ch affine (min-offset) / $V$-tok & $+0.246$ & $+0.537$ \\
$K$-ch affine (zero-pres.) / $V$-tok & $+16.90$ & $+0.477$ \\
\textsc{KV4-Mix} ($K$-block $g\!=\!16$ / $V$-tok) & $+8272$ & $+1.443$ \\
\bottomrule
\end{tabular}

\end{table}

\begin{table}[p]
\centering\small
\caption{Survey scale-scope $\Delta$PPL under the same whole-window protocol. The last column is shared-head minus head-wise loss penalty. Both grid and scope vary; this is not a pure grouping-axis test.}
\label{tab:survey_scope}
\begin{tabular}{l|cc|c}
\toprule
recipe & shared-across-heads & head-wise & $\Delta$ \\
 & ($d_h$ scales) & ($H_{kv}\!\cdot\!d_h$ scales) & (shared $-$ head-wise) \\
\midrule
\multicolumn{4}{l}{\emph{Qwen2.5-1.5B} (FP16 PPL 9.42; $H_{kv}\!=\!2$, $d_h\!=\!128$)} \\
per-channel symmetric & $+800.0$ & $+5.594$ & $+794.4$ \\
per-channel affine (min-offset) & $+3.719$ & $+0.152$ & $+3.567$ \\
per-channel affine (zero-pres.) & $+191.2$ & $+13.95$ & $+177.3$ \\
$K$-ch affine (min-offset) / $V$-tok & $+4.064$ & $+0.246$ & $+3.818$ \\
$K$-ch affine (zero-pres.) / $V$-tok & $+188.4$ & $+16.90$ & $+171.5$ \\
\midrule
\multicolumn{4}{l}{\emph{Qwen3-1.7B} (FP16 PPL 17.10; $H_{kv}\!=\!8$, $d_h\!=\!128$)} \\
per-channel symmetric & $+0.702$ & $+0.624$ & $+0.078$ \\
per-channel affine (min-offset) & $+0.634$ & $+0.260$ & $+0.374$ \\
per-channel affine (zero-pres.) & $+0.006$ & $+0.156$ & $-0.150$ \\
$K$-ch affine (min-offset) / $V$-tok & $+1.115$ & $+0.537$ & $+0.577$ \\
$K$-ch affine (zero-pres.) / $V$-tok & $+0.297$ & $+0.477$ & $-0.181$ \\
\bottomrule
\end{tabular}

\end{table}

\section{Fused execution of the uncentred reference layout}
\label{app:reference_kernel}

These systems measurements concern uncentred \textsc{KV4-MIX} on
LLaMA-3.1-8B. Keys use four-bit zero-preserving channel groups of $16$;
values use one four-bit zero-preserving group per head and token.
Two codes occupy one unsigned byte, scales use FP16, and zero points
use unsigned bytes. At head dimension $128$, a key group costs $11$
bytes for $16$ scalars and a value head costs $67$ bytes for $128$
scalars. Combined K/V storage is $155$ bytes per head and token,
compared with $512$ for FP16, giving $3.30\times$ compression.
This differs from the corrected reference's FP32 scales and rotary
state in Appendix~\ref{app:packed}.

The fused kernel streams packed keys and values through online softmax
and uses a separate split-K reduction. Table~\ref{tab:reference_kernel}
times attention on an idle H100 NVL at batch one, $H_q=32$, $H_{kv}=8$,
and head dimension $128$, using medians of $300$ CUDA-graph replays.
``Full'' includes the split-K reduction. Quantization, packing, and
cache insertion occur before capture; the FP16 arms likewise read an
already constructed cache. These are attention timings, not complete
model decode timings. The full path is faster than FlashAttention SDPA
at five of six lengths, but remains slower than cuDNN at all six.

\begin{table}[p]
\centering\small
\caption{Uncentred reference attention latency ($\mu$s). Ratios are full INT4-path latency divided by the specified FP16 backend. Positional-bias reconstruction is excluded; these timings do not establish corrected-cache performance.}
\label{tab:reference_kernel}
\begin{tabular}{r|rr|rr|rr}
\toprule
 & \multicolumn{2}{c|}{INT4 decode (ours, $\mu$s)} & \multicolumn{2}{c|}{FlashAttention} & \multicolumn{2}{c}{cuDNN} \\
$S_k$ & attn & full & ($\mu$s) & full vs. & ($\mu$s) & full vs. \\
\midrule
$4{,}096$ & $12.6$ & $13.8$ & $21.8$ & $\mathbf{0.63\times}$ & $13.0$ & $1.06\times$ \\
$8{,}192$ & $16.9$ & $19.5$ & $25.1$ & $\mathbf{0.78\times}$ & $15.1$ & $1.30\times$ \\
$16{,}384$ & $27.6$ & $30.2$ & $37.7$ & $\mathbf{0.80\times}$ & $29.7$ & $1.02\times$ \\
$32{,}768$ & $50.8$ & $53.5$ & $57.3$ & $\mathbf{0.93\times}$ & $47.6$ & $1.12\times$ \\
$65{,}536$ & $95.6$ & $98.0$ & $96.7$ & $1.01\times$ & $83.2$ & $1.18\times$ \\
$131{,}072$ & $182.6$ & $186.8$ & $218.6$ & $\mathbf{0.85\times}$ & $155.3$ & $1.20\times$ \\
\bottomrule
\end{tabular}

\end{table}

\begin{table}[p]
\centering\small
\caption{Separate uncentred whole-model decode benchmark: LLaMA-3.1-8B, $8$K prefill, one $94$-GB H100 NVL. Largest fitting measured batch: $16\to24$; peak throughput: $366/391=0.94\times$ FP16. Columns give memory at the largest measured batch and each scheme's peak throughput.}
\label{tab:reference_throughput}
\begin{tabular}{l|c|c|c|c}
\toprule
Scheme & max batch & peak tok/s & prefill mem (GB) & decode mem (GB) \\
\midrule
FP16 & 16 & 391 & 68.0 & 33.6 \\
\textsc{KV4-Mix} (FA) & 24 & 366 & 76.0 & 23.9 \\
\textsc{KV4-Mix} (Triton) & 24 & 223 & 76.0 & 24.8 \\
\bottomrule
\end{tabular}

\end{table}

The larger fitting batch establishes a capacity benefit on this device.
It does not establish a throughput advantage, a benefit on an unmeasured
device, or a fused implementation of the corrected representation.
The corrected packed reference and its exact logit checks remain the
implementation evidence for positional-bias reconstruction.

\end{document}